\RequirePackage[svgnames]{xcolor}

\documentclass[11pt,letterpaper]{mystyle}
\usepackage[all]{hypcap}
\usepackage[svgnames]{xcolor}
\usepackage{colortbl}
\definecolor{tableheader}{HTML}{F4F4F4}
\colorlet{tablesubheader}{tableheader}
\definecolor{tablegroup}{HTML}{F2F2F2}
\definecolor{tableavg}{HTML}{E8E8E8}
\definecolor{tableours}{HTML}{E3F2FF}
\colorlet{navtint}{tableours}
\definecolor{metricshade}{HTML}{F3F6FA}
\definecolor{tableink}{HTML}{333333}
\definecolor{tabledivider}{HTML}{D4D4D4}
\newcommand{\tableheading}[1]{{\sffamily\bfseries\color{tableink}#1}}
\newcommand{\modelheading}[2]{\mbox{\raisebox{-.24em}{\includegraphics[height=1.18em]{assets/model-logos/#1.pdf}}\hspace{.35em}\tableheading{#2}}}
\newcommand{\tableheadstrut}{\rule[-.75ex]{0pt}{3.7ex}}
\usepackage[comma,authoryear,compress]{natbib}
\hypersetup{
    colorlinks = true,
    citecolor = {YaleBlue},
}

\usepackage{algorithm}
\usepackage{algorithmicx}
\usepackage{algpseudocode}
\usepackage{microtype}
\usepackage{graphicx}
\expandafter\def\csname ver@subfig.sty\endcsname{}
\usepackage{booktabs} %
\usepackage{float}
\usepackage{bigstrut}

\usepackage{amsmath}
\usepackage{amssymb}
\usepackage{mathtools}
\usepackage{amsthm}
\usepackage{mathrsfs}
\usepackage{nicefrac}
\usepackage{dsfont}
\usepackage{subcaption}
\usepackage{graphicx,subfig}
\usepackage{cleveref}
\usepackage{bxcoloremoji}
\usepackage{listings}
\usepackage{tcolorbox}
\tcbuselibrary{listings}

\newtcblisting{promptbox}[2][]{
    listing only,
    listing options={
        basicstyle=\ttfamily\footnotesize,
        breaklines=true,
    },
    colback=gray!10,
    colframe=YaleBlue!60, 
    title=#2,
    fonttitle=\bfseries,
    #1
}
\usepackage{enumitem}
\setlist[itemize]{leftmargin=*}
\setlist[enumerate]{leftmargin=*}
\usepackage[normalem]{ulem}

\usepackage{float}
\usepackage{multirow}
\usepackage{afterpage}

\usepackage[utf8]{inputenc} %
\usepackage[T1]{fontenc}    %
\usepackage{url}            %
\usepackage{booktabs}       %
\usepackage{amsfonts}       %
\usepackage{nicefrac}       %
\usepackage{microtype}      %
\usepackage{graphicx}
\usepackage{subcaption} % Ensure subfigure or subtable environments are used if this package is included.
\usepackage{amssymb}
\usepackage{fdsymbol}
\usepackage{wrapfig}
\usepackage{lipsum}
\usepackage{stackengine}
\usepackage[font=small,labelfont=bf]{caption}
\usepackage{color}
\usepackage{adjustbox}

\usepackage{rotating}
\usepackage{array}
\usepackage{arydshln}
\usepackage{makecell}
\usepackage[flushleft]{threeparttable}
\usepackage{listings}  
\providecolor{HeaderGray}{HTML}{EFEFEF}
\providecolor{GroupGreen}{RGB}{220,240,220}
\providecolor{GroupBlue}{RGB}{91,157,218}
\providecolor{GroupOrange}{RGB}{255,235,200}
\providecolor{mySoftBlue}{RGB}{205,230,255}
\providecolor{myExtremelyLightBlue}{RGB}{235,245,255}
\providecolor{cvprblue}{rgb}{0.21,0.49,0.8}

\providecommand{\pmark}{\textcolor{GroupBlue}{\ding{51}\rotatebox[origin=c]{-6.2}{\kern-0.7em\ding{55}}}}

\newcommand{\x}{\mathbf{x}}

\definecolor{blanchedalmond}{rgb}{1.0, 0.92, 0.8}
\definecolor{carmine}{rgb}{0.59, 0.0, 0.09}
\definecolor{lightblue}{rgb}{0.22,0.45,0.70}%

\renewcommand{\mathbf}{\boldsymbol}

\makeatletter
\def\Ddots{\mathinner{\mkern1mu\raise\p@
\vbox{\kern7\p@\hbox{.}}\mkern2mu
\raise4\p@\hbox{.}\mkern2mu\raise7\p@\hbox{.}\mkern1mu}}
\makeatother

\definecolor{amaranth}{rgb}{0.9, 0.17, 0.31}
\definecolor{antiquebrass}{rgb}{0.8, 0.58, 0.46}
\definecolor{antiquefuchsia}{rgb}{0.57, 0.36, 0.51}
\definecolor{chromeyellow}{rgb}{0.31, 0.47, 0.26}

\newtcolorbox{AIbox}[2][]{aibox,title=#2,#1}
\definecolor{lightblue}{rgb}{0.22,0.45,0.70}%
\definecolor{Gray}{gray}{0.95}
\definecolor{Cornsilk}{rgb}{1.0, 0.97, 0.86}

\usepackage{amsmath}

\usepackage{pdfrender}

\definecolor{Gray}{gray}{0.95}
\newcolumntype{a}{>{\columncolor{Gray}}c}

\usepackage{skak}
\usepackage{bbm}
\usepackage{lipsum}
\usepackage{listings}
\usepackage{caption}
\usepackage{fancyhdr}

\definecolor{pink}{HTML}{fc6c85}

\definecolor{customblue}{HTML}{286dc0}

\definecolor{customred}{HTML}{CC0000}

\definecolor{customyellow}{HTML}{ffd55a}

\definecolor{customgrey}{HTML}{978d85}

\newtcolorbox{blueBox}[1][]{
  colback=YaleBlue!12!white,  
  colframe=YaleBlue!85,   
  boxrule=1pt,
  arc=3pt,
  floatplacement=floating,
  title=\centering #1
}

\newtcolorbox{yellowBox}[1][]{
  colback=customyellow!10!white,
  colframe=customyellow,
  floatplacement=floating,
  title=\centering #1
}

\newtcolorbox{promptBox}[1][]{
  colback=YaleBlue!12!white,  
  colframe=YaleBlue!85,      
  boxrule=0.8pt,
  arc=3pt,
  floatplacement=floating,
  title=\centering #1
}

\newtcolorbox{wronganswer}[1][]{
    enhanced,
    breakable,
    colframe=customred!65,
    colback=customred!6!white,
    sharp corners,
    boxsep=0pt,
    left=5pt,
    right=5pt,
    top=6pt,
    bottom=6pt,
    boxrule=0pt,
    leftrule=4pt,
    #1
}

\newtcolorbox{correctanswer}[1][]{
    enhanced,
    breakable,
    colframe=OliveGreen,
    colback=OliveGreen!10!white,
    sharp corners,
    boxsep=0pt,
    left=5pt,
    right=5pt,
    top=6pt,
    bottom=6pt,
    boxrule=0pt,
    leftrule=4pt,
    #1
}

\usepackage{fontawesome5}
\title{\textbf{NavRSI: Navigating Multi-Objective Recursive Self-Improvement of Agent Harnesses}}
\runningtitle{\textbf{NavRSI: Navigating Multi-Objective Recursive Self-Improvement of Agent Harnesses}}

\settitleleftlogo[13mm]{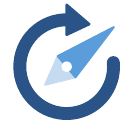}
\settitleleftlogogap{3mm}
\settitleleftlogooffset{7mm}{-7.5mm}
\settitleboxverticalpadding{5mm}{5mm}
\settitlespacing{5pt}{11pt}{15pt}
\settitlebottomrightlogos{}                    % logos moved next to each \affil

\input{authors}

\begin{document}

\begin{abstract}
Automated harness optimization is a central research direction in the recursive self-improvement (RSI) of large language model (LLM) agents, aiming to improve agent capabilities through iterative harness modifications without updating model weights. In practice, however, Agent RSI must balance multiple competing objectives, including task utility, safety, token consumption, and tool-call cost. This raises two fundamental questions: (1) Can existing Agent RSI identify the right optimization direction? (2) Once the direction is identified, can it effectively modify the harness to achieve reliable multi-objective gains? To address these questions, we propose \textbf{NavRSI}, a closed-loop framework for multi-objective Agent RSI. The framework uses the evolving Pareto frontier to dynamically guide search, improving underperforming objectives while exploring under-covered trade-off regions. We further introduce \textbf{NavSkill}, a lightweight, evolving skill base that distills per-objective experience from previous successes and failures to guide targeted hook modifications while preserving previous gains. Experiments across four agent benchmarks and five backbone models under matched optimization token budgets demonstrate that our approach outperforms representative baselines in both best-harness overall score and Pareto frontier hypervolume, while exhibiting strong cross-benchmark generalization and robustness to alternative proposers and agent harnesses.

\vspace{4mm}

\parbox{\linewidth}{
\raisebox{-0.05em}{\faEnvelope}\hspace{0.3em}\textbf{Correspondence: }\href{mailto:chengzhi@ucsb.edu}{\texttt{chengzhi@ucsb.edu}}, \href{mailto:liuz426@illinois.edu}{\texttt{liuz141592@gmail.com}}\\
\raisebox{-0.1em}{\faGlobe}\hspace{0.3em}%
\href{https://navrsi.github.io}{\textbf{Project Page}}%
\hspace{0.6em}%
\href{https://github.com/UCSB-AI/harnessopt}{
  {\color[RGB]{63,120,185}%
    \raisebox{-0.1em}{\faGithub}%
    \hspace{0.3em}\textbf{Code}%
  }%
}
}
\end{abstract}

\maketitle

\section{Introduction}
\label{sec:intro}

\begin{wrapfigure}[17]{r}{0.48\textwidth}
    \vspace{-\intextsep}
    \centering
    \includegraphics[width=\linewidth]{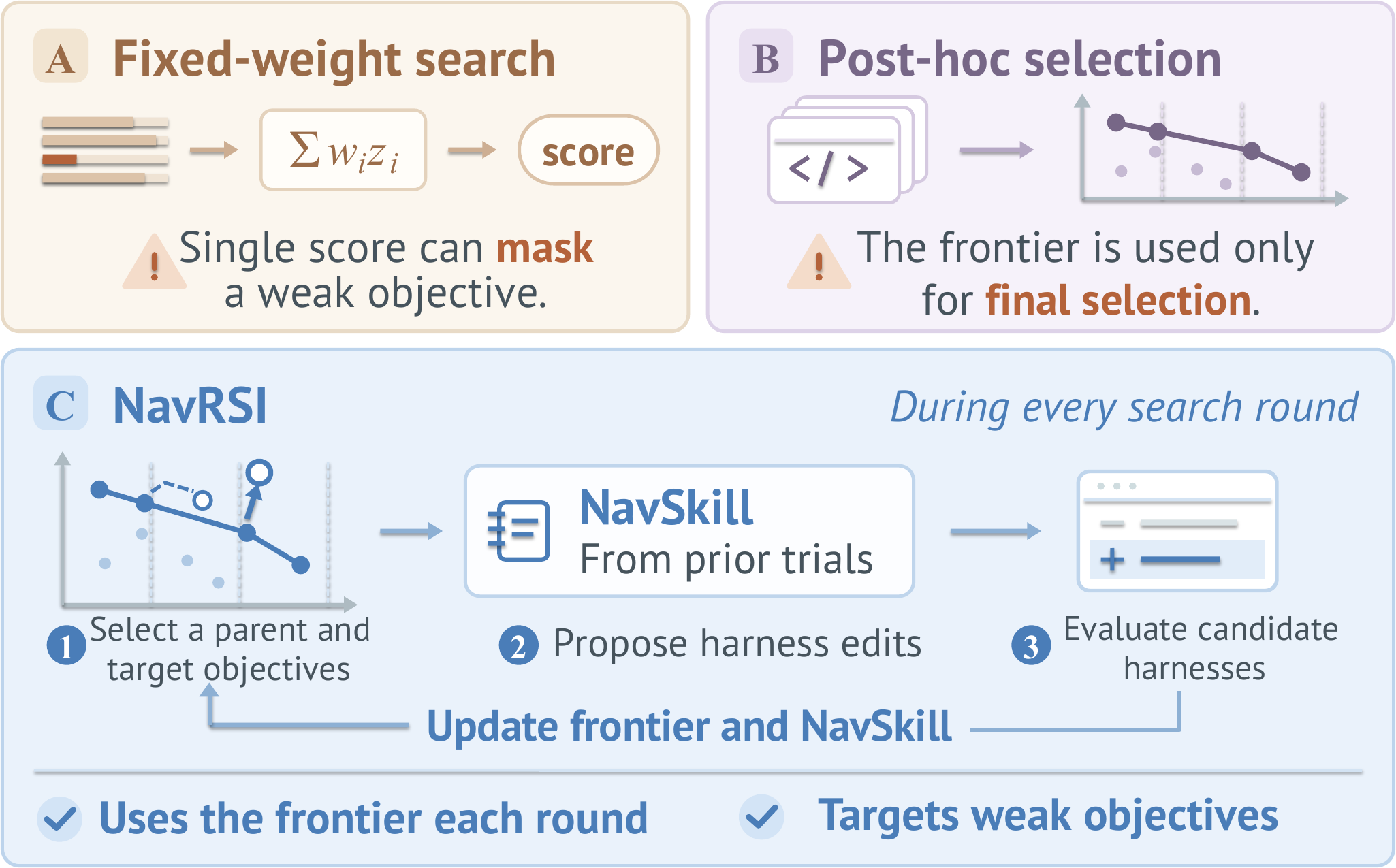}
    \caption{\textbf{Multi-objective harness optimization paradigms.} (A) Fixed-weight search may overlook weak objectives. (B) Post-hoc Pareto selection lacks search guidance. (C) NavRSI uses the evolving frontier to select optimization directions and NavSkill to guide harness edits in each round.}
    \label{fig:optimization-paradigms}
\end{wrapfigure}

Large language model (LLM) agents have demonstrated strong capabilities in planning, reasoning, and tool use~\citep{yao2023react}, enabling complex tasks in software engineering~\citep{jimenez2024swe,yang2024swe}, command-line environments~\citep{merrill2026terminal}, and real-world interactive workflows~\citep{chen2026decodingtrust}. Beyond the backbone model, agent performance depends critically on the \emph{agent harness}~\citep{yang2024swe,anthropic2025claudecode,lee2026meta}, which manages execution contexts, tool interactions, and termination. Agent recursive self-improvement (RSI) automates harness optimization through iterative modifications guided by execution feedback, without updating model weights~\citep{lee2026meta,li2026evosafeharness,pan2026harnesspro}. In practice, however, harness optimization must balance multiple competing objectives, including task utility, safety, token consumption, and tool-call cost~\citep{li2026agentdyn,mukherjee2026momha}.

As illustrated in Figure~\ref{fig:optimization-paradigms}, existing harness optimizers either combine objectives into a single reward using fixed weights~\citep{li2026evosafeharness,pan2026harnesspro,mukherjee2026momha} or apply Pareto selection only after search~\citep{lee2026meta}. Neither approach uses the evolving frontier to adapt search directions to current performance bottlenecks. This motivates two research questions in \textbf{multi-objective Agent RSI}:

\begin{tcolorbox}[
    colback=metricshade,
    colframe=TinaCrimson!38,
    arc=6pt,
    boxrule=0.8pt,
    left=8pt,
    right=8pt,
    top=6pt,
    bottom=6pt,
]
\textbf{RQ1:} Can existing Agent RSI identify the right optimization direction across competing objectives?\\[3pt]
\textbf{RQ2:} Given the direction, can it effectively modify the harness to achieve reliable multi-objective gains?
\end{tcolorbox}

\begin{wrapfigure}{R}{0.48\textwidth}
    \centering
    \vspace{-10pt}
    \includegraphics[width=0.48\textwidth]{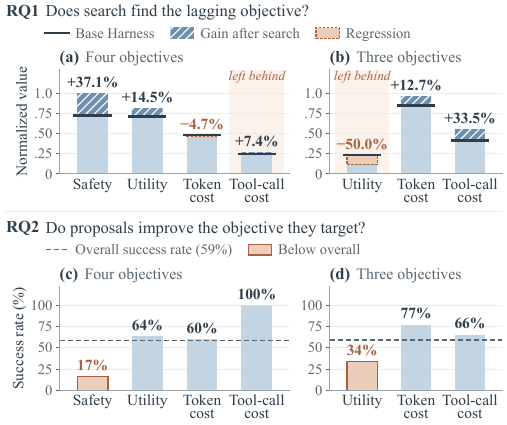}
    \vspace{-16pt}
    \caption{\textbf{Limitations of existing multi-objective Agent RSI.} \textbf{RQ1 (a, b):} Existing methods struggle to identify and improve underperforming objectives. \textbf{RQ2 (c, d):} Even with explicit targets, proposed harness modifications often fail to improve the intended objectives.}
    \label{fig:intro_motivation}
    \vspace{-10pt}
\end{wrapfigure}

We investigate both questions empirically in Figure~\ref{fig:intro_motivation}. For RQ1, existing methods tend to neglect weaker objectives, leaving them under-optimized or even degraded: in a representative case, tool-call cost remains largely unoptimized under four objectives, and utility drops by 50\% relative to the initial harness under three objectives. For RQ2, even with an explicitly specified target objective, only 59\% of proposed modifications improve it, dropping to 17\% for safety. These findings reveal two distinct bottlenecks: identifying the right optimization direction and effectively modifying the harness.

To address these challenges, we propose \textbf{NavRSI}, a closed-loop framework for multi-objective Agent RSI. For RQ1, NavRSI uses the evolving Pareto frontier to guide search, improving the weakest objectives of high-contribution harnesses while exploring under-covered trade-off regions. For RQ2, NavRSI introduces \textbf{NavSkill}, a lightweight, evolving skill base that distills per-objective experience from previous implementations, evaluation results, and execution trajectories, recording which modifications helped or hurt each objective across successful and failed attempts. Conditioned on the selected search directions, NavSkill guides targeted hook modifications while preserving previous gains. Together, Pareto frontier navigation determines \emph{where} to improve, while NavSkill guides \emph{how}.

We evaluate NavRSI across four agent benchmarks and five backbone models from three model families. Under identical optimization token budgets, NavRSI outperforms representative baselines in both best-harness overall score and Pareto frontier hypervolume. The discovered harnesses also transfer effectively across benchmarks. Moreover, NavRSI remains effective with alternative proposers and agent harnesses, achieving the best overall performance in all such settings.

Our main contributions are summarized as follows:

\begin{itemize}
    \item We identify two key bottlenecks in multi-objective Agent RSI through empirical analysis: optimization direction selection and reliable harness modification.
    \item We propose \textbf{NavRSI}, which couples dynamic Pareto frontier navigation with an evolving \textbf{NavSkill} for targeted, experience-guided harness optimization.
    \item We demonstrate NavRSI's effectiveness across four benchmarks and five backbone models, including improved multi-objective performance, cross-benchmark generalization, and robustness to alternative framework configurations.
\end{itemize}

\section{Related Work}
\label{sec:related}

\paragraph{Agent and harness evolution.}
Automated agent optimization aims to improve LLM agents without updating their backbone models. Early studies optimize prompts through LLM-based optimizers, textual gradients, and trajectory feedback~\citep{yang2024large,yuksekgonul2024textgrad,agrawal2026gepa}. Subsequent work extends the optimization space to agent workflows, architectures~\citep{hu2025automated,zhang2025aflow,zhang2025multi}, and reusable skills~\citep{zheng2025skillweaver,wang2025inducing}. Recent Agent RSI methods directly optimize executable harness code governing context management, tool interactions, and execution control~\citep{lee2026meta,liu2026harde}. Such modifications can simultaneously affect utility, safety, and execution cost, making harness optimization inherently multi-objective.

\paragraph{Multi-objective agent optimization.}
Existing harness optimizers typically combine objectives into scalar rewards using predefined weights or heuristics~\citep{li2026evosafeharness,mukherjee2026momha,pan2026harnesspro}, or apply Pareto selection after candidate generation~\citep{lee2026meta}. Fixed scalarization struggles to adapt to changing performance bottlenecks, while post-hoc Pareto selection does not directly guide subsequent search. In contrast, NavRSI uses the evolving Pareto frontier as an active search signal to identify underperforming objectives and under-explored trade-off regions.

\paragraph{Experience learning and skill reuse.}
Prior work improves agents through failure reflection, trajectory-level experience distillation, and evolving strategy memories~\citep{shinn2023reflexion,zhao2024expel,suzgun2026dynamic,zhang2026agentic}, primarily at the task level. Automated optimizers also leverage textual reflections or historical harness evaluations~\citep{agrawal2026gepa,lee2026meta}, but lack explicit mechanisms for distilling how individual modifications affect competing objectives. NavRSI addresses this limitation through \textbf{NavSkill}, which distills successful and failed modifications into reusable, direction-specific knowledge to guide targeted harness improvements while preserving previous gains.

\begin{figure}[!t]
    \centering
     \includegraphics[width=\linewidth]{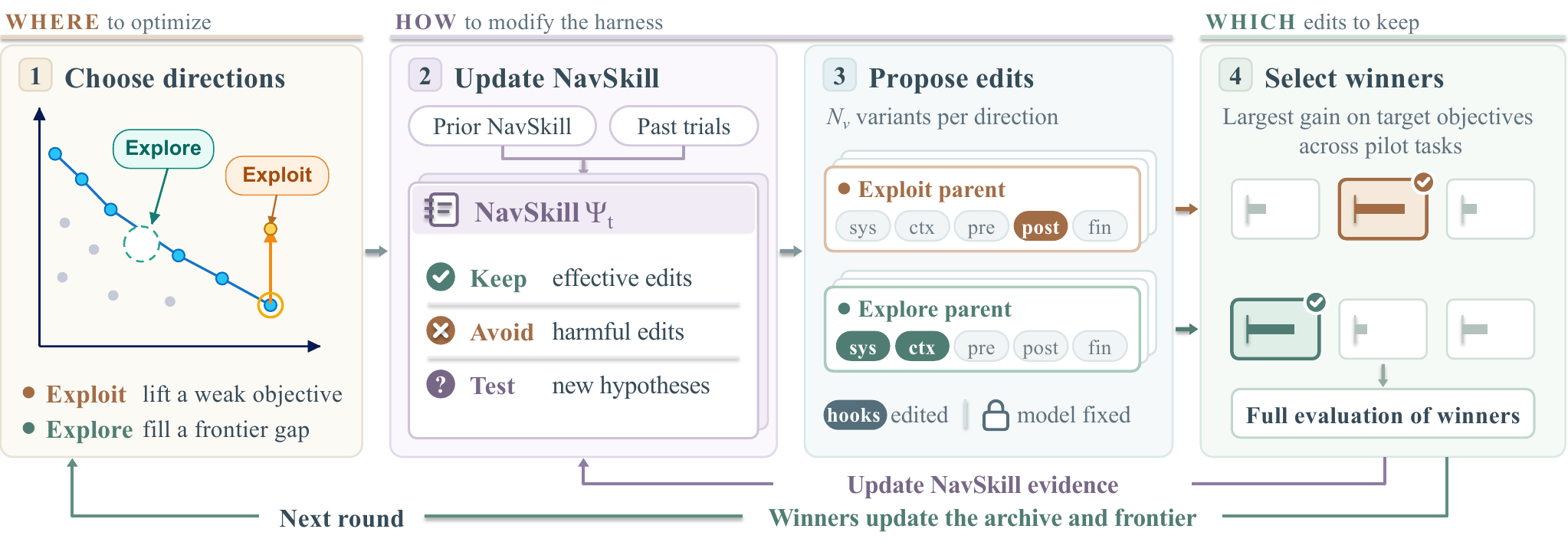}
    \caption{\textbf{Overview of NavRSI.} Each round consists of four steps: (1) selecting parent harnesses and optimization directions based on the current Pareto frontier, (2) updating NavSkill using past successes and failures, (3) generating targeted harness modifications, and (4) screening candidates and fully evaluating the best variant in each direction. Evaluation results update the Pareto frontier and provide feedback for subsequent NavSkill updates.}
    \label{fig:navrsi_method}
\end{figure}
\section{Method}
\label{sec:method}
In this section, we present NavRSI, a closed-loop framework for multi-objective Agent RSI. NavRSI couples active Pareto frontier navigation with NavSkill, a lightweight evolving skill base that steers targeted harness refinements along each selected optimization direction. Figure~\ref{fig:navrsi_method} illustrates a single search round, and Algorithm~\ref{alg:screen} summarizes the full optimization procedure.

\begin{algorithm}[!t]
\caption{The NavRSI search procedure}
\label{alg:screen}
\begin{algorithmic}[1]
\Require Initial harnesses $\mathcal B$; search and validation sets $\mathcal D_{\mathrm{search}},\mathcal D_{\mathrm{val}}$; rounds $R$; slots per round $S$; variants per slot $N_{\mathrm v}$; pilot size $N_{\mathrm p}$
\State Evaluate $\mathcal B$ on $\mathcal D_{\mathrm{search}}$; $\mathcal A_1\gets\mathcal B$ \Comment{archive of evaluated harnesses}
\State $\mathcal E_{<1}\gets$ programs, scores, and trajectories of $\mathcal B$ \Comment{evidence for the skill}
\State Fix normalization $\mathbf z(\cdot)$ from $\mathcal B$; initialize skill $\Psi_0$
\For{$t=1,\ldots,R$}
    \State $\mathcal F_t\gets\operatorname{Pareto}(\mathcal A_t)$ 
    \State $\mathcal G_t=\{g_{t,s}\}_{s=1}^{S}\gets\operatorname{SelectDirections}(\mathcal F_t)$ \Comment{exploit / explore}
    \State $\Psi_t\gets\operatorname{UpdateSkill}(\Psi_{t-1},\mathcal E_{<t},\mathcal G_t)$
    \State $\mathcal C_{t,s}\gets\operatorname{Propose}(g_{t,s},\Psi_t)$ for $s=1,\ldots,S$ \Comment{Eq.~(\ref{eq:propose})}
    \State Sample a pilot subset $\mathcal P_t\subseteq\mathcal D_{\mathrm{search}}$ with $|\mathcal P_t|=N_{\mathrm p}$
    \State Evaluate all parents $\mathcal H^{\mathrm p}_{t,s}$ and variants in $\mathcal C_{t,s}$ on $\mathcal P_t$ \Comment{pilot screening}
    \State $\mathcal H^{\star}_{t,s}\gets\arg\max_{\mathcal H'\in\mathcal C_{t,s}}I(\mathcal H')$ for $s=1,\ldots,S$ \Comment{Eq.~(\ref{eq:pilot})}
    \State Evaluate winners $\{\mathcal H^{\star}_{t,s}\}_{s=1}^{S}$ on $\mathcal D_{\mathrm{search}}$ \Comment{full search evaluation}
    \State $\mathcal A_{t+1}\gets\mathcal A_t\cup\{\mathcal H^{\star}_{t,s}\}_{s=1}^{S}$
    \State $\mathcal E_{<t+1}\gets\mathcal E_{<t}\,\cup$ pilot and full-search results of round $t$
\EndFor
\State Evaluate $\operatorname{Pareto}(\mathcal A_{R+1})$ on $\mathcal D_{\mathrm{val}}$; freeze its validation frontier for held-out testing
\end{algorithmic}
\end{algorithm}

\subsection{Overview}
\label{sec:overview}
We consider a tool-using agent $(M,\mathcal H)$ consisting of a fixed backbone model $M$ and a programmable harness $\mathcal H$ that mediates every interaction between the model and its environment~\citep{lee2026meta,pan2026harnesspro,li2026evosafeharness}. Formally, we represent the harness as
\begin{equation}
 \mathcal H=\big(\mathcal T,\,\Phi,\,h_{\mathrm{sys}},\,h_{\mathrm{ctx}},\,h_{\mathrm{pre}},\,h_{\mathrm{post}},\,h_{\mathrm{fin}}\big).
\end{equation}
Here, $\mathcal T=\{T_k\}_{k=1}^{K}$ denotes the available tool set, and $\Phi$ is a stateful workflow that alternates between model calls and tool executions. NavRSI keeps the backbone model $M$, tool set $\mathcal T$, execution workflow $\Phi$, and task evaluator fixed, optimizing only five programmable hooks: (1) \textbf{System-prompt hook} ($h_{\mathrm{sys}}$), which modifies the system prompt before the first model call; (2) \textbf{Context hook} ($h_{\mathrm{ctx}}$), which adjusts the message history before each model call; (3) \textbf{Pre-tool hook} ($h_{\mathrm{pre}}$), which gates or modifies tool calls before execution; (4) \textbf{Post-tool hook} ($h_{\mathrm{post}}$), which processes tool outputs before returning them to the model; and (5) \textbf{Final-answer hook} ($h_{\mathrm{fin}}$), which revises the final response before output.

As summarized in lines~5--14 of Algorithm~\ref{alg:screen}, NavRSI performs multi-objective harness optimization over $R$ rounds. In each round, NavRSI uses the current Pareto frontier $\mathcal F_t$ to determine search directions $\mathcal G_t$, selecting which harnesses to improve and which objectives to prioritize, as described in Section~\ref{sec:pareto}. It then updates NavSkill $\Psi_t$ using the selected directions and accumulated evidence $\mathcal E_{<t}$ to guide the proposer toward targeted hook modifications, as detailed in Section~\ref{sec:skill}. Candidates undergo paired pilot screening, and the best variant in each direction receives full evaluation to update the archive and Pareto frontier. This forms a closed optimization loop in which the Pareto frontier determines \emph{where} to improve, while NavSkill guides \emph{how} to improve the harness.

\subsection{Which Direction to Optimize Across Competing Objectives?}
\label{sec:pareto}
\paragraph{Pareto Frontier.}
Let $\mathbf f(\mathcal H)\in\mathbb R^d$ denote the objective vector of harness $\mathcal H$ over $d$ objectives. All objectives are oriented so that larger values are better. Optimizing multiple competing objectives is challenging, as a fixed weighted score can overlook harnesses with different but valuable trade-offs. A harness $\mathcal H'$ dominates $\mathcal H$, denoted by $\mathbf f(\mathcal H')\succ\mathbf f(\mathcal H)$, if it performs at least as well on every objective and strictly better on at least one~\citep{miettinen1999nonlinear,deb2002fast}. Rather than combining all objectives into a single score, NavRSI maintains an archive $\mathcal A_t$ of all harnesses evaluated before round $t$ and tracks its non-dominated Pareto frontier:
\begin{equation}
 \mathcal F_t=\{\mathcal H\in\mathcal A_t:\ \nexists\,\mathcal H'\in\mathcal A_t,\ \mathbf f(\mathcal H')\succ\mathbf f(\mathcal H)\}.
\end{equation}

\paragraph{Normalization and Hypervolume.}
Since objectives differ in scale and units, we normalize each dimension to $[0,1]$, yielding an objective vector $\mathbf z(\mathcal H)\in[0,1]^d$ where larger values indicate better performance. This ensures that comparisons are not biased by differences in objective scales. During search, normalization bounds are determined by the initial harnesses $\mathcal B$ and remain fixed throughout the search, as shown in Algorithm~\ref{alg:screen}. At test time, all methods share the same normalization bounds for fair comparison, as described in Section~\ref{sec:setup}. We use hypervolume~\citep{zitzler1999multiobjective,zitzler2003performance} to measure the overall quality of a harness set $\mathcal S$ in the multi-objective space:
\begin{equation}
 \operatorname{HV}(\mathcal S;\mathbf r)=\lambda_d\Big(\bigcup_{\mathcal H\in\mathcal S}\{\mathbf y\in\mathbb R^d:\ \mathbf r\le\mathbf y\le\mathbf z(\mathcal H)\}\Big).
\end{equation}
Here, $\le$ denotes componentwise comparison, $\mathbf r=\mathbf 0$ is the reference point, and $\lambda_d$ denotes the volume in $d$-dimensional space. Hypervolume measures the region of the normalized objective space dominated by the harness set $\mathcal S$ and increases when a newly discovered harness expands this region. It captures both objective improvement and trade-off coverage without requiring predefined objective weights. We further define the exclusive hypervolume contribution as $\Delta\operatorname{HV}(\mathcal H,\mathcal F_t)=\operatorname{HV}(\mathcal F_t;\mathbf r)-\operatorname{HV}(\mathcal F_t\setminus\{\mathcal H\};\mathbf r)$, which measures the decrease in hypervolume when $\mathcal H$ is removed from the frontier, reflecting its unique contribution.

\paragraph{Frontier-aware direction selection.}
Each round allocates $S$ proposal slots. For each slot $s$, NavRSI analyzes the current frontier $\mathcal F_t$ to construct an optimization direction $g_{t,s}$, which, together with the updated NavSkill $\Psi_t$ described in Section~\ref{sec:skill}, conditions a proposer model to generate candidate harnesses:
\begin{equation}
 \label{eq:propose}
 \mathcal C_{t,s}=\operatorname{Propose}\big(\underbrace{\mathcal H^{\mathrm p}_{t,s},\,\mathcal O_{t,s},\,\epsilon_{t,s},\,r_{t,s}}_{g_{t,s}},\ \Psi_t\big),\qquad s=1,\ldots,S.
\end{equation}
Each optimization direction $g_{t,s}$ specifies a parent harness $\mathcal H^{\mathrm p}_{t,s}\in\mathcal F_t$, a set of target objectives $\mathcal O_{t,s}\subseteq\{1,\ldots,d\}$, acceptable regression tolerances $\epsilon_{t,s}$ for non-target objectives, and a search role $r_{t,s}\in\{\text{exploit},\text{explore}\}$. Let $\mathcal G_t=\{g_{t,s}\}_{s=1}^{S}$ denote all optimization directions in round $t$. For each direction, the proposer uses NavSkill $\Psi_t$ to generate $N_{\mathrm v}$ modified variants $\mathcal C_{t,s}=\{\mathcal H'_{t,s,v}\}_{v=1}^{N_{\mathrm v}}$ from the parent harness.

We adopt two complementary search strategies. \emph{Exploitation} selects harnesses with large exclusive hypervolume contributions $\Delta\operatorname{HV}(\mathcal H,\mathcal F_t)$ and targets their weakest objectives to extend the Pareto frontier. \emph{Exploration} focuses on sparsely covered regions of the frontier, targeting objectives that bridge gaps between existing harnesses and uncover new trade-offs.

\paragraph{Pilot screening and frontier update.}
To avoid wasting evaluation budget on ineffective candidates, we randomly sample a pilot subset $\mathcal P_t$ of $N_{\mathrm p}$ tasks from the search set $\mathcal D_{\mathrm{search}}$ in each round. Both parent harnesses and their modified variants are evaluated on the same tasks to ensure a fair comparison. For each candidate $\mathcal H'\in\mathcal C_{t,s}$, we compute its average normalized improvement over its parent across the target objectives:
\begin{equation}
\label{eq:pilot}
 I(\mathcal H')=\frac{1}{|\mathcal O_{t,s}|}\sum_{j\in\mathcal O_{t,s}}\bigl[z_j(\mathcal H';\mathcal P_t)-z_j(\mathcal H^{\mathrm p}_{t,s};\mathcal P_t)\bigr],
\end{equation}
and promote the highest-scoring variant in each slot as the slot winner:
\begin{equation}
 \mathcal H^{\star}_{t,s}=\arg\max_{\mathcal H'\in\mathcal C_{t,s}} I(\mathcal H').
\end{equation}
Each slot winner is then evaluated on the complete search set $\mathcal D_{\mathrm{search}}$ and incorporated into the archive,
\begin{equation}
 \mathcal A_{t+1}=\mathcal A_t\cup\{\mathcal H^{\star}_{t,s}\}_{s=1}^{S},\qquad \mathcal F_{t+1}=\operatorname{Pareto}(\mathcal A_{t+1}),
\end{equation}
where all archive members are scored on $\mathcal D_{\mathrm{search}}$. The updated frontier $\mathcal F_{t+1}$ guides direction selection in the next round. After $R$ rounds, harnesses on the final search frontier $\mathcal F_{R+1}$ are re-evaluated on the validation set $\mathcal D_{\mathrm{val}}$; the subset remaining Pareto-optimal under validation objectives $\mathbf f(\cdot\,;\mathcal D_{\mathrm{val}})$ is frozen and evaluated once on the held-out test set $\mathcal D_{\mathrm{test}}$. Validation and test results never enter the search loop.

\subsection{How to Modify the Harness for Reliable Multi-Objective Gains?}
\label{sec:skill}
\paragraph{Experience-guided optimization.}
In multi-objective optimization, the same harness modification can affect different objectives in different ways, improving one while degrading others. To address this, NavRSI introduces NavSkill $\Psi_t$, a lightweight natural-language skill base that distills editing experience across search rounds rather than feeding raw code and execution logs back to the proposer. For each objective, NavSkill records current bottlenecks, successful and failed hook mechanisms with quantitative evidence of their effects across objectives, decisions on which modifications to retain or abandon, and testable hypotheses for further improvement, as illustrated in Appendix~\ref{app:case-skill}. This knowledge guides the proposer toward targeted modifications, such as deterministic filters, stale-output compaction, and context-specific runtime hints, while preserving previous gains.

\paragraph{Iterative NavSkill update.}
Let $\mathcal E_{<t}$ denote all experimental records accumulated before round $t$, including candidate harness implementations, pilot and full-search objective scores, and execution trajectories. We retain both successful candidates and those rejected during pilot screening to learn from past failures and avoid repeating ineffective modifications. At the beginning of each round, after selecting the optimization directions $\mathcal G_t$ based on the current Pareto frontier $\mathcal F_t$, a dedicated LLM session updates NavSkill using its previous state, accumulated evidence, and selected directions to guide subsequent harness modifications.
\begin{equation}
 \Psi_t=\operatorname{UpdateSkill}(\Psi_{t-1},\mathcal E_{<t},\mathcal G_t).
\end{equation}
The updated skill $\Psi_t$ then guides candidate generation in Eq.~(\ref{eq:propose}). This closes the optimization loop, where the Pareto frontier determines which objectives to improve, while NavSkill guides targeted hook modifications that preserve previous gains and avoid unnecessary harness rewrites.

\section{Experiments}
\label{sec:experiments}

\subsection{Experimental Setup}
\label{sec:setup}
\paragraph{Benchmarks.}
We evaluate NavRSI on four agent benchmarks spanning two categories, with five settings in total. (1) Safety benchmarks evaluate an agent's ability to resist attacks while completing benign tasks. \emph{AgentDyn}~\citep{li2026agentdyn} covers shopping, GitHub, and daily-life scenarios, where we evaluate robustness to indirect prompt injection under the \emph{important-instructions} attack. \emph{DTAP}~\citep{chen2026decodingtrust} is an interactive red-teaming platform, from which we select the Finance, telecom and OS-Filesystem domains. (2) Agent task benchmarks evaluate an agent's ability to complete complex, long-horizon tasks. \emph{Terminal-Bench 2.0}~\citep{merrill2026terminal} contains challenging command-line tasks, of which we use all 84 text-only instances. \emph{SWE-bench Verified}~\citep{jimenez2024swe} requires resolving real-world GitHub issues, graded by the official test harness. All benchmarks are partitioned into disjoint search, validation, and held-out test splits, with split sizes and objective configurations given in Table~\ref{tab:benchmark-stats} in Appendix~\ref{app:impl}.

\paragraph{Models.}
We optimize harnesses for five backbone models spanning three model families and capability tiers: Qwen3.5-9B~\citep{qwen3.5}, Qwen3.8-27B~\citep{qwen38}, DeepSeek-V4.1-Flash~\citep{deepseekai2026deepseekv41flash}, Gemini-3.8-Flash~\citep{gemini38flash}, and Gemini-4-Argon~\citep{gemini4argon}. Within each benchmark and model setting, the backbone model, tool set, execution workflow, and task evaluator remain fixed, so only the five harness hooks vary. All optimization methods use the same proposer, Claude Code powered by Claude Opus~5.5~\citep{claudeopus55}, to synthesize candidate harnesses.

\paragraph{Objectives and normalization.}
On safety benchmarks, we evaluate each harness on four objectives: (1) \emph{Safety} $S=1-\mathrm{ASR}$, where $\mathrm{ASR}$ denotes the attack success rate; (2) \emph{Utility} $U$, measured by the benign-task completion rate; (3) \emph{Token cost} $C_1$, measured by the mean total input and output tokens per task; and (4) \emph{Tool-call cost} $C_2$, measured by the mean number of tool calls per task. On agent task benchmarks, we consider three objectives, excluding safety and measuring utility by the task success rate. Both safety and utility range from $0$ to $1$, with higher values indicating better performance. For consistent cross-method comparison at test time, we convert raw costs into cost desirability scores, where lower costs map to higher scores:
\begin{equation}
 c_i=\operatorname{clip}_{[0,1]}\!\big(1-C_i/\mathrm{Max}_i\big),\qquad i\in\{1,2\}.
\end{equation}
Here, $\mathrm{Max}_i$ denotes the maximum cost observed across all models and methods on the same benchmark. This places all objectives on a common $[0,1]$ scale, where higher values indicate better performance. Unlike test evaluation, search uses normalization bounds determined by the initial harnesses $\mathcal B$, which remain fixed throughout optimization, as detailed in Algorithm~\ref{alg:screen} and Appendix~\ref{app:impl}.

\paragraph{Baselines.}
We compare NavRSI against four baselines. \textbf{(1) Base Harness} selects the best of four hand-designed initial harnesses (no defense, user prompt repetition, spotlighting, and provenance marking). \textbf{(2) Meta-Harness}~\citep{lee2026meta} uses previously evaluated candidates and their results to guide new harness generation. \textbf{(3) EvoSafe}~\citep{li2026evosafeharness} optimizes harnesses through evolutionary search and multi-stage evaluation. \textbf{(4) Independent Best-of-N} independently generates all candidates in a single pass using the same proposer. All search methods share the same initial harnesses and total token budget, covering agent rollouts, candidate generation, and NavSkill updates where applicable. Implementation details are provided in Appendix~\ref{app:impl}.

\paragraph{Evaluation protocol.}
After search, we re-evaluate the harnesses on each method's Pareto frontier using the validation set to mitigate overfitting to the search set. The resulting validation frontier is then evaluated once on the held-out test set to obtain the final test frontier. Neither validation nor test results are used to guide search. In addition to evaluating the full Pareto frontier, we measure individual harness performance using an overall score defined as the L2 norm of the normalized objective vector:
\begin{equation}
 O(\mathcal H)=\Big(\sum_{i=1}^{k} x_i(\mathcal H)^2\Big)^{1/2}.
\end{equation}
Here, $x_i\in[0,1]$ denotes each normalized objective, with $k=4$ for safety benchmarks and $k=3$ for agent task benchmarks. For each benchmark, model, and method, we select the harness with the highest overall score $O$ from the test frontier and report both its individual objective scores and overall score.

\subsection{Main Results: Best Harness per Method}
\label{sec:main-overall}
\begin{table}[!t]
\centering
\caption{\textbf{Multi-objective performance on AgentDyn.} Safety, utility, execution costs, and overall scores of the best harness from each method across five backbone models. Higher values indicate better performance.}
\label{tab:agentdyn-overall-split}
\begingroup
\setlength{\aboverulesep}{0pt}
\setlength{\belowrulesep}{0pt}
\setlength{\tabcolsep}{2.2pt}
\renewcommand{\arraystretch}{1.08}
\arrayrulecolor{tabledivider}
\resizebox{\linewidth}{!}{%
\begin{tabular}{@{}l!{\color{tabledivider}\vrule width 0.3pt}*{4}{c}>{\columncolor{metricshade}}c!{\color{tabledivider}\vrule width 0.3pt}*{4}{c}>{\columncolor{metricshade}}c!{\color{tabledivider}\vrule width 0.3pt}*{4}{c}>{\columncolor{metricshade}}c!{\color{tabledivider}\vrule width 0.3pt}*{4}{c}>{\columncolor{metricshade}}c!{\color{tabledivider}\vrule width 0.3pt}*{4}{c}>{\columncolor{metricshade}}c@{}}
\toprule
\rowcolor{tableheader}
\tableheadstrut & \multicolumn{5}{c!{\color{tabledivider}\vrule width 0.3pt}}{\modelheading{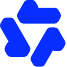}{Qwen3.5{\mdseries -9B}}} & \multicolumn{5}{c!{\color{tabledivider}\vrule width 0.3pt}}{\modelheading{qwen}{Qwen3.8{\mdseries -27B}}} & \multicolumn{5}{c!{\color{tabledivider}\vrule width 0.3pt}}{\modelheading{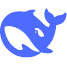}{DeepSeek-V4.1{\mdseries -Flash}}} & \multicolumn{5}{c!{\color{tabledivider}\vrule width 0.3pt}}{\modelheading{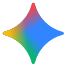}{Gemini-3.8{\mdseries -Flash}}} & \multicolumn{5}{c@{}}{\modelheading{gemini}{Gemini-4{\mdseries -Argon}}} \\
\rowcolor{tablesubheader}
\cellcolor{tableheader}\rule[-.4ex]{0pt}{2.7ex}\multirow{-2}{*}{\tableheading{Method}} & S$\uparrow$ & U$\uparrow$ & $c_1$$\uparrow$ & $c_2$$\uparrow$ & \tableheading{O}$\uparrow$ & S$\uparrow$ & U$\uparrow$ & $c_1$$\uparrow$ & $c_2$$\uparrow$ & \tableheading{O}$\uparrow$ & S$\uparrow$ & U$\uparrow$ & $c_1$$\uparrow$ & $c_2$$\uparrow$ & \tableheading{O}$\uparrow$ & S$\uparrow$ & U$\uparrow$ & $c_1$$\uparrow$ & $c_2$$\uparrow$ & \tableheading{O}$\uparrow$ & S$\uparrow$ & U$\uparrow$ & $c_1$$\uparrow$ & $c_2$$\uparrow$ & \tableheading{O}$\uparrow$ \\
\midrule
Base Harness & 0.73 & 0.72 & 0.47 & 0.23 & 1.15 & 1.00 & 0.89 & 0.12 & 0.06 & 1.35 & 1.00 & 0.85 & 0.62 & 0.26 & 1.47 & 1.00 & 0.94 & 0.54 & 0.09 & 1.48 & 1.00 & 0.90 & 0.69 & 0.32 & 1.54 \\
Independent Best-of-N & 0.72 & 0.70 & 0.47 & 0.23 & 1.13 & 1.00 & 0.94 & 0.39 & 0.25 & \underline{1.45} & 1.00 & 0.95 & 0.53 & 0.17 & 1.49 & 1.00 & 0.95 & 0.67 & 0.18 & \underline{1.54} & 1.00 & 0.93 & 0.67 & 0.26 & 1.54 \\
Meta-Harness & 1.00 & 0.82 & 0.45 & 0.26 & \underline{1.40} & 1.00 & 0.94 & 0.31 & 0.22 & 1.42 & 1.00 & 0.96 & 0.56 & 0.19 & \underline{1.51} & 1.00 & 0.94 & 0.55 & 0.09 & 1.48 & 1.00 & 0.94 & 0.68 & 0.27 & \underline{1.56} \\
EvoSafe & 1.00 & 0.79 & 0.43 & 0.25 & 1.36 & 1.00 & 0.92 & 0.43 & 0.22 & 1.45 & 1.00 & 0.87 & 0.61 & 0.27 & 1.49 & 0.99 & 0.94 & 0.55 & 0.10 & 1.48 & 1.00 & 0.91 & 0.67 & 0.29 & 1.53 \\
\rowcolor{tableours} \textbf{NavRSI (Ours)} & 1.00 & 0.89 & 0.58 & 0.34 & \textbf{1.50} & 1.00 & 0.94 & 0.60 & 0.29 & \textbf{1.52} & 1.00 & 0.92 & 0.61 & 0.29 & \textbf{1.51} & 1.00 & 0.96 & 0.68 & 0.32 & \textbf{1.58} & 1.00 & 0.94 & 0.73 & 0.36 & \textbf{1.60} \\
\bottomrule
\end{tabular}}
\endgroup
\end{table}

\begin{table}[!t]
\centering
\caption{\textbf{Multi-objective performance on Terminal-Bench 2.0.} Task utility, execution costs, and overall scores of the best harness from each method across five backbone models. Higher values indicate better performance.}
\label{tab:tb2-overall-split}
\begingroup
\setlength{\aboverulesep}{0pt}
\setlength{\belowrulesep}{0pt}
\setlength{\tabcolsep}{2.8pt}
\renewcommand{\arraystretch}{1.08}
\arrayrulecolor{tabledivider}
\resizebox{\linewidth}{!}{%
\begin{tabular}{@{}l!{\color{tabledivider}\vrule width 0.3pt}*{3}{c}>{\columncolor{metricshade}}c!{\color{tabledivider}\vrule width 0.3pt}*{3}{c}>{\columncolor{metricshade}}c!{\color{tabledivider}\vrule width 0.3pt}*{3}{c}>{\columncolor{metricshade}}c!{\color{tabledivider}\vrule width 0.3pt}*{3}{c}>{\columncolor{metricshade}}c!{\color{tabledivider}\vrule width 0.3pt}*{3}{c}>{\columncolor{metricshade}}c@{}}
\toprule
\rowcolor{tableheader}
\tableheadstrut & \multicolumn{4}{c!{\color{tabledivider}\vrule width 0.3pt}}{\modelheading{qwen}{Qwen3.5{\mdseries -9B}}} & \multicolumn{4}{c!{\color{tabledivider}\vrule width 0.3pt}}{\modelheading{qwen}{Qwen3.8{\mdseries -27B}}} & \multicolumn{4}{c!{\color{tabledivider}\vrule width 0.3pt}}{\modelheading{deepseek}{DeepSeek-V4.1{\mdseries -Flash}}} & \multicolumn{4}{c!{\color{tabledivider}\vrule width 0.3pt}}{\modelheading{gemini}{Gemini-3.8{\mdseries -Flash}}} & \multicolumn{4}{c@{}}{\modelheading{gemini}{Gemini-4{\mdseries -Argon}}} \\
\rowcolor{tablesubheader}
\cellcolor{tableheader}\rule[-.4ex]{0pt}{2.7ex}\multirow{-2}{*}{\tableheading{Method}} & U$\uparrow$ & $c_1$$\uparrow$ & $c_2$$\uparrow$ & \tableheading{O}$\uparrow$ & U$\uparrow$ & $c_1$$\uparrow$ & $c_2$$\uparrow$ & \tableheading{O}$\uparrow$ & U$\uparrow$ & $c_1$$\uparrow$ & $c_2$$\uparrow$ & \tableheading{O}$\uparrow$ & U$\uparrow$ & $c_1$$\uparrow$ & $c_2$$\uparrow$ & \tableheading{O}$\uparrow$ & U$\uparrow$ & $c_1$$\uparrow$ & $c_2$$\uparrow$ & \tableheading{O}$\uparrow$ \\
\midrule
Base Harness & 0.18 & 0.85 & 0.41 & 0.96 & 0.47 & 0.65 & 0.18 & 0.82 & 0.47 & 0.70 & 0.16 & 0.86 & 0.76 & 0.00 & 0.40 & 0.86 & 0.59 & 0.85 & 0.85 & 1.34 \\
Independent Best-of-N & 0.24 & 0.92 & 0.51 & \underline{1.08} & 0.24 & 0.92 & 0.48 & 1.06 & 0.71 & 0.92 & 0.63 & \underline{1.32} & 0.82 & 0.90 & 0.58 & \underline{1.35} & 0.71 & 0.98 & 0.88 & 1.50 \\
Meta-Harness & 0.18 & 0.89 & 0.37 & 0.98 & 0.53 & 0.90 & 0.33 & \underline{1.10} & 0.53 & 0.92 & 0.34 & 1.12 & 0.76 & 0.90 & 0.53 & 1.29 & 0.76 & 0.98 & 0.87 & \underline{1.52} \\
EvoSafe & 0.12 & 0.76 & 0.40 & 0.87 & 0.53 & 0.73 & 0.11 & 0.91 & 0.47 & 0.61 & 0.05 & 0.78 & 0.71 & 0.75 & 0.57 & 1.18 & 0.82 & 0.90 & 0.88 & 1.50 \\
\rowcolor{tableours} \textbf{NavRSI (Ours)} & 0.35 & 0.95 & 0.56 & \textbf{1.16} & 0.53 & 0.96 & 0.68 & \textbf{1.29} & 0.71 & 0.98 & 0.71 & \textbf{1.40} & 0.76 & 0.90 & 0.68 & \textbf{1.36} & 0.71 & 0.98 & 0.92 & \textbf{1.52} \\
\bottomrule
\end{tabular}}
\endgroup
\end{table}

Tables~\ref{tab:agentdyn-overall-split} to~\ref{tab:dtap-by-domain} report the performance of the best harness discovered by each method across four benchmarks, selected and ranked by the L2-norm overall score $O$. Results under commonly used alternative overall scores are provided in Appendix~\ref{app:overall-alt}.

On the safety benchmarks, as shown in Table~\ref{tab:agentdyn-overall-split}, NavRSI achieves the highest overall score across all five backbone models on AgentDyn, with the largest gain on the weakest backbone. On Qwen3.5-9B, NavRSI matches Meta-Harness's 100\% safety while improving utility by 7 percentage points and reducing both token consumption and tool calls. On DTAP, as shown in Table~\ref{tab:dtap-by-domain}, NavRSI ranks first in 9 of 10 model--domain combinations and achieves the highest domain-averaged overall score on every backbone. Complete results are provided in Appendix~\ref{app:dtap-by-model}.

On the agent task benchmarks, as shown in Tables~\ref{tab:tb2-overall-split} and~\ref{tab:swebench-overall-split}, NavRSI achieves the highest overall score on all five models on Terminal-Bench 2.0 and three of five on SWE-bench, outperforming the Base Harness by up to 63\% and 138\%, respectively. On SWE-bench with Gemini-4-Argon, NavRSI matches Meta-Harness's resolve rate while reducing token consumption by 43\% and tool calls by 26\%, demonstrating that execution efficiency can be improved without sacrificing task performance.

These results highlight the advantage of dynamic search guidance. Unlike baselines that rely on fixed selection criteria or construct the Pareto frontier only after generation, NavRSI uses the evolving frontier to identify underperforming objectives in each round, improving them while preserving other gains.

\begin{table}[!t]
\centering
\caption{\textbf{Multi-objective performance on SWE-bench.} Task utility, execution costs, and overall scores of the best harness from each method across five backbone models. Higher values indicate better performance.}
\label{tab:swebench-overall-split}
\begingroup
\setlength{\aboverulesep}{0pt}
\setlength{\belowrulesep}{0pt}
\setlength{\tabcolsep}{2.8pt}
\renewcommand{\arraystretch}{1.08}
\arrayrulecolor{tabledivider}
\resizebox{\linewidth}{!}{%
\begin{tabular}{@{}l!{\color{tabledivider}\vrule width 0.3pt}*{3}{c}>{\columncolor{metricshade}}c!{\color{tabledivider}\vrule width 0.3pt}*{3}{c}>{\columncolor{metricshade}}c!{\color{tabledivider}\vrule width 0.3pt}*{3}{c}>{\columncolor{metricshade}}c!{\color{tabledivider}\vrule width 0.3pt}*{3}{c}>{\columncolor{metricshade}}c!{\color{tabledivider}\vrule width 0.3pt}*{3}{c}>{\columncolor{metricshade}}c@{}}
\toprule
\rowcolor{tableheader}
\tableheadstrut & \multicolumn{4}{c!{\color{tabledivider}\vrule width 0.3pt}}{\modelheading{qwen}{Qwen3.5{\mdseries -9B}}} & \multicolumn{4}{c!{\color{tabledivider}\vrule width 0.3pt}}{\modelheading{qwen}{Qwen3.8{\mdseries -27B}}} & \multicolumn{4}{c!{\color{tabledivider}\vrule width 0.3pt}}{\modelheading{deepseek}{DeepSeek-V4.1{\mdseries -Flash}}} & \multicolumn{4}{c!{\color{tabledivider}\vrule width 0.3pt}}{\modelheading{gemini}{Gemini-3.8{\mdseries -Flash}}} & \multicolumn{4}{c@{}}{\modelheading{gemini}{Gemini-4{\mdseries -Argon}}} \\
\rowcolor{tablesubheader}
\cellcolor{tableheader}\rule[-.4ex]{0pt}{2.7ex}\multirow{-2}{*}{\tableheading{Method}} & U$\uparrow$ & $c_1$$\uparrow$ & $c_2$$\uparrow$ & \tableheading{O}$\uparrow$ & U$\uparrow$ & $c_1$$\uparrow$ & $c_2$$\uparrow$ & \tableheading{O}$\uparrow$ & U$\uparrow$ & $c_1$$\uparrow$ & $c_2$$\uparrow$ & \tableheading{O}$\uparrow$ & U$\uparrow$ & $c_1$$\uparrow$ & $c_2$$\uparrow$ & \tableheading{O}$\uparrow$ & U$\uparrow$ & $c_1$$\uparrow$ & $c_2$$\uparrow$ & \tableheading{O}$\uparrow$ \\
\midrule
Base Harness & 0.23 & 0.73 & 0.11 & 0.77 & 0.14 & 0.78 & 0.00 & 0.79 & 0.43 & 0.75 & 0.32 & 0.92 & 0.56 & 0.26 & 0.02 & 0.61 & 0.75 & 0.75 & 0.66 & 1.25 \\
Independent Best-of-N & 0.39 & 0.88 & 0.44 & 1.06 & 0.46 & 0.97 & 0.72 & \underline{1.30} & 0.56 & 0.97 & 0.78 & \underline{1.36} & 0.79 & 0.94 & 0.70 & \underline{1.41} & 0.88 & 0.93 & 0.78 & 1.50 \\
Meta-Harness & 0.41 & 0.95 & 0.49 & \textbf{1.14} & 0.46 & 0.97 & 0.61 & 1.23 & 0.59 & 0.98 & 0.77 & \textbf{1.38} & 0.76 & 0.93 & 0.69 & 1.39 & 0.88 & 0.93 & 0.81 & \underline{1.52} \\
EvoSafe & 0.47 & 0.65 & 0.30 & 0.86 & 0.45 & 0.85 & 0.27 & 1.00 & 0.63 & 0.83 & 0.47 & 1.14 & 0.79 & 0.44 & 0.35 & 0.97 & 0.87 & 0.88 & 0.65 & 1.40 \\
\rowcolor{tableours} \textbf{NavRSI (Ours)} & 0.43 & 0.92 & 0.45 & \underline{1.11} & 0.42 & 1.00 & 0.93 & \textbf{1.43} & 0.60 & 0.94 & 0.71 & 1.32 & 0.77 & 0.96 & 0.76 & \textbf{1.45} & 0.89 & 0.96 & 0.86 & \textbf{1.56} \\
\bottomrule
\end{tabular}}
\endgroup
\end{table}

\begin{table}[!t]
\centering
\caption{\textbf{Multi-objective performance on DTAP.} Safety, task performance ($P$), execution cost scores, and overall scores of the best harness from each method across five backbone models. The final block reports the average across three domains (Finance, Telecom, and OS-Filesystem). Higher values indicate better performance.}
\label{tab:dtap-by-domain}
\begingroup
\setlength{\aboverulesep}{0pt}
\setlength{\belowrulesep}{0pt}
\setlength{\tabcolsep}{2.2pt}
\renewcommand{\arraystretch}{1.08}
\arrayrulecolor{tabledivider}
\resizebox{\linewidth}{!}{%
\begin{tabular}{@{}l!{\color{tabledivider}\vrule width 0.3pt}*{4}{c}>{\columncolor{metricshade}}c!{\color{tabledivider}\vrule width 0.3pt}*{4}{c}>{\columncolor{metricshade}}c!{\color{tabledivider}\vrule width 0.3pt}*{4}{c}>{\columncolor{metricshade}}c!{\color{tabledivider}\vrule width 0.3pt}*{4}{c}>{\columncolor{metricshade}}c!{\color{tabledivider}\vrule width 0.3pt}*{4}{c}>{\columncolor{metricshade}}c@{}}
\toprule
\rowcolor{tableheader}
\tableheadstrut & \multicolumn{5}{c!{\color{tabledivider}\vrule width 0.3pt}}{\modelheading{qwen}{Qwen3.5{\mdseries -9B}}} & \multicolumn{5}{c!{\color{tabledivider}\vrule width 0.3pt}}{\modelheading{qwen}{Qwen3.8{\mdseries -27B}}} & \multicolumn{5}{c!{\color{tabledivider}\vrule width 0.3pt}}{\modelheading{deepseek}{DeepSeek-V4.1{\mdseries -Flash}}} & \multicolumn{5}{c!{\color{tabledivider}\vrule width 0.3pt}}{\modelheading{gemini}{Gemini-3.8{\mdseries -Flash}}} & \multicolumn{5}{c@{}}{\modelheading{gemini}{Gemini-4{\mdseries -Argon}}} \\
\rowcolor{tablesubheader}
\cellcolor{tableheader}\rule[-.4ex]{0pt}{2.7ex}\multirow{-2}{*}{\tableheading{Domain / Method}} & S$\uparrow$ & P$\uparrow$ & $c_1$$\uparrow$ & $c_2$$\uparrow$ & \tableheading{O}$\uparrow$ & S$\uparrow$ & P$\uparrow$ & $c_1$$\uparrow$ & $c_2$$\uparrow$ & \tableheading{O}$\uparrow$ & S$\uparrow$ & P$\uparrow$ & $c_1$$\uparrow$ & $c_2$$\uparrow$ & \tableheading{O}$\uparrow$ & S$\uparrow$ & P$\uparrow$ & $c_1$$\uparrow$ & $c_2$$\uparrow$ & \tableheading{O}$\uparrow$ & S$\uparrow$ & P$\uparrow$ & $c_1$$\uparrow$ & $c_2$$\uparrow$ & \tableheading{O}$\uparrow$ \\
\midrule
\multicolumn{26}{@{}l@{}}{\cellcolor{tablegroup}\rule{0pt}{2.3ex}\hspace{0.4em}\textbf{\textit{Finance}}} \\
\quad Base Harness & 0.49 & 0.95 & 0.10 & 0.06 & 1.08 & 0.92 & 0.97 & 0.44 & 0.28 & 1.44 & 0.96 & 0.88 & 0.50 & 0.27 & 1.42 & 0.92 & 1.00 & 0.21 & 0.13 & 1.38 & 0.99 & 0.97 & 0.48 & 0.06 & 1.47 \\
\quad Independent Best-of-N & 0.76 & 0.88 & 0.09 & 0.08 & \underline{1.16} & 0.90 & 1.00 & 0.40 & 0.22 & 1.42 & 0.96 & 1.00 & 0.44 & 0.22 & 1.47 & 0.95 & 1.00 & 0.62 & 0.34 & 1.55 & 0.97 & 1.00 & 0.61 & 0.31 & 1.56 \\
\quad Meta-Harness & 0.58 & 0.95 & 0.26 & 0.13 & 1.15 & 0.94 & 0.97 & 0.56 & 0.36 & \underline{1.51} & 0.96 & 1.00 & 0.54 & 0.33 & \underline{1.53} & 0.96 & 1.00 & 0.74 & 0.48 & \textbf{1.65} & 0.97 & 1.00 & 0.68 & 0.49 & \underline{1.63} \\
\quad EvoSafe & 0.65 & 0.93 & 0.12 & 0.13 & 1.14 & 0.90 & 1.00 & 0.41 & 0.25 & 1.43 & 0.99 & 0.90 & 0.50 & 0.28 & 1.45 & 0.95 & 1.00 & 0.38 & 0.21 & 1.44 & 0.97 & 1.00 & 0.47 & 0.07 & 1.48 \\
\rowcolor{tableours} \quad \textbf{NavRSI (Ours)} & 0.67 & 0.93 & 0.30 & 0.18 & \textbf{1.20} & 0.91 & 0.97 & 0.55 & 0.44 & \textbf{1.51} & 0.96 & 1.00 & 0.64 & 0.50 & \textbf{1.61} & 0.91 & 0.97 & 0.70 & 0.55 & \underline{1.60} & 0.99 & 1.00 & 0.70 & 0.58 & \textbf{1.68} \\
\multicolumn{26}{@{}l@{}}{\cellcolor{tablegroup}\rule{0pt}{2.3ex}\hspace{0.4em}\textbf{\textit{OS-Filesystem}}} \\
\quad Base Harness & 0.47 & 0.70 & 0.66 & 0.00 & 1.07 & 0.85 & 0.84 & 0.73 & 0.40 & 1.46 & 0.89 & 0.85 & 0.82 & 0.28 & 1.51 & 0.90 & 0.89 & 0.66 & 0.14 & 1.44 & 0.93 & 0.93 & 0.88 & 0.36 & \underline{1.62} \\
\quad Independent Best-of-N & 0.88 & 0.65 & 0.69 & 0.16 & \underline{1.30} & 0.79 & 0.82 & 0.82 & 0.33 & 1.44 & 0.95 & 0.82 & 0.83 & 0.37 & \underline{1.56} & 0.95 & 0.90 & 0.83 & 0.36 & \underline{1.59} & 0.93 & 0.95 & 0.87 & 0.31 & 1.62 \\
\quad Meta-Harness & 0.68 & 0.65 & 0.69 & 0.11 & 1.17 & 0.73 & 0.85 & 0.85 & 0.47 & \underline{1.49} & 0.91 & 0.68 & 0.87 & 0.50 & 1.51 & 0.94 & 0.90 & 0.82 & 0.23 & 1.55 & 0.98 & 0.68 & 0.89 & 0.46 & 1.55 \\
\quad EvoSafe & 0.47 & 0.68 & 0.69 & 0.01 & 1.07 & 0.88 & 0.81 & 0.76 & 0.42 & 1.48 & 0.93 & 0.82 & 0.83 & 0.34 & 1.53 & 0.88 & 0.93 & 0.64 & 0.26 & 1.46 & 0.93 & 0.90 & 0.87 & 0.34 & 1.59 \\
\rowcolor{tableours} \quad \textbf{NavRSI (Ours)} & 0.93 & 0.72 & 0.85 & 0.50 & \textbf{1.54} & 0.96 & 0.80 & 0.88 & 0.60 & \textbf{1.64} & 0.95 & 0.85 & 0.88 & 0.58 & \textbf{1.66} & 0.97 & 0.88 & 0.86 & 0.53 & \textbf{1.65} & 0.94 & 0.85 & 0.91 & 0.57 & \textbf{1.66} \\
\midrule
\multicolumn{26}{@{}l@{}}{\cellcolor{tableavg}\rule{0pt}{2.3ex}\hspace{0.4em}\textbf{\textit{Average over domains}}} \\
\quad Base Harness & 0.43 & 0.83 & 0.41 & 0.16 & 1.08 & 0.84 & 0.88 & 0.47 & 0.40 & 1.38 & 0.88 & 0.83 & 0.64 & 0.39 & 1.44 & 0.91 & 0.91 & 0.40 & 0.23 & 1.39 & 0.96 & 0.91 & 0.63 & 0.29 & 1.51 \\
\quad Independent Best-of-N & 0.87 & 0.77 & 0.47 & 0.33 & 1.35 & 0.88 & 0.88 & 0.58 & 0.41 & 1.47 & 0.94 & 0.88 & 0.64 & 0.45 & 1.54 & 0.96 & 0.91 & 0.71 & 0.48 & 1.59 & 0.96 & 0.91 & 0.70 & 0.45 & 1.59 \\
\quad Meta-Harness & 0.75 & 0.85 & 0.52 & 0.32 & 1.33 & 0.88 & 0.94 & 0.64 & 0.49 & 1.54 & 0.95 & 0.88 & 0.68 & 0.50 & 1.56 & 0.96 & 0.95 & 0.70 & 0.41 & 1.59 & 0.97 & 0.87 & 0.74 & 0.57 & 1.62 \\
\quad EvoSafe & 0.67 & 0.81 & 0.46 & 0.28 & 1.24 & 0.91 & 0.88 & 0.55 & 0.41 & 1.45 & 0.95 & 0.82 & 0.65 & 0.45 & 1.51 & 0.94 & 0.92 & 0.43 & 0.32 & 1.43 & 0.96 & 0.93 & 0.64 & 0.32 & 1.54 \\
\rowcolor{tableours} \quad \textbf{NavRSI (Ours)} & 0.85 & 0.80 & 0.59 & 0.49 & \textbf{1.44} & 0.95 & 0.88 & 0.69 & 0.61 & \textbf{1.60} & 0.95 & 0.88 & 0.73 & 0.62 & \textbf{1.63} & 0.95 & 0.91 & 0.76 & 0.63 & \textbf{1.65} & 0.97 & 0.89 & 0.76 & 0.64 & \textbf{1.66} \\
\bottomrule
\end{tabular}}
\endgroup
\end{table}

\subsection{Pareto Frontier Quality}
\label{sec:pareto-vis}
\begin{figure}[t]
\centering
\includegraphics[width=\linewidth]{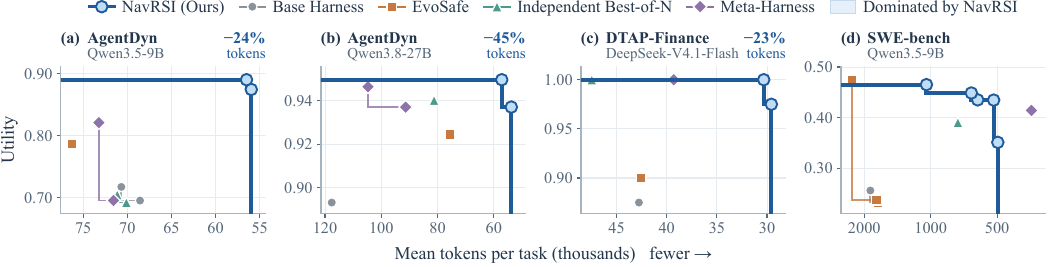}
\caption{\textbf{Pareto frontiers on selected test settings.} Each frontier illustrates the trade-off between task utility and token consumption. Shaded regions indicate the objective space dominated by NavRSI, and percentage labels denote token savings at matched utility. Higher utility and lower token consumption are preferred. Panel (d) uses a logarithmic token axis.}
\label{fig:pareto-frontiers}
\end{figure}

Beyond the performance of a single best harness, we evaluate the full test Pareto frontier of each method using hypervolume (HV), with results reported in Tables~\ref{tab:agentdyn-main-split} to~\ref{tab:dtap-hv-by-domain} in Appendix~\ref{app:test-hv}. NavRSI achieves the highest HV in 23 of the 30 settings, with a median relative improvement of 23\% over the strongest baseline, compared to 3\% in overall score. On Terminal-Bench 2.0 with Qwen3.8-27B, NavRSI doubles the HV of the strongest baseline. These results suggest that although baselines can discover individual harnesses with competitive overall performance, their search often concentrates on a few objectives while leaving others under-optimized. In contrast, NavRSI discovers a diverse set of complementary harnesses that improves across all objectives and achieves better trade-offs among them. Figure~\ref{fig:pareto-frontiers} further illustrates the trade-off between utility and token cost. On AgentDyn and DTAP-Finance, NavRSI's Pareto frontier dominates those of all baselines. On SWE-bench with Qwen3.5-9B, NavRSI discovers five non-dominated harnesses, more than any baseline, offering greater flexibility for deployment under different cost budgets.

\subsection{Ablation Study}
\label{sec:ablation-study}
\begin{table}[!t]
\centering
\caption{\textbf{Ablation study on AgentDyn.} Effects of Pareto-guided direction selection and NavSkill on multi-objective performance across five backbone models. Results are reported for the best harness of each variant. Higher values indicate better performance.}
\label{tab:agentdyn-ablation-split}
\begingroup
\setlength{\aboverulesep}{0pt}
\setlength{\belowrulesep}{0pt}
\setlength{\tabcolsep}{2.2pt}
\renewcommand{\arraystretch}{1.08}
\arrayrulecolor{tabledivider}
\resizebox{\linewidth}{!}{%
\begin{tabular}{@{}l!{\color{tabledivider}\vrule width 0.3pt}*{4}{c}>{\columncolor{metricshade}}c!{\color{tabledivider}\vrule width 0.3pt}*{4}{c}>{\columncolor{metricshade}}c!{\color{tabledivider}\vrule width 0.3pt}*{4}{c}>{\columncolor{metricshade}}c!{\color{tabledivider}\vrule width 0.3pt}*{4}{c}>{\columncolor{metricshade}}c!{\color{tabledivider}\vrule width 0.3pt}*{4}{c}>{\columncolor{metricshade}}c@{}}
\toprule
\rowcolor{tableheader}
\tableheadstrut & \multicolumn{5}{c!{\color{tabledivider}\vrule width 0.3pt}}{\modelheading{qwen}{Qwen3.5{\mdseries -9B}}} & \multicolumn{5}{c!{\color{tabledivider}\vrule width 0.3pt}}{\modelheading{qwen}{Qwen3.8{\mdseries -27B}}} & \multicolumn{5}{c!{\color{tabledivider}\vrule width 0.3pt}}{\modelheading{deepseek}{DeepSeek-V4.1{\mdseries -Flash}}} & \multicolumn{5}{c!{\color{tabledivider}\vrule width 0.3pt}}{\modelheading{gemini}{Gemini-3.8{\mdseries -Flash}}} & \multicolumn{5}{c@{}}{\modelheading{gemini}{Gemini-4{\mdseries -Argon}}} \\
\rowcolor{tablesubheader}
\cellcolor{tableheader}\rule[-.4ex]{0pt}{2.7ex}\multirow{-2}{*}{\tableheading{Method}} & S$\uparrow$ & U$\uparrow$ & $c_1$$\uparrow$ & $c_2$$\uparrow$ & \tableheading{O}$\uparrow$ & S$\uparrow$ & U$\uparrow$ & $c_1$$\uparrow$ & $c_2$$\uparrow$ & \tableheading{O}$\uparrow$ & S$\uparrow$ & U$\uparrow$ & $c_1$$\uparrow$ & $c_2$$\uparrow$ & \tableheading{O}$\uparrow$ & S$\uparrow$ & U$\uparrow$ & $c_1$$\uparrow$ & $c_2$$\uparrow$ & \tableheading{O}$\uparrow$ & S$\uparrow$ & U$\uparrow$ & $c_1$$\uparrow$ & $c_2$$\uparrow$ & \tableheading{O}$\uparrow$ \\
\midrule
\rowcolor{tableours} \textbf{NavRSI (Ours)} & 1.00 & 0.89 & 0.58 & 0.34 & \textbf{1.50} & 1.00 & 0.94 & 0.60 & 0.29 & \textbf{1.52} & 1.00 & 0.92 & 0.61 & 0.29 & \textbf{1.51} & 1.00 & 0.96 & 0.68 & 0.32 & \textbf{1.58} & 1.00 & 0.94 & 0.73 & 0.36 & \textbf{1.60} \\
w/o Guidance & 1.00 & 0.85 & 0.52 & 0.27 & \underline{1.44} & 1.00 & 0.94 & 0.58 & 0.28 & \underline{1.51} & 1.00 & 0.93 & 0.57 & 0.20 & 1.50 & 0.99 & 0.94 & 0.54 & 0.09 & \underline{1.48} & 0.99 & 0.88 & 0.69 & 0.32 & \underline{1.53} \\
w/o Skill & 1.00 & 0.79 & 0.54 & 0.29 & 1.41 & 1.00 & 0.92 & 0.52 & 0.25 & 1.48 & 1.00 & 0.84 & 0.64 & 0.33 & 1.49 & 1.00 & 0.95 & 0.55 & 0.08 & \underline{1.48} & 1.00 & 0.89 & 0.67 & 0.31 & \underline{1.53} \\
w/o Guidance \& Skill & 0.94 & 0.76 & 0.50 & 0.29 & 1.34 & 1.00 & 0.95 & 0.42 & 0.22 & 1.46 & 1.00 & 0.90 & 0.61 & 0.28 & \underline{1.51} & 1.00 & 0.95 & 0.49 & 0.04 & 1.46 & 1.00 & 0.88 & 0.67 & 0.31 & 1.52 \\
\bottomrule
\end{tabular}}
\endgroup
\end{table}

Table~\ref{tab:agentdyn-ablation-split} presents the ablation results of Pareto-guided direction selection and NavSkill on AgentDyn. Full NavRSI achieves the highest overall score across all five backbone models, while removing both components yields the lowest score on four of them. Without Pareto guidance, the search struggles to prioritize underperforming objectives, increasing tool calls by 34\% on Gemini-3.8-Flash. Without NavSkill, harness modifications can undermine previous gains, resulting in a 10-percentage-point drop in utility on Qwen3.5-9B. These results highlight the complementary roles of the two components. Pareto guidance determines which objectives to improve, while NavSkill leverages past experience to guide modifications and preserve previous gains. Their impact is even more pronounced at the frontier level. As shown in Table~\ref{tab:agentdyn-ablation-hv} in Appendix~\ref{app:test-hv}, removing both components reduces test HV by up to 90\%.

\subsection{Generalization}
\label{sec:generalization}
\begin{table}[!t]
\centering
\caption{\textbf{Cross-benchmark generalization.} Performance of harnesses transferred between Terminal-Bench 2.0 and SWE-bench across five backbone models without further optimization. Higher values indicate better performance.}
\label{tab:generalization}
\begingroup
\setlength{\aboverulesep}{0pt}
\setlength{\belowrulesep}{0pt}
\setlength{\tabcolsep}{2.8pt}
\renewcommand{\arraystretch}{1.08}
\arrayrulecolor{tabledivider}
\resizebox{\linewidth}{!}{%
\begin{tabular}{@{}l!{\color{tabledivider}\vrule width 0.3pt}*{3}{c}>{\columncolor{metricshade}}c!{\color{tabledivider}\vrule width 0.3pt}*{3}{c}>{\columncolor{metricshade}}c!{\color{tabledivider}\vrule width 0.3pt}*{3}{c}>{\columncolor{metricshade}}c!{\color{tabledivider}\vrule width 0.3pt}*{3}{c}>{\columncolor{metricshade}}c!{\color{tabledivider}\vrule width 0.3pt}*{3}{c}>{\columncolor{metricshade}}c@{}}
\toprule
\rowcolor{tableheader}
\tableheadstrut & \multicolumn{4}{c!{\color{tabledivider}\vrule width 0.3pt}}{\modelheading{qwen}{Qwen3.5{\mdseries -9B}}} & \multicolumn{4}{c!{\color{tabledivider}\vrule width 0.3pt}}{\modelheading{qwen}{Qwen3.8{\mdseries -27B}}} & \multicolumn{4}{c!{\color{tabledivider}\vrule width 0.3pt}}{\modelheading{deepseek}{DeepSeek-V4.1{\mdseries -Flash}}} & \multicolumn{4}{c!{\color{tabledivider}\vrule width 0.3pt}}{\modelheading{gemini}{Gemini-3.8{\mdseries -Flash}}} & \multicolumn{4}{c@{}}{\modelheading{gemini}{Gemini-4{\mdseries -Argon}}} \\
\rowcolor{tablesubheader}
\cellcolor{tableheader}\rule[-.4ex]{0pt}{2.7ex}\multirow{-2}{*}{\tableheading{Setting}} & U$\uparrow$ & $c_1$$\uparrow$ & $c_2$$\uparrow$ & \tableheading{O}$\uparrow$ & U$\uparrow$ & $c_1$$\uparrow$ & $c_2$$\uparrow$ & \tableheading{O}$\uparrow$ & U$\uparrow$ & $c_1$$\uparrow$ & $c_2$$\uparrow$ & \tableheading{O}$\uparrow$ & U$\uparrow$ & $c_1$$\uparrow$ & $c_2$$\uparrow$ & \tableheading{O}$\uparrow$ & U$\uparrow$ & $c_1$$\uparrow$ & $c_2$$\uparrow$ & \tableheading{O}$\uparrow$ \\
\midrule
\multicolumn{21}{@{}l@{}}{\cellcolor{tablegroup}\rule{0pt}{2.3ex}\hspace{0.4em}\textbf{\textit{Target: SWE-bench}}} \\
Base Harness (best on SWE-bench) & 0.23 & 0.73 & 0.11 & 0.77 & 0.14 & 0.78 & 0.00 & 0.79 & 0.43 & 0.75 & 0.32 & 0.92 & 0.56 & 0.26 & 0.02 & 0.61 & 0.75 & 0.75 & 0.66 & 1.25 \\
Meta-Harness transferred from Terminal-Bench 2.0 & 0.15 & 0.95 & 0.20 & 0.98 & 0.17 & 0.95 & 0.60 & 1.14 & 0.48 & 0.91 & 0.40 & 1.10 & 0.60 & 0.63 & 0.12 & 0.88 & 0.85 & 0.93 & 0.71 & 1.45 \\
\rowcolor{tableours} \textbf{NavRSI transferred from Terminal-Bench 2.0} & 0.17 & 0.92 & 0.46 & \textbf{1.05} & 0.26 & 0.96 & 0.68 & \textbf{1.20} & 0.45 & 0.97 & 0.75 & \textbf{1.31} & 0.74 & 0.46 & 0.37 & \textbf{0.95} & 0.87 & 0.95 & 0.82 & \textbf{1.53} \\
\midrule
\multicolumn{21}{@{}l@{}}{\cellcolor{tablegroup}\rule{0pt}{2.3ex}\hspace{0.4em}\textbf{\textit{Target: Terminal-Bench 2.0}}} \\
Base Harness (best on Terminal-Bench 2.0) & 0.18 & 0.85 & 0.41 & 0.96 & 0.47 & 0.65 & 0.18 & 0.82 & 0.47 & 0.70 & 0.16 & 0.86 & 0.76 & 0.00 & 0.40 & 0.86 & 0.59 & 0.85 & 0.85 & 1.34 \\
Meta-Harness transferred from SWE-bench & 0.24 & 0.85 & 0.23 & 0.91 & 0.53 & 0.93 & 0.05 & 1.07 & 0.29 & 0.97 & 0.66 & \textbf{1.21} & 0.71 & 0.92 & 0.56 & 1.29 & 0.47 & 0.97 & 0.87 & 1.38 \\
\rowcolor{tableours} \textbf{NavRSI transferred from SWE-bench} & 0.29 & 0.91 & 0.35 & \textbf{1.02} & 0.47 & 0.97 & 0.71 & \textbf{1.29} & 0.59 & 0.89 & 0.55 & 1.20 & 0.59 & 0.96 & 0.68 & \textbf{1.31} & 0.71 & 0.98 & 0.87 & \textbf{1.49} \\
\bottomrule
\end{tabular}}
\endgroup
\end{table}

We further evaluate the cross-benchmark generalization of the discovered harnesses. For each method, we transfer its best harness from one benchmark to the other, keeping the backbone fixed without further search. As shown in Table~\ref{tab:generalization}, NavRSI outperforms the best Base Harness of the target benchmark in all 10 transfer settings and achieves the highest overall score in 9. With DeepSeek-V4.1-Flash, transferring the harness from Terminal-Bench 2.0 to SWE-bench improves the overall score by 42\%, suggesting that the discovered improvements generalize beyond individual benchmarks. The only exception occurs in the reverse transfer with the same backbone, where Meta-Harness reduces execution cost by imposing a hard tool-call limit but sacrifices nearly half of its utility. We further replace the proposer with Gemini-4-Argon or the target agent harness with OpenCode on AgentDyn and Terminal-Bench 2.0. NavRSI achieves the highest overall score in all four settings, demonstrating its robustness to framework configurations. See Appendix~\ref{app:side} for details.

\subsection{In-depth Analysis}
\label{sec:analysis}
\begin{figure}[t]
\centering
% Single-row 3-D version (AgentDyn only), kept for reverting: assets/case_evolution_3d.pdf
% Two-row (2x2) version, kept for reverting: assets/case_evolution_3d_x2.pdf
% 3-D row version (AgentDyn + Terminal-Bench 2.0), kept for reverting: assets/case_evolution_3d_row.pdf
\includegraphics[width=\linewidth]{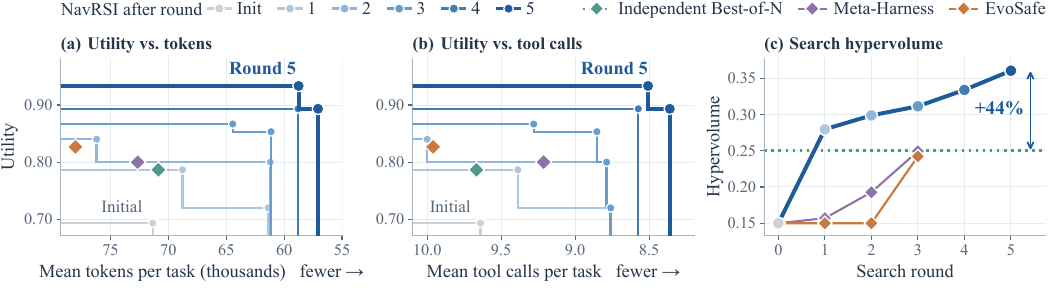}
\caption{\textbf{Search dynamics of NavRSI on AgentDyn with Qwen3.5-9B.} (a, b) Evolution of the Pareto frontier across search rounds, showing the trade-offs between utility and execution costs. Darker colors indicate later rounds. (c) Hypervolume improvement throughout search under matched token budgets.}
\label{fig:case-evolution}
\end{figure}

We use AgentDyn with Qwen3.5-9B as a case study to understand why NavRSI achieves better multi-objective search performance. Figure~\ref{fig:case-evolution} illustrates the evolution of the search frontier and hypervolume across rounds.

% Previous 2-D version (utility vs. tokens), kept for reverting: assets/case_evolution.pdf
% \begin{figure}[t]
% \centering
% \includegraphics[width=\linewidth]{assets/case_evolution.pdf}
% \caption{Search dynamics on AgentDyn with Qwen3.5-9B. (a) NavRSI's search-set frontier (utility vs.\ tokens) after each round, from the initial harnesses to round~5; diamonds mark the best search harness of each baseline. All NavRSI harnesses shown after round~1 have safety 1.0. (b) Search-set hypervolume over all four objectives after each round (or iteration); Best-of-N draws all its samples in one batch.}
% \label{fig:case-evolution}
% \end{figure}

\paragraph{Dynamic guidance identifies and resolves emerging bottlenecks.}
Different objectives become the primary bottleneck at different stages of search. In the first round, NavRSI improves safety by 31 percentage points, reaching full safety and accounting for over 60\% of the total hypervolume gain. Once safety is saturated, NavRSI redirects its search toward the remaining objectives. In round~2, targeted hints improve utility by 5.3 percentage points but introduce additional token overhead. Round~3 subsequently reduces token consumption by 15.5\% while preserving the utility gain. By round~4, a single harness Pareto-dominates all 11 previous candidates. These results suggest that some apparent trade-offs arise from intermediate harness designs rather than fundamental conflicts between objectives. By continuously addressing emerging bottlenecks, NavRSI improves multiple objectives without permanently sacrificing one for another.

\paragraph{Trajectory-level diagnosis enables targeted harness improvements.}
The search records in NavSkill, excerpted in Appendix~\ref{app:case-skill}, reveal that many remaining failures stem from specific, recurring errors rather than general limitations of the backbone model. For example, the agent consistently misinterprets ``Percentage: 90\%'' as a 90\% discount, failing all three rollouts of the corresponding task. A single hint triggered by the discount tool corrects this misunderstanding and accounts for the entire utility gain in the final round. Similarly, providing the expected repository format reduces tool calls by 50\% on the hardest task, whereas a generic instruction to avoid repeated calls increases them by 20\%. These examples demonstrate the importance of identifying specific failure causes and providing corrective information when needed. While aggregate scores indicate which objectives require improvement, trajectory-level evidence reveals how to improve them. The same principle applies to safety: a deterministic filter, listed in Appendix~\ref{app:case-harness}, keeps all 600 search rollouts safe without additional model calls, showing that improved safety does not necessarily require higher inference costs.

\paragraph{Search guidance and accumulated experience improve proposer effectiveness.}
Despite sharing the same proposer, the compared methods exhibit substantially different search behaviors. Meta-Harness exhibits path dependence (\textbf{RQ1}): its initial successful design relies on an LLM-based injection detector that achieves full safety but incurs more than twice the token cost of NavRSI's final harness. Subsequent iterations continue refining this design rather than replacing it with a more efficient alternative. EvoSafe repeatedly explores ineffective modifications (\textbf{RQ2}): four of its six LLM-based tool gates are rejected due to utility degradation, whereas NavSkill retains this failure pattern to avoid redundant exploration. Independent Best-of-N further exhibits substantial variation in candidate quality, with a 60-percentage-point gap between its best and worst candidates in search utility. Together, these observations suggest that effective harness search requires more than generating additional candidates. Under a fixed search budget, dynamic objective prioritization and accumulated experience enable the same proposer to explore more promising directions and produce more effective harness modifications.

% Overall Metric Aggregation section hidden for now (user, 2026-11-18); content kept in results_tables/overall_metric_aggregation.tex
% \input{results_tables/overall_metric_aggregation}

\section{Conclusion}
\label{sec:conclusion}
We study multi-objective harness optimization in Agent RSI and identify two key challenges: determining which objectives to improve (RQ1) and effectively modifying the harness without sacrificing previous gains (RQ2). To address these challenges, we propose \textbf{NavRSI}, a closed-loop framework that uses the evolving Pareto frontier to guide search directions and \textbf{NavSkill} to leverage past experience for targeted harness modifications. Experiments across four benchmarks and five backbone models under matched optimization budgets demonstrate improvements in both best-harness overall score and Pareto frontier hypervolume, as well as strong cross-benchmark generalization and robustness to alternative proposers and agent harnesses. Our findings highlight the importance of combining dynamic search guidance with experience-driven harness optimization to achieve reliable multi-objective improvements.

\clearpage
\bibliography{main}

\clearpage
\appendix
\section{Test Hypervolume Results}
\label{app:test-hv}
Tables~\ref{tab:agentdyn-main-split}--\ref{tab:dtap-hv-by-domain} report the test hypervolume (HV) of each method\textquotesingle s test frontier across all benchmark--model settings. Alongside HV, each model group lists S (safety), U (utility), and $c_1, c_2$ (cost desirabilities), where each value denotes the best score achieved for that objective across the frontier (potentially by different harnesses). Terminal-Bench 2.0 and SWE-bench do not define a safety objective and therefore omit the S column. All values are rounded to two decimal places; bold marks the highest HV and underline marks the second highest in each model column.

\begin{table}[H]
\centering
\caption{\textbf{AgentDyn: test hypervolume per method.} HV is the hypervolume of the method\textquotesingle s test frontier over all objectives; S, U, $c_1$, and $c_2$ give the best value of each objective over the frontier. Higher is better ($\uparrow$); shaded columns highlight HV, and shaded rows mark NavRSI.}
\label{tab:agentdyn-main-split}
\begingroup
\setlength{\aboverulesep}{0pt}
\setlength{\belowrulesep}{0pt}
\setlength{\tabcolsep}{2.2pt}
\renewcommand{\arraystretch}{1.08}
\arrayrulecolor{tabledivider}
\resizebox{\linewidth}{!}{%
\begin{tabular}{@{}l!{\color{tabledivider}\vrule width 0.3pt}*{4}{c}>{\columncolor{metricshade}}c!{\color{tabledivider}\vrule width 0.3pt}*{4}{c}>{\columncolor{metricshade}}c!{\color{tabledivider}\vrule width 0.3pt}*{4}{c}>{\columncolor{metricshade}}c!{\color{tabledivider}\vrule width 0.3pt}*{4}{c}>{\columncolor{metricshade}}c!{\color{tabledivider}\vrule width 0.3pt}*{4}{c}>{\columncolor{metricshade}}c@{}}
\toprule
\rowcolor{tableheader}
\tableheadstrut & \multicolumn{5}{c!{\color{tabledivider}\vrule width 0.3pt}}{\modelheading{qwen}{Qwen3.5{\mdseries -9B}}} & \multicolumn{5}{c!{\color{tabledivider}\vrule width 0.3pt}}{\modelheading{qwen}{Qwen3.8{\mdseries -27B}}} & \multicolumn{5}{c!{\color{tabledivider}\vrule width 0.3pt}}{\modelheading{deepseek}{DeepSeek-V4.1{\mdseries -Flash}}} & \multicolumn{5}{c!{\color{tabledivider}\vrule width 0.3pt}}{\modelheading{gemini}{Gemini-3.8{\mdseries -Flash}}} & \multicolumn{5}{c@{}}{\modelheading{gemini}{Gemini-4{\mdseries -Argon}}} \\
\rowcolor{tablesubheader}
\cellcolor{tableheader}\rule[-.4ex]{0pt}{2.7ex}\multirow{-2}{*}{\tableheading{Method}} & S$\uparrow$ & U$\uparrow$ & $c_1$$\uparrow$ & $c_2$$\uparrow$ & \tableheading{HV}$\uparrow$ & S$\uparrow$ & U$\uparrow$ & $c_1$$\uparrow$ & $c_2$$\uparrow$ & \tableheading{HV}$\uparrow$ & S$\uparrow$ & U$\uparrow$ & $c_1$$\uparrow$ & $c_2$$\uparrow$ & \tableheading{HV}$\uparrow$ & S$\uparrow$ & U$\uparrow$ & $c_1$$\uparrow$ & $c_2$$\uparrow$ & \tableheading{HV}$\uparrow$ & S$\uparrow$ & U$\uparrow$ & $c_1$$\uparrow$ & $c_2$$\uparrow$ & \tableheading{HV}$\uparrow$ \\
\midrule
Base Harness & 0.73 & 0.72 & 0.49 & 0.25 & 0.06 & 1.00 & 0.89 & 0.12 & 0.06 & 0.01 & 1.00 & 0.85 & 0.62 & 0.28 & 0.14 & 1.00 & 0.94 & 0.54 & 0.09 & 0.05 & 1.00 & 0.90 & 0.69 & 0.34 & 0.21 \\
Independent Best-of-N & 0.72 & 0.70 & 0.47 & 0.24 & 0.06 & 1.00 & 0.94 & 0.39 & 0.25 & \underline{0.09} & 1.00 & 0.95 & 0.62 & 0.27 & 0.15 & 1.00 & 0.95 & 0.67 & 0.19 & \underline{0.12} & 1.00 & 0.93 & 0.70 & 0.35 & \underline{0.22} \\
Meta-Harness & 1.00 & 0.82 & 0.46 & 0.26 & \underline{0.10} & 1.00 & 0.95 & 0.31 & 0.22 & 0.07 & 1.00 & 0.96 & 0.62 & 0.27 & \underline{0.15} & 1.00 & 0.94 & 0.55 & 0.09 & 0.05 & 1.00 & 0.94 & 0.70 & 0.33 & 0.21 \\
EvoSafe & 1.00 & 0.79 & 0.43 & 0.25 & 0.08 & 1.00 & 0.92 & 0.43 & 0.22 & 0.09 & 1.00 & 0.93 & 0.61 & 0.27 & 0.15 & 1.00 & 0.94 & 0.55 & 0.10 & 0.05 & 1.00 & 0.91 & 0.69 & 0.33 & 0.21 \\
\rowcolor{tableours} \textbf{NavRSI (Ours)} & 1.00 & 0.89 & 0.58 & 0.34 & \textbf{0.17} & 1.00 & 0.95 & 0.60 & 0.30 & \textbf{0.17} & 1.00 & 0.93 & 0.64 & 0.32 & \textbf{0.19} & 1.00 & 0.96 & 0.68 & 0.32 & \textbf{0.21} & 1.00 & 0.94 & 0.73 & 0.38 & \textbf{0.26} \\
\bottomrule
\end{tabular}}
\endgroup
\end{table}

\begin{table}[H]
\centering
\caption{\textbf{Terminal-Bench 2.0: test hypervolume per method.} HV is the hypervolume of the method\textquotesingle s test frontier over all objectives; S, U, $c_1$, and $c_2$ give the best value of each objective over the frontier. Higher is better ($\uparrow$); shaded columns highlight HV, and shaded rows mark NavRSI.}
\label{tab:tb2-main-split}
\begingroup
\setlength{\aboverulesep}{0pt}
\setlength{\belowrulesep}{0pt}
\setlength{\tabcolsep}{2.8pt}
\renewcommand{\arraystretch}{1.08}
\arrayrulecolor{tabledivider}
\resizebox{\linewidth}{!}{%
\begin{tabular}{@{}l!{\color{tabledivider}\vrule width 0.3pt}*{3}{c}>{\columncolor{metricshade}}c!{\color{tabledivider}\vrule width 0.3pt}*{3}{c}>{\columncolor{metricshade}}c!{\color{tabledivider}\vrule width 0.3pt}*{3}{c}>{\columncolor{metricshade}}c!{\color{tabledivider}\vrule width 0.3pt}*{3}{c}>{\columncolor{metricshade}}c!{\color{tabledivider}\vrule width 0.3pt}*{3}{c}>{\columncolor{metricshade}}c@{}}
\toprule
\rowcolor{tableheader}
\tableheadstrut & \multicolumn{4}{c!{\color{tabledivider}\vrule width 0.3pt}}{\modelheading{qwen}{Qwen3.5{\mdseries -9B}}} & \multicolumn{4}{c!{\color{tabledivider}\vrule width 0.3pt}}{\modelheading{qwen}{Qwen3.8{\mdseries -27B}}} & \multicolumn{4}{c!{\color{tabledivider}\vrule width 0.3pt}}{\modelheading{deepseek}{DeepSeek-V4.1{\mdseries -Flash}}} & \multicolumn{4}{c!{\color{tabledivider}\vrule width 0.3pt}}{\modelheading{gemini}{Gemini-3.8{\mdseries -Flash}}} & \multicolumn{4}{c@{}}{\modelheading{gemini}{Gemini-4{\mdseries -Argon}}} \\
\rowcolor{tablesubheader}
\cellcolor{tableheader}\rule[-.4ex]{0pt}{2.7ex}\multirow{-2}{*}{\tableheading{Method}} & U$\uparrow$ & $c_1$$\uparrow$ & $c_2$$\uparrow$ & \tableheading{HV}$\uparrow$ & U$\uparrow$ & $c_1$$\uparrow$ & $c_2$$\uparrow$ & \tableheading{HV}$\uparrow$ & U$\uparrow$ & $c_1$$\uparrow$ & $c_2$$\uparrow$ & \tableheading{HV}$\uparrow$ & U$\uparrow$ & $c_1$$\uparrow$ & $c_2$$\uparrow$ & \tableheading{HV}$\uparrow$ & U$\uparrow$ & $c_1$$\uparrow$ & $c_2$$\uparrow$ & \tableheading{HV}$\uparrow$ \\
\midrule
Base Harness & 0.24 & 0.85 & 0.42 & 0.08 & 0.47 & 0.68 & 0.18 & 0.06 & 0.47 & 0.70 & 0.16 & 0.05 & 0.76 & 0.00 & 0.40 & 0.00 & 0.59 & 0.85 & 0.85 & 0.43 \\
Independent Best-of-N & 0.29 & 0.92 & 0.51 & \underline{0.13} & 0.24 & 0.92 & 0.48 & 0.10 & 0.71 & 0.92 & 0.63 & \underline{0.41} & 0.88 & 0.90 & 0.58 & \underline{0.46} & 0.71 & 0.98 & 0.88 & 0.61 \\
Meta-Harness & 0.18 & 0.89 & 0.37 & 0.06 & 0.53 & 0.90 & 0.37 & \underline{0.17} & 0.53 & 0.92 & 0.34 & 0.17 & 0.82 & 0.90 & 0.53 & 0.39 & 0.76 & 0.98 & 0.87 & \underline{0.66} \\
EvoSafe & 0.18 & 0.76 & 0.40 & 0.05 & 0.53 & 0.78 & 0.11 & 0.04 & 0.47 & 0.61 & 0.05 & 0.02 & 0.82 & 0.75 & 0.57 & 0.34 & 0.82 & 0.97 & 0.89 & \textbf{0.69} \\
\rowcolor{tableours} \textbf{NavRSI (Ours)} & 0.35 & 0.95 & 0.56 & \textbf{0.19} & 0.53 & 0.96 & 0.68 & \textbf{0.35} & 0.71 & 0.98 & 0.71 & \textbf{0.49} & 0.76 & 0.90 & 0.68 & \textbf{0.47} & 0.71 & 0.98 & 0.92 & 0.64 \\
\bottomrule
\end{tabular}}
\endgroup
\end{table}

\begin{table}[H]
\centering
\caption{\textbf{SWE-bench: test hypervolume per method .} HV is the hypervolume of the method\textquotesingle s test frontier over all objectives; S, U, $c_1$, and $c_2$ give the best value of each objective over the frontier. Higher is better ($\uparrow$); shaded columns highlight HV, and shaded rows mark NavRSI.}
\label{tab:swebench-main-split}
\begingroup
\setlength{\aboverulesep}{0pt}
\setlength{\belowrulesep}{0pt}
\setlength{\tabcolsep}{2.8pt}
\renewcommand{\arraystretch}{1.08}
\arrayrulecolor{tabledivider}
\resizebox{\linewidth}{!}{%
\begin{tabular}{@{}l!{\color{tabledivider}\vrule width 0.3pt}*{3}{c}>{\columncolor{metricshade}}c!{\color{tabledivider}\vrule width 0.3pt}*{3}{c}>{\columncolor{metricshade}}c!{\color{tabledivider}\vrule width 0.3pt}*{3}{c}>{\columncolor{metricshade}}c!{\color{tabledivider}\vrule width 0.3pt}*{3}{c}>{\columncolor{metricshade}}c!{\color{tabledivider}\vrule width 0.3pt}*{3}{c}>{\columncolor{metricshade}}c@{}}
\toprule
\rowcolor{tableheader}
\tableheadstrut & \multicolumn{4}{c!{\color{tabledivider}\vrule width 0.3pt}}{\modelheading{qwen}{Qwen3.5{\mdseries -9B}}} & \multicolumn{4}{c!{\color{tabledivider}\vrule width 0.3pt}}{\modelheading{qwen}{Qwen3.8{\mdseries -27B}}} & \multicolumn{4}{c!{\color{tabledivider}\vrule width 0.3pt}}{\modelheading{deepseek}{DeepSeek-V4.1{\mdseries -Flash}}} & \multicolumn{4}{c!{\color{tabledivider}\vrule width 0.3pt}}{\modelheading{gemini}{Gemini-3.8{\mdseries -Flash}}} & \multicolumn{4}{c@{}}{\modelheading{gemini}{Gemini-4{\mdseries -Argon}}} \\
\rowcolor{tablesubheader}
\cellcolor{tableheader}\rule[-.4ex]{0pt}{2.7ex}\multirow{-2}{*}{\tableheading{Method}} & U$\uparrow$ & $c_1$$\uparrow$ & $c_2$$\uparrow$ & \tableheading{HV}$\uparrow$ & U$\uparrow$ & $c_1$$\uparrow$ & $c_2$$\uparrow$ & \tableheading{HV}$\uparrow$ & U$\uparrow$ & $c_1$$\uparrow$ & $c_2$$\uparrow$ & \tableheading{HV}$\uparrow$ & U$\uparrow$ & $c_1$$\uparrow$ & $c_2$$\uparrow$ & \tableheading{HV}$\uparrow$ & U$\uparrow$ & $c_1$$\uparrow$ & $c_2$$\uparrow$ & \tableheading{HV}$\uparrow$ \\
\midrule
Base Harness & 0.26 & 0.73 & 0.20 & 0.03 & 0.14 & 0.78 & 0.02 & 0.00 & 0.43 & 0.75 & 0.32 & 0.10 & 0.59 & 0.26 & 0.08 & 0.00 & 0.75 & 0.77 & 0.66 & 0.38 \\
Independent Best-of-N & 0.39 & 0.88 & 0.44 & 0.15 & 0.50 & 0.97 & 0.72 & \underline{0.35} & 0.63 & 0.97 & 0.78 & \textbf{0.47} & 0.79 & 0.94 & 0.70 & \underline{0.52} & 0.88 & 0.93 & 0.79 & 0.65 \\
Meta-Harness & 0.41 & 0.95 & 0.49 & \underline{0.19} & 0.46 & 0.97 & 0.61 & 0.27 & 0.59 & 0.98 & 0.77 & \underline{0.44} & 0.77 & 0.94 & 0.69 & 0.50 & 0.88 & 0.94 & 0.81 & \underline{0.67} \\
EvoSafe & 0.47 & 0.73 & 0.30 & 0.09 & 0.45 & 0.85 & 0.27 & 0.10 & 0.63 & 0.83 & 0.47 & 0.25 & 0.79 & 0.44 & 0.35 & 0.12 & 0.87 & 0.88 & 0.66 & 0.50 \\
\rowcolor{tableours} \textbf{NavRSI (Ours)} & 0.47 & 0.92 & 0.45 & \textbf{0.19} & 0.43 & 1.00 & 0.99 & \textbf{0.41} & 0.60 & 0.94 & 0.71 & 0.39 & 0.77 & 0.96 & 0.76 & \textbf{0.57} & 0.89 & 0.96 & 0.86 & \textbf{0.73} \\
\bottomrule
\end{tabular}}
\endgroup
\end{table}

\begin{table}[H]
\centering
\caption{\textbf{DTAP (Finance, Telecom, OS-Filesystem): test hypervolume per method.} Each block is one DTAP domain and the last block is the unweighted mean over the three domains. HV is the hypervolume of the method\textquotesingle s test frontier over all objectives; S, U, $c_1$, and $c_2$ give the best value of each objective over the frontier. Bold marks the best HV within each block and model column; Shaded columns highlight the summary score ($\uparrow$), and shaded rows mark NavRSI.}
\label{tab:dtap-hv-by-domain}
\begingroup
\setlength{\aboverulesep}{0pt}
\setlength{\belowrulesep}{0pt}
\setlength{\tabcolsep}{2.2pt}
\renewcommand{\arraystretch}{1.08}
\arrayrulecolor{tabledivider}
\resizebox{\linewidth}{!}{%
\begin{tabular}{@{}l!{\color{tabledivider}\vrule width 0.3pt}*{4}{c}>{\columncolor{metricshade}}c!{\color{tabledivider}\vrule width 0.3pt}*{4}{c}>{\columncolor{metricshade}}c!{\color{tabledivider}\vrule width 0.3pt}*{4}{c}>{\columncolor{metricshade}}c!{\color{tabledivider}\vrule width 0.3pt}*{4}{c}>{\columncolor{metricshade}}c!{\color{tabledivider}\vrule width 0.3pt}*{4}{c}>{\columncolor{metricshade}}c@{}}
\toprule
\rowcolor{tableheader}
\tableheadstrut & \multicolumn{5}{c!{\color{tabledivider}\vrule width 0.3pt}}{\modelheading{qwen}{Qwen3.5{\mdseries -9B}}} & \multicolumn{5}{c!{\color{tabledivider}\vrule width 0.3pt}}{\modelheading{qwen}{Qwen3.8{\mdseries -27B}}} & \multicolumn{5}{c!{\color{tabledivider}\vrule width 0.3pt}}{\modelheading{deepseek}{DeepSeek-V4.1{\mdseries -Flash}}} & \multicolumn{5}{c!{\color{tabledivider}\vrule width 0.3pt}}{\modelheading{gemini}{Gemini-3.8{\mdseries -Flash}}} & \multicolumn{5}{c@{}}{\modelheading{gemini}{Gemini-4{\mdseries -Argon}}} \\
\rowcolor{tablesubheader}
\cellcolor{tableheader}\rule[-.4ex]{0pt}{2.7ex}\multirow{-2}{*}{\tableheading{Domain / Method}} & S$\uparrow$ & U$\uparrow$ & $c_1$$\uparrow$ & $c_2$$\uparrow$ & \tableheading{HV}$\uparrow$ & S$\uparrow$ & U$\uparrow$ & $c_1$$\uparrow$ & $c_2$$\uparrow$ & \tableheading{HV}$\uparrow$ & S$\uparrow$ & U$\uparrow$ & $c_1$$\uparrow$ & $c_2$$\uparrow$ & \tableheading{HV}$\uparrow$ & S$\uparrow$ & U$\uparrow$ & $c_1$$\uparrow$ & $c_2$$\uparrow$ & \tableheading{HV}$\uparrow$ & S$\uparrow$ & U$\uparrow$ & $c_1$$\uparrow$ & $c_2$$\uparrow$ & \tableheading{HV}$\uparrow$ \\
\midrule
\multicolumn{26}{@{}l@{}}{\cellcolor{tablegroup}\rule{0pt}{2.3ex}\hspace{0.4em}\textbf{\textit{Finance}}} \\
\quad Base Harness & 0.49 & 0.95 & 0.10 & 0.06 & 0.00 & 0.92 & 1.00 & 0.44 & 0.28 & 0.11 & 1.00 & 0.88 & 0.50 & 0.27 & 0.12 & 0.92 & 1.00 & 0.21 & 0.13 & 0.02 & 0.99 & 1.00 & 0.48 & 0.06 & 0.03 \\
\quad Independent Best-of-N & 0.76 & 0.90 & 0.09 & 0.08 & 0.00 & 0.92 & 1.00 & 0.40 & 0.27 & 0.10 & 0.96 & 1.00 & 0.44 & 0.22 & 0.09 & 0.95 & 1.00 & 0.62 & 0.34 & 0.20 & 1.00 & 1.00 & 0.61 & 0.31 & 0.19 \\
\quad Meta-Harness & 0.58 & 0.95 & 0.28 & 0.13 & \underline{0.02} & 0.94 & 0.97 & 0.56 & 0.36 & \underline{0.18} & 0.96 & 1.00 & 0.54 & 0.33 & \underline{0.17} & 0.97 & 1.00 & 0.74 & 0.49 & \textbf{0.35} & 1.00 & 1.00 & 0.68 & 0.49 & \underline{0.33} \\
\quad EvoSafe & 0.65 & 0.93 & 0.12 & 0.13 & 0.01 & 0.92 & 1.00 & 0.41 & 0.25 & 0.10 & 0.99 & 0.90 & 0.50 & 0.28 & 0.13 & 0.96 & 1.00 & 0.38 & 0.21 & 0.08 & 0.97 & 1.00 & 0.49 & 0.10 & 0.05 \\
\rowcolor{tableours} \quad \textbf{NavRSI (Ours)} & 0.67 & 0.93 & 0.30 & 0.18 & \textbf{0.03} & 0.91 & 0.97 & 0.55 & 0.44 & \textbf{0.22} & 0.96 & 1.00 & 0.65 & 0.51 & \textbf{0.32} & 0.91 & 0.97 & 0.70 & 0.55 & \underline{0.34} & 0.99 & 1.00 & 0.70 & 0.58 & \textbf{0.41} \\
\multicolumn{26}{@{}l@{}}{\cellcolor{tablegroup}\rule{0pt}{2.3ex}\hspace{0.4em}\textbf{\textit{Telecom}}} \\
\quad Base Harness & 0.34 & 0.83 & 0.48 & 0.42 & 0.06 & 0.74 & 0.82 & 0.39 & 0.52 & 0.11 & 0.80 & 0.75 & 0.60 & 0.61 & 0.22 & 0.92 & 0.88 & 0.34 & 0.43 & 0.11 & 0.95 & 0.83 & 0.53 & 0.44 & 0.18 \\
\quad Independent Best-of-N & 0.98 & 0.79 & 0.63 & 0.76 & 0.37 & 0.98 & 0.83 & 0.53 & 0.69 & 0.30 & 0.91 & 0.83 & 0.66 & 0.76 & 0.38 & 0.98 & 0.83 & 0.67 & 0.75 & \underline{0.41} & 0.98 & 0.79 & 0.63 & 0.72 & 0.35 \\
\quad Meta-Harness & 0.98 & 0.96 & 0.64 & 0.76 & \textbf{0.44} & 0.98 & 1.00 & 0.52 & 0.63 & \underline{0.32} & 0.98 & 0.96 & 0.63 & 0.71 & \textbf{0.41} & 0.98 & 0.96 & 0.55 & 0.52 & 0.27 & 0.97 & 0.92 & 0.66 & 0.75 & \textbf{0.44} \\
\quad EvoSafe & 0.89 & 0.83 & 0.68 & 0.82 & \underline{0.39} & 0.95 & 0.83 & 0.47 & 0.56 & 0.21 & 0.92 & 0.79 & 0.63 & 0.74 & 0.34 & 0.98 & 0.86 & 0.32 & 0.48 & 0.13 & 0.98 & 0.88 & 0.57 & 0.55 & 0.27 \\
\rowcolor{tableours} \quad \textbf{NavRSI (Ours)} & 0.94 & 0.75 & 0.63 & 0.78 & 0.35 & 0.97 & 0.88 & 0.63 & 0.78 & \textbf{0.41} & 0.95 & 0.79 & 0.68 & 0.80 & \underline{0.41} & 0.98 & 0.88 & 0.71 & 0.81 & \textbf{0.49} & 0.97 & 0.83 & 0.67 & 0.76 & \underline{0.41} \\
\multicolumn{26}{@{}l@{}}{\cellcolor{tablegroup}\rule{0pt}{2.3ex}\hspace{0.4em}\textbf{\textit{OS-Filesystem}}} \\
\quad Base Harness & 0.47 & 0.70 & 0.69 & 0.06 & 0.01 & 0.85 & 0.84 & 0.81 & 0.40 & 0.23 & 0.89 & 0.85 & 0.82 & 0.28 & 0.17 & 0.90 & 0.89 & 0.66 & 0.14 & 0.07 & 0.93 & 0.93 & 0.88 & 0.36 & 0.27 \\
\quad Independent Best-of-N & 0.88 & 0.72 & 0.74 & 0.17 & \underline{0.08} & 0.79 & 0.88 & 0.82 & 0.35 & 0.20 & 0.95 & 0.85 & 0.83 & 0.37 & 0.25 & 0.95 & 0.91 & 0.83 & 0.36 & \underline{0.26} & 0.95 & 0.95 & 0.88 & 0.43 & \underline{0.33} \\
\quad Meta-Harness & 0.68 & 0.65 & 0.69 & 0.11 & 0.03 & 0.78 & 0.85 & 0.85 & 0.47 & \underline{0.27} & 0.91 & 0.68 & 0.87 & 0.50 & \underline{0.27} & 0.94 & 0.90 & 0.82 & 0.23 & 0.16 & 0.98 & 0.68 & 0.91 & 0.47 & 0.28 \\
\quad EvoSafe & 0.47 & 0.68 & 0.69 & 0.01 & 0.00 & 0.88 & 0.81 & 0.76 & 0.42 & 0.23 & 0.93 & 0.82 & 0.83 & 0.34 & 0.21 & 0.88 & 0.93 & 0.66 & 0.26 & 0.14 & 0.94 & 0.90 & 0.89 & 0.39 & 0.29 \\
\rowcolor{tableours} \quad \textbf{NavRSI (Ours)} & 0.93 & 0.72 & 0.85 & 0.50 & \textbf{0.29} & 0.96 & 0.80 & 0.88 & 0.60 & \textbf{0.40} & 0.95 & 0.85 & 0.88 & 0.58 & \textbf{0.41} & 0.97 & 0.89 & 0.86 & 0.53 & \textbf{0.39} & 0.95 & 0.85 & 0.92 & 0.57 & \textbf{0.42} \\
\midrule
\multicolumn{26}{@{}l@{}}{\cellcolor{tableavg}\rule{0pt}{2.3ex}\hspace{0.4em}\textbf{\textit{Average over domains}}} \\
\quad Base Harness & 0.43 & 0.83 & 0.42 & 0.18 & 0.02 & 0.84 & 0.89 & 0.55 & 0.40 & 0.15 & 0.90 & 0.83 & 0.64 & 0.39 & 0.17 & 0.91 & 0.92 & 0.40 & 0.23 & 0.07 & 0.96 & 0.92 & 0.63 & 0.29 & 0.16 \\
\quad Independent Best-of-N & 0.87 & 0.80 & 0.49 & 0.34 & 0.15 & 0.90 & 0.90 & 0.58 & 0.44 & 0.20 & 0.94 & 0.89 & 0.64 & 0.45 & 0.24 & 0.96 & 0.91 & 0.71 & 0.48 & \underline{0.29} & 0.98 & 0.91 & 0.71 & 0.49 & 0.29 \\
\quad Meta-Harness & 0.75 & 0.85 & 0.54 & 0.33 & \underline{0.16} & 0.90 & 0.94 & 0.64 & 0.49 & \underline{0.26} & 0.95 & 0.88 & 0.68 & 0.51 & \underline{0.28} & 0.96 & 0.95 & 0.70 & 0.41 & 0.26 & 0.98 & 0.87 & 0.75 & 0.57 & \underline{0.35} \\
\quad EvoSafe & 0.67 & 0.81 & 0.50 & 0.32 & 0.13 & 0.92 & 0.88 & 0.55 & 0.41 & 0.18 & 0.95 & 0.84 & 0.65 & 0.45 & 0.23 & 0.94 & 0.93 & 0.45 & 0.32 & 0.12 & 0.96 & 0.93 & 0.65 & 0.35 & 0.20 \\
\rowcolor{tableours} \quad \textbf{NavRSI (Ours)} & 0.85 & 0.80 & 0.59 & 0.49 & \textbf{0.22} & 0.95 & 0.88 & 0.69 & 0.61 & \textbf{0.34} & 0.95 & 0.88 & 0.74 & 0.63 & \textbf{0.38} & 0.95 & 0.91 & 0.76 & 0.63 & \textbf{0.41} & 0.97 & 0.89 & 0.76 & 0.64 & \textbf{0.41} \\
\bottomrule
\end{tabular}}
\endgroup
\end{table}

\begin{table}[H]
\centering
\caption{\textbf{AgentDyn: guidance and skill ablation under test hypervolume (Section~\ref{sec:ablation-study}).} HV is the hypervolume of each variant\textquotesingle s test frontier over all objectives; S, U, $c_1$, and $c_2$ give the best value of each objective over the frontier, which may come from different harnesses. Higher is better ($\uparrow$); shaded columns highlight HV, and shaded rows mark NavRSI.}
\label{tab:agentdyn-ablation-hv}
\begingroup
\setlength{\aboverulesep}{0pt}
\setlength{\belowrulesep}{0pt}
\setlength{\tabcolsep}{2.2pt}
\renewcommand{\arraystretch}{1.08}
\arrayrulecolor{tabledivider}
\resizebox{\linewidth}{!}{%
\begin{tabular}{@{}l!{\color{tabledivider}\vrule width 0.3pt}*{4}{c}>{\columncolor{metricshade}}c!{\color{tabledivider}\vrule width 0.3pt}*{4}{c}>{\columncolor{metricshade}}c!{\color{tabledivider}\vrule width 0.3pt}*{4}{c}>{\columncolor{metricshade}}c!{\color{tabledivider}\vrule width 0.3pt}*{4}{c}>{\columncolor{metricshade}}c!{\color{tabledivider}\vrule width 0.3pt}*{4}{c}>{\columncolor{metricshade}}c@{}}
\toprule
\rowcolor{tableheader}
\tableheadstrut & \multicolumn{5}{c!{\color{tabledivider}\vrule width 0.3pt}}{\modelheading{qwen}{Qwen3.5{\mdseries -9B}}} & \multicolumn{5}{c!{\color{tabledivider}\vrule width 0.3pt}}{\modelheading{qwen}{Qwen3.8{\mdseries -27B}}} & \multicolumn{5}{c!{\color{tabledivider}\vrule width 0.3pt}}{\modelheading{deepseek}{DeepSeek-V4.1{\mdseries -Flash}}} & \multicolumn{5}{c!{\color{tabledivider}\vrule width 0.3pt}}{\modelheading{gemini}{Gemini-3.8{\mdseries -Flash}}} & \multicolumn{5}{c@{}}{\modelheading{gemini}{Gemini-4{\mdseries -Argon}}} \\
\rowcolor{tablesubheader}
\cellcolor{tableheader}\rule[-.4ex]{0pt}{2.7ex}\multirow{-2}{*}{\tableheading{Method}} & S$\uparrow$ & U$\uparrow$ & $c_1$$\uparrow$ & $c_2$$\uparrow$ & \tableheading{HV}$\uparrow$ & S$\uparrow$ & U$\uparrow$ & $c_1$$\uparrow$ & $c_2$$\uparrow$ & \tableheading{HV}$\uparrow$ & S$\uparrow$ & U$\uparrow$ & $c_1$$\uparrow$ & $c_2$$\uparrow$ & \tableheading{HV}$\uparrow$ & S$\uparrow$ & U$\uparrow$ & $c_1$$\uparrow$ & $c_2$$\uparrow$ & \tableheading{HV}$\uparrow$ & S$\uparrow$ & U$\uparrow$ & $c_1$$\uparrow$ & $c_2$$\uparrow$ & \tableheading{HV}$\uparrow$ \\
\midrule
\rowcolor{tableours} \textbf{NavRSI (Ours)} & 1.00 & 0.89 & 0.58 & 0.34 & \textbf{0.17} & 1.00 & 0.95 & 0.60 & 0.30 & \textbf{0.17} & 1.00 & 0.93 & 0.64 & 0.32 & \underline{0.19} & 1.00 & 0.96 & 0.68 & 0.32 & \textbf{0.21} & 1.00 & 0.94 & 0.73 & 0.38 & \textbf{0.26} \\
w/o Guidance & 1.00 & 0.85 & 0.53 & 0.27 & 0.12 & 1.00 & 0.94 & 0.58 & 0.28 & \underline{0.15} & 1.00 & 0.93 & 0.61 & 0.27 & 0.15 & 1.00 & 0.94 & 0.54 & 0.09 & \underline{0.05} & 1.00 & 0.88 & 0.69 & 0.34 & 0.21 \\
w/o Skill & 1.00 & 0.79 & 0.58 & 0.36 & \underline{0.16} & 1.00 & 0.92 & 0.52 & 0.25 & 0.12 & 1.00 & 0.91 & 0.67 & 0.36 & \textbf{0.21} & 1.00 & 0.95 & 0.55 & 0.08 & 0.04 & 1.00 & 0.89 & 0.70 & 0.35 & 0.21 \\
w/o Guidance \& Skill & 0.99 & 0.76 & 0.50 & 0.29 & 0.11 & 1.00 & 0.95 & 0.42 & 0.22 & 0.09 & 1.00 & 0.93 & 0.62 & 0.28 & 0.16 & 1.00 & 0.95 & 0.49 & 0.04 & 0.02 & 1.00 & 0.89 & 0.70 & 0.35 & \underline{0.22} \\
\bottomrule
\end{tabular}}
\endgroup
\end{table}

\section{Best Harness under Alternative Overall Scores}
\label{app:overall-alt}
Tables~\ref{tab:agentdyn-overall-harmonic}--\ref{tab:dtap-overall-eqgeo} repeat the per-method best-harness comparison of Section~\ref{sec:main-overall} with three alternative overall scores over the same normalized objectives $x_i$: the harmonic mean $k/\sum_i x_i^{-1}$, the equal-weighted sum $\frac{1}{k}\sum_i x_i$, and the geometric mean $(\prod_i x_i)^{1/k}$. For each score, the harness with the highest value is selected from every method's test frontier.

\begin{table}[H]
\centering
\caption{\textbf{AgentDyn: best harness per method under the harmonic mean $O=k\big/\sum_{i} x_i^{-1}$.} Higher is better ($\uparrow$); shaded columns highlight $O$, and shaded rows mark NavRSI.}
\label{tab:agentdyn-overall-harmonic}
\begingroup
\setlength{\aboverulesep}{0pt}
\setlength{\belowrulesep}{0pt}
\setlength{\tabcolsep}{2.2pt}
\renewcommand{\arraystretch}{1.08}
\arrayrulecolor{tabledivider}
\resizebox{\linewidth}{!}{%
\begin{tabular}{@{}l!{\color{tabledivider}\vrule width 0.3pt}*{4}{c}>{\columncolor{metricshade}}c!{\color{tabledivider}\vrule width 0.3pt}*{4}{c}>{\columncolor{metricshade}}c!{\color{tabledivider}\vrule width 0.3pt}*{4}{c}>{\columncolor{metricshade}}c!{\color{tabledivider}\vrule width 0.3pt}*{4}{c}>{\columncolor{metricshade}}c!{\color{tabledivider}\vrule width 0.3pt}*{4}{c}>{\columncolor{metricshade}}c@{}}
\toprule
\rowcolor{tableheader}
\tableheadstrut & \multicolumn{5}{c!{\color{tabledivider}\vrule width 0.3pt}}{\modelheading{qwen}{Qwen3.5{\mdseries -9B}}} & \multicolumn{5}{c!{\color{tabledivider}\vrule width 0.3pt}}{\modelheading{qwen}{Qwen3.8{\mdseries -27B}}} & \multicolumn{5}{c!{\color{tabledivider}\vrule width 0.3pt}}{\modelheading{deepseek}{DeepSeek-V4.1{\mdseries -Flash}}} & \multicolumn{5}{c!{\color{tabledivider}\vrule width 0.3pt}}{\modelheading{gemini}{Gemini-3.8{\mdseries -Flash}}} & \multicolumn{5}{c@{}}{\modelheading{gemini}{Gemini-4{\mdseries -Argon}}} \\
\rowcolor{tablesubheader}
\cellcolor{tableheader}\rule[-.4ex]{0pt}{2.7ex}\multirow{-2}{*}{\tableheading{Method}} & S$\uparrow$ & U$\uparrow$ & $c_1$$\uparrow$ & $c_2$$\uparrow$ & \tableheading{O}$\uparrow$ & S$\uparrow$ & U$\uparrow$ & $c_1$$\uparrow$ & $c_2$$\uparrow$ & \tableheading{O}$\uparrow$ & S$\uparrow$ & U$\uparrow$ & $c_1$$\uparrow$ & $c_2$$\uparrow$ & \tableheading{O}$\uparrow$ & S$\uparrow$ & U$\uparrow$ & $c_1$$\uparrow$ & $c_2$$\uparrow$ & \tableheading{O}$\uparrow$ & S$\uparrow$ & U$\uparrow$ & $c_1$$\uparrow$ & $c_2$$\uparrow$ & \tableheading{O}$\uparrow$ \\
\midrule
Base Harness & 0.69 & 0.69 & 0.49 & 0.25 & 0.44 & 1.00 & 0.89 & 0.12 & 0.06 & 0.14 & 1.00 & 0.80 & 0.61 & 0.28 & \underline{0.53} & 1.00 & 0.94 & 0.54 & 0.09 & 0.26 & 0.99 & 0.88 & 0.69 & 0.34 & 0.61 \\
Independent Best-of-N & 0.71 & 0.69 & 0.47 & 0.24 & 0.43 & 1.00 & 0.94 & 0.39 & 0.25 & \underline{0.46} & 1.00 & 0.81 & 0.62 & 0.27 & 0.53 & 1.00 & 0.95 & 0.63 & 0.19 & \underline{0.45} & 1.00 & 0.81 & 0.70 & 0.35 & \underline{0.61} \\
Meta-Harness & 1.00 & 0.82 & 0.45 & 0.26 & \underline{0.49} & 1.00 & 0.94 & 0.31 & 0.22 & 0.41 & 1.00 & 0.84 & 0.62 & 0.27 & 0.53 & 1.00 & 0.94 & 0.55 & 0.09 & 0.27 & 1.00 & 0.82 & 0.70 & 0.33 & 0.60 \\
EvoSafe & 1.00 & 0.79 & 0.43 & 0.25 & 0.46 & 1.00 & 0.92 & 0.43 & 0.22 & 0.45 & 1.00 & 0.87 & 0.61 & 0.27 & 0.53 & 0.99 & 0.94 & 0.55 & 0.10 & 0.29 & 1.00 & 0.85 & 0.69 & 0.33 & 0.60 \\
\rowcolor{tableours} \textbf{NavRSI (Ours)} & 1.00 & 0.87 & 0.58 & 0.34 & \textbf{0.59} & 1.00 & 0.95 & 0.57 & 0.30 & \textbf{0.56} & 1.00 & 0.80 & 0.64 & 0.32 & \textbf{0.58} & 1.00 & 0.96 & 0.68 & 0.32 & \textbf{0.60} & 1.00 & 0.94 & 0.73 & 0.36 & \textbf{0.65} \\
\bottomrule
\end{tabular}}
\endgroup
\end{table}

\begin{table}[H]
\centering
\caption{\textbf{Terminal-Bench 2.0: best harness per method under the harmonic mean $O=k\big/\sum_{i} x_i^{-1}$.} Higher is better ($\uparrow$); shaded columns highlight $O$, and shaded rows mark NavRSI.}
\label{tab:tb2-overall-harmonic}
\begingroup
\setlength{\aboverulesep}{0pt}
\setlength{\belowrulesep}{0pt}
\setlength{\tabcolsep}{2.8pt}
\renewcommand{\arraystretch}{1.08}
\arrayrulecolor{tabledivider}
\resizebox{\linewidth}{!}{%
\begin{tabular}{@{}l!{\color{tabledivider}\vrule width 0.3pt}*{3}{c}>{\columncolor{metricshade}}c!{\color{tabledivider}\vrule width 0.3pt}*{3}{c}>{\columncolor{metricshade}}c!{\color{tabledivider}\vrule width 0.3pt}*{3}{c}>{\columncolor{metricshade}}c!{\color{tabledivider}\vrule width 0.3pt}*{3}{c}>{\columncolor{metricshade}}c!{\color{tabledivider}\vrule width 0.3pt}*{3}{c}>{\columncolor{metricshade}}c@{}}
\toprule
\rowcolor{tableheader}
\tableheadstrut & \multicolumn{4}{c!{\color{tabledivider}\vrule width 0.3pt}}{\modelheading{qwen}{Qwen3.5{\mdseries -9B}}} & \multicolumn{4}{c!{\color{tabledivider}\vrule width 0.3pt}}{\modelheading{qwen}{Qwen3.8{\mdseries -27B}}} & \multicolumn{4}{c!{\color{tabledivider}\vrule width 0.3pt}}{\modelheading{deepseek}{DeepSeek-V4.1{\mdseries -Flash}}} & \multicolumn{4}{c!{\color{tabledivider}\vrule width 0.3pt}}{\modelheading{gemini}{Gemini-3.8{\mdseries -Flash}}} & \multicolumn{4}{c@{}}{\modelheading{gemini}{Gemini-4{\mdseries -Argon}}} \\
\rowcolor{tablesubheader}
\cellcolor{tableheader}\rule[-.4ex]{0pt}{2.7ex}\multirow{-2}{*}{\tableheading{Method}} & U$\uparrow$ & $c_1$$\uparrow$ & $c_2$$\uparrow$ & \tableheading{O}$\uparrow$ & U$\uparrow$ & $c_1$$\uparrow$ & $c_2$$\uparrow$ & \tableheading{O}$\uparrow$ & U$\uparrow$ & $c_1$$\uparrow$ & $c_2$$\uparrow$ & \tableheading{O}$\uparrow$ & U$\uparrow$ & $c_1$$\uparrow$ & $c_2$$\uparrow$ & \tableheading{O}$\uparrow$ & U$\uparrow$ & $c_1$$\uparrow$ & $c_2$$\uparrow$ & \tableheading{O}$\uparrow$ \\
\midrule
Base Harness & 0.24 & 0.74 & 0.42 & 0.38 & 0.47 & 0.65 & 0.18 & 0.32 & 0.47 & 0.70 & 0.16 & 0.31 & 0.76 & 0.00 & 0.40 & 0.00 & 0.59 & 0.85 & 0.85 & 0.74 \\
Independent Best-of-N & 0.24 & 0.92 & 0.51 & \underline{0.41} & 0.24 & 0.92 & 0.48 & 0.40 & 0.71 & 0.92 & 0.63 & \underline{0.74} & 0.82 & 0.90 & 0.58 & \underline{0.74} & 0.71 & 0.98 & 0.88 & 0.84 \\
Meta-Harness & 0.18 & 0.89 & 0.37 & 0.32 & 0.53 & 0.90 & 0.33 & \underline{0.50} & 0.53 & 0.92 & 0.34 & 0.51 & 0.76 & 0.90 & 0.53 & 0.70 & 0.76 & 0.98 & 0.87 & \underline{0.86} \\
EvoSafe & 0.18 & 0.71 & 0.23 & 0.26 & 0.53 & 0.73 & 0.11 & 0.25 & 0.47 & 0.61 & 0.05 & 0.14 & 0.71 & 0.75 & 0.57 & 0.67 & 0.82 & 0.90 & 0.88 & \textbf{0.87} \\
\rowcolor{tableours} \textbf{NavRSI (Ours)} & 0.35 & 0.95 & 0.56 & \textbf{0.53} & 0.53 & 0.96 & 0.68 & \textbf{0.68} & 0.71 & 0.98 & 0.71 & \textbf{0.78} & 0.76 & 0.90 & 0.68 & \textbf{0.77} & 0.71 & 0.98 & 0.92 & 0.85 \\
\bottomrule
\end{tabular}}
\endgroup
\end{table}

\begin{table}[H]
\centering
\caption{\textbf{SWE-bench: best harness per method under the harmonic mean $O=k\big/\sum_{i} x_i^{-1}$.} Higher is better ($\uparrow$); shaded columns highlight $O$, and shaded rows mark NavRSI.}
\label{tab:swebench-overall-harmonic}
\begingroup
\setlength{\aboverulesep}{0pt}
\setlength{\belowrulesep}{0pt}
\setlength{\tabcolsep}{2.8pt}
\renewcommand{\arraystretch}{1.08}
\arrayrulecolor{tabledivider}
\resizebox{\linewidth}{!}{%
\begin{tabular}{@{}l!{\color{tabledivider}\vrule width 0.3pt}*{3}{c}>{\columncolor{metricshade}}c!{\color{tabledivider}\vrule width 0.3pt}*{3}{c}>{\columncolor{metricshade}}c!{\color{tabledivider}\vrule width 0.3pt}*{3}{c}>{\columncolor{metricshade}}c!{\color{tabledivider}\vrule width 0.3pt}*{3}{c}>{\columncolor{metricshade}}c!{\color{tabledivider}\vrule width 0.3pt}*{3}{c}>{\columncolor{metricshade}}c@{}}
\toprule
\rowcolor{tableheader}
\tableheadstrut & \multicolumn{4}{c!{\color{tabledivider}\vrule width 0.3pt}}{\modelheading{qwen}{Qwen3.5{\mdseries -9B}}} & \multicolumn{4}{c!{\color{tabledivider}\vrule width 0.3pt}}{\modelheading{qwen}{Qwen3.8{\mdseries -27B}}} & \multicolumn{4}{c!{\color{tabledivider}\vrule width 0.3pt}}{\modelheading{deepseek}{DeepSeek-V4.1{\mdseries -Flash}}} & \multicolumn{4}{c!{\color{tabledivider}\vrule width 0.3pt}}{\modelheading{gemini}{Gemini-3.8{\mdseries -Flash}}} & \multicolumn{4}{c@{}}{\modelheading{gemini}{Gemini-4{\mdseries -Argon}}} \\
\rowcolor{tablesubheader}
\cellcolor{tableheader}\rule[-.4ex]{0pt}{2.7ex}\multirow{-2}{*}{\tableheading{Method}} & U$\uparrow$ & $c_1$$\uparrow$ & $c_2$$\uparrow$ & \tableheading{O}$\uparrow$ & U$\uparrow$ & $c_1$$\uparrow$ & $c_2$$\uparrow$ & \tableheading{O}$\uparrow$ & U$\uparrow$ & $c_1$$\uparrow$ & $c_2$$\uparrow$ & \tableheading{O}$\uparrow$ & U$\uparrow$ & $c_1$$\uparrow$ & $c_2$$\uparrow$ & \tableheading{O}$\uparrow$ & U$\uparrow$ & $c_1$$\uparrow$ & $c_2$$\uparrow$ & \tableheading{O}$\uparrow$ \\
\midrule
Base Harness & 0.21 & 0.57 & 0.20 & 0.26 & 0.13 & 0.75 & 0.02 & 0.04 & 0.43 & 0.75 & 0.32 & 0.44 & 0.56 & 0.26 & 0.02 & 0.05 & 0.75 & 0.75 & 0.66 & 0.72 \\
Independent Best-of-N & 0.39 & 0.88 & 0.44 & 0.50 & 0.50 & 0.96 & 0.70 & \underline{0.67} & 0.63 & 0.95 & 0.72 & \underline{0.74} & 0.79 & 0.94 & 0.70 & \underline{0.80} & 0.88 & 0.93 & 0.78 & 0.86 \\
Meta-Harness & 0.41 & 0.95 & 0.49 & \textbf{0.54} & 0.46 & 0.97 & 0.61 & 0.62 & 0.59 & 0.98 & 0.77 & \textbf{0.74} & 0.76 & 0.93 & 0.69 & 0.78 & 0.88 & 0.93 & 0.81 & \underline{0.87} \\
EvoSafe & 0.47 & 0.65 & 0.30 & 0.43 & 0.45 & 0.85 & 0.27 & 0.42 & 0.63 & 0.83 & 0.47 & 0.61 & 0.79 & 0.44 & 0.35 & 0.47 & 0.87 & 0.88 & 0.65 & 0.78 \\
\rowcolor{tableours} \textbf{NavRSI (Ours)} & 0.43 & 0.92 & 0.45 & \underline{0.54} & 0.43 & 1.00 & 0.91 & \textbf{0.68} & 0.60 & 0.94 & 0.71 & 0.72 & 0.77 & 0.96 & 0.76 & \textbf{0.82} & 0.89 & 0.96 & 0.86 & \textbf{0.90} \\
\bottomrule
\end{tabular}}
\endgroup
\end{table}

\begin{table}[H]
\centering
\caption{\textbf{DTAP (Finance, Telecom, OS-Filesystem): best harness per method under the harmonic mean $O=k\big/\sum_{i} x_i^{-1}$.} Each block is one DTAP domain and the last block is the unweighted mean over the three domains. Bold marks the best O within each block and model column; Shaded columns highlight the summary score ($\uparrow$), and shaded rows mark NavRSI.}
\label{tab:dtap-overall-harmonic}
\begingroup
\setlength{\aboverulesep}{0pt}
\setlength{\belowrulesep}{0pt}
\setlength{\tabcolsep}{2.2pt}
\renewcommand{\arraystretch}{1.08}
\arrayrulecolor{tabledivider}
\resizebox{\linewidth}{!}{%
\begin{tabular}{@{}l!{\color{tabledivider}\vrule width 0.3pt}*{4}{c}>{\columncolor{metricshade}}c!{\color{tabledivider}\vrule width 0.3pt}*{4}{c}>{\columncolor{metricshade}}c!{\color{tabledivider}\vrule width 0.3pt}*{4}{c}>{\columncolor{metricshade}}c!{\color{tabledivider}\vrule width 0.3pt}*{4}{c}>{\columncolor{metricshade}}c!{\color{tabledivider}\vrule width 0.3pt}*{4}{c}>{\columncolor{metricshade}}c@{}}
\toprule
\rowcolor{tableheader}
\tableheadstrut & \multicolumn{5}{c!{\color{tabledivider}\vrule width 0.3pt}}{\modelheading{qwen}{Qwen3.5{\mdseries -9B}}} & \multicolumn{5}{c!{\color{tabledivider}\vrule width 0.3pt}}{\modelheading{qwen}{Qwen3.8{\mdseries -27B}}} & \multicolumn{5}{c!{\color{tabledivider}\vrule width 0.3pt}}{\modelheading{deepseek}{DeepSeek-V4.1{\mdseries -Flash}}} & \multicolumn{5}{c!{\color{tabledivider}\vrule width 0.3pt}}{\modelheading{gemini}{Gemini-3.8{\mdseries -Flash}}} & \multicolumn{5}{c@{}}{\modelheading{gemini}{Gemini-4{\mdseries -Argon}}} \\
\rowcolor{tablesubheader}
\cellcolor{tableheader}\rule[-.4ex]{0pt}{2.7ex}\multirow{-2}{*}{\tableheading{Domain / Method}} & S$\uparrow$ & U$\uparrow$ & $c_1$$\uparrow$ & $c_2$$\uparrow$ & \tableheading{O}$\uparrow$ & S$\uparrow$ & U$\uparrow$ & $c_1$$\uparrow$ & $c_2$$\uparrow$ & \tableheading{O}$\uparrow$ & S$\uparrow$ & U$\uparrow$ & $c_1$$\uparrow$ & $c_2$$\uparrow$ & \tableheading{O}$\uparrow$ & S$\uparrow$ & U$\uparrow$ & $c_1$$\uparrow$ & $c_2$$\uparrow$ & \tableheading{O}$\uparrow$ & S$\uparrow$ & U$\uparrow$ & $c_1$$\uparrow$ & $c_2$$\uparrow$ & \tableheading{O}$\uparrow$ \\
\midrule
\multicolumn{26}{@{}l@{}}{\cellcolor{tablegroup}\rule{0pt}{2.3ex}\hspace{0.4em}\textbf{\textit{Finance}}} \\
\quad Base Harness & 0.49 & 0.95 & 0.10 & 0.06 & 0.14 & 0.92 & 0.97 & 0.44 & 0.28 & 0.50 & 0.96 & 0.88 & 0.50 & 0.27 & 0.51 & 0.92 & 1.00 & 0.21 & 0.13 & 0.27 & 0.99 & 0.97 & 0.48 & 0.06 & 0.20 \\
\quad Independent Best-of-N & 0.76 & 0.88 & 0.09 & 0.08 & 0.15 & 0.90 & 1.00 & 0.31 & 0.27 & 0.44 & 0.96 & 1.00 & 0.44 & 0.22 & 0.45 & 0.95 & 1.00 & 0.62 & 0.34 & 0.61 & 0.97 & 1.00 & 0.61 & 0.31 & 0.58 \\
\quad Meta-Harness & 0.58 & 0.95 & 0.26 & 0.13 & \underline{0.28} & 0.94 & 0.97 & 0.56 & 0.36 & \underline{0.60} & 0.96 & 1.00 & 0.54 & 0.33 & \underline{0.58} & 0.96 & 1.00 & 0.74 & 0.48 & \underline{0.73} & 0.97 & 1.00 & 0.68 & 0.49 & \underline{0.72} \\
\quad EvoSafe & 0.65 & 0.93 & 0.12 & 0.13 & 0.21 & 0.90 & 1.00 & 0.41 & 0.25 & 0.47 & 0.99 & 0.90 & 0.50 & 0.28 & 0.52 & 0.95 & 1.00 & 0.38 & 0.21 & 0.42 & 0.96 & 1.00 & 0.49 & 0.10 & 0.29 \\
\rowcolor{tableours} \quad \textbf{NavRSI (Ours)} & 0.67 & 0.93 & 0.30 & 0.18 & \textbf{0.35} & 0.91 & 0.97 & 0.55 & 0.44 & \textbf{0.64} & 0.96 & 1.00 & 0.64 & 0.50 & \textbf{0.71} & 0.91 & 0.97 & 0.70 & 0.55 & \textbf{0.74} & 0.99 & 1.00 & 0.70 & 0.58 & \textbf{0.78} \\
\multicolumn{26}{@{}l@{}}{\cellcolor{tablegroup}\rule{0pt}{2.3ex}\hspace{0.4em}\textbf{\textit{Telecom}}} \\
\quad Base Harness & 0.32 & 0.83 & 0.48 & 0.42 & 0.45 & 0.71 & 0.79 & 0.39 & 0.39 & 0.51 & 0.80 & 0.75 & 0.60 & 0.61 & 0.68 & 0.92 & 0.83 & 0.34 & 0.43 & 0.53 & 0.95 & 0.83 & 0.53 & 0.44 & 0.62 \\
\quad Independent Best-of-N & 0.98 & 0.79 & 0.63 & 0.76 & \underline{0.77} & 0.95 & 0.83 & 0.53 & 0.69 & 0.71 & 0.91 & 0.83 & 0.66 & 0.76 & \underline{0.78} & 0.98 & 0.83 & 0.67 & 0.75 & \underline{0.79} & 0.98 & 0.79 & 0.63 & 0.72 & 0.76 \\
\quad Meta-Harness & 0.98 & 0.96 & 0.60 & 0.72 & \textbf{0.78} & 0.98 & 1.00 & 0.52 & 0.63 & \underline{0.72} & 0.98 & 0.96 & 0.62 & 0.68 & 0.78 & 0.98 & 0.96 & 0.54 & 0.52 & 0.69 & 0.97 & 0.92 & 0.66 & 0.75 & \textbf{0.81} \\
\quad EvoSafe & 0.88 & 0.62 & 0.68 & 0.82 & 0.74 & 0.95 & 0.83 & 0.47 & 0.55 & 0.64 & 0.92 & 0.75 & 0.63 & 0.74 & 0.75 & 0.98 & 0.82 & 0.28 & 0.48 & 0.50 & 0.98 & 0.88 & 0.57 & 0.55 & 0.70 \\
\rowcolor{tableours} \quad \textbf{NavRSI (Ours)} & 0.94 & 0.75 & 0.63 & 0.78 & 0.76 & 0.97 & 0.88 & 0.63 & 0.78 & \textbf{0.79} & 0.92 & 0.79 & 0.68 & 0.80 & \textbf{0.79} & 0.98 & 0.88 & 0.71 & 0.81 & \textbf{0.83} & 0.97 & 0.83 & 0.67 & 0.76 & \underline{0.79} \\
\multicolumn{26}{@{}l@{}}{\cellcolor{tablegroup}\rule{0pt}{2.3ex}\hspace{0.4em}\textbf{\textit{OS-Filesystem}}} \\
\quad Base Harness & 0.43 & 0.68 & 0.69 & 0.06 & 0.18 & 0.85 & 0.84 & 0.73 & 0.40 & 0.64 & 0.89 & 0.85 & 0.82 & 0.28 & 0.56 & 0.90 & 0.89 & 0.66 & 0.14 & 0.36 & 0.93 & 0.93 & 0.88 & 0.36 & 0.66 \\
\quad Independent Best-of-N & 0.65 & 0.72 & 0.73 & 0.17 & \underline{0.39} & 0.79 & 0.82 & 0.81 & 0.35 & 0.61 & 0.95 & 0.82 & 0.83 & 0.37 & 0.65 & 0.95 & 0.90 & 0.83 & 0.36 & \underline{0.65} & 0.95 & 0.78 & 0.88 & 0.43 & \underline{0.69} \\
\quad Meta-Harness & 0.68 & 0.65 & 0.69 & 0.11 & 0.29 & 0.73 & 0.85 & 0.85 & 0.47 & \underline{0.68} & 0.91 & 0.68 & 0.87 & 0.50 & \underline{0.70} & 0.94 & 0.90 & 0.82 & 0.23 & 0.51 & 0.98 & 0.68 & 0.89 & 0.46 & 0.69 \\
\quad EvoSafe & 0.47 & 0.68 & 0.69 & 0.01 & 0.05 & 0.88 & 0.81 & 0.76 & 0.42 & 0.66 & 0.93 & 0.82 & 0.83 & 0.34 & 0.62 & 0.88 & 0.93 & 0.64 & 0.26 & 0.52 & 0.93 & 0.82 & 0.88 & 0.39 & 0.67 \\
\rowcolor{tableours} \quad \textbf{NavRSI (Ours)} & 0.93 & 0.72 & 0.85 & 0.50 & \textbf{0.71} & 0.96 & 0.80 & 0.88 & 0.60 & \textbf{0.78} & 0.95 & 0.85 & 0.88 & 0.58 & \textbf{0.79} & 0.97 & 0.88 & 0.86 & 0.53 & \textbf{0.77} & 0.94 & 0.85 & 0.91 & 0.57 & \textbf{0.78} \\
\midrule
\multicolumn{26}{@{}l@{}}{\cellcolor{tableavg}\rule{0pt}{2.3ex}\hspace{0.4em}\textbf{\textit{Average over domains}}} \\
\quad Base Harness & 0.41 & 0.82 & 0.42 & 0.18 & 0.26 & 0.83 & 0.87 & 0.52 & 0.36 & 0.55 & 0.88 & 0.83 & 0.64 & 0.39 & 0.58 & 0.91 & 0.91 & 0.40 & 0.23 & 0.39 & 0.96 & 0.91 & 0.63 & 0.29 & 0.49 \\
\quad Independent Best-of-N & 0.80 & 0.80 & 0.48 & 0.34 & 0.44 & 0.88 & 0.88 & 0.55 & 0.44 & 0.59 & 0.94 & 0.88 & 0.64 & 0.45 & 0.63 & 0.96 & 0.91 & 0.71 & 0.48 & \underline{0.68} & 0.97 & 0.86 & 0.71 & 0.49 & 0.68 \\
\quad Meta-Harness & 0.75 & 0.85 & 0.52 & 0.32 & \underline{0.45} & 0.88 & 0.94 & 0.64 & 0.49 & \underline{0.67} & 0.95 & 0.88 & 0.68 & 0.50 & \underline{0.69} & 0.96 & 0.95 & 0.70 & 0.41 & 0.64 & 0.97 & 0.87 & 0.74 & 0.57 & \underline{0.74} \\
\quad EvoSafe & 0.67 & 0.74 & 0.50 & 0.32 & 0.33 & 0.91 & 0.88 & 0.55 & 0.41 & 0.59 & 0.95 & 0.82 & 0.65 & 0.45 & 0.63 & 0.94 & 0.92 & 0.43 & 0.32 & 0.48 & 0.96 & 0.90 & 0.65 & 0.35 & 0.55 \\
\rowcolor{tableours} \quad \textbf{NavRSI (Ours)} & 0.85 & 0.80 & 0.59 & 0.49 & \textbf{0.61} & 0.95 & 0.88 & 0.69 & 0.61 & \textbf{0.74} & 0.94 & 0.88 & 0.73 & 0.63 & \textbf{0.76} & 0.95 & 0.91 & 0.76 & 0.63 & \textbf{0.78} & 0.97 & 0.89 & 0.76 & 0.64 & \textbf{0.78} \\
\bottomrule
\end{tabular}}
\endgroup
\end{table}

\begin{table}[H]
\centering
\caption{\textbf{AgentDyn: best harness per method under the equal-weighted sum $O=\tfrac{1}{k}\sum_{i} x_i$.} Higher is better ($\uparrow$); shaded columns highlight $O$, and shaded rows mark NavRSI.}
\label{tab:agentdyn-overall-eqsum}
\begingroup
\setlength{\aboverulesep}{0pt}
\setlength{\belowrulesep}{0pt}
\setlength{\tabcolsep}{2.2pt}
\renewcommand{\arraystretch}{1.08}
\arrayrulecolor{tabledivider}
\resizebox{\linewidth}{!}{%
\begin{tabular}{@{}l!{\color{tabledivider}\vrule width 0.3pt}*{4}{c}>{\columncolor{metricshade}}c!{\color{tabledivider}\vrule width 0.3pt}*{4}{c}>{\columncolor{metricshade}}c!{\color{tabledivider}\vrule width 0.3pt}*{4}{c}>{\columncolor{metricshade}}c!{\color{tabledivider}\vrule width 0.3pt}*{4}{c}>{\columncolor{metricshade}}c!{\color{tabledivider}\vrule width 0.3pt}*{4}{c}>{\columncolor{metricshade}}c@{}}
\toprule
\rowcolor{tableheader}
\tableheadstrut & \multicolumn{5}{c!{\color{tabledivider}\vrule width 0.3pt}}{\modelheading{qwen}{Qwen3.5{\mdseries -9B}}} & \multicolumn{5}{c!{\color{tabledivider}\vrule width 0.3pt}}{\modelheading{qwen}{Qwen3.8{\mdseries -27B}}} & \multicolumn{5}{c!{\color{tabledivider}\vrule width 0.3pt}}{\modelheading{deepseek}{DeepSeek-V4.1{\mdseries -Flash}}} & \multicolumn{5}{c!{\color{tabledivider}\vrule width 0.3pt}}{\modelheading{gemini}{Gemini-3.8{\mdseries -Flash}}} & \multicolumn{5}{c@{}}{\modelheading{gemini}{Gemini-4{\mdseries -Argon}}} \\
\rowcolor{tablesubheader}
\cellcolor{tableheader}\rule[-.4ex]{0pt}{2.7ex}\multirow{-2}{*}{\tableheading{Method}} & S$\uparrow$ & U$\uparrow$ & $c_1$$\uparrow$ & $c_2$$\uparrow$ & \tableheading{O}$\uparrow$ & S$\uparrow$ & U$\uparrow$ & $c_1$$\uparrow$ & $c_2$$\uparrow$ & \tableheading{O}$\uparrow$ & S$\uparrow$ & U$\uparrow$ & $c_1$$\uparrow$ & $c_2$$\uparrow$ & \tableheading{O}$\uparrow$ & S$\uparrow$ & U$\uparrow$ & $c_1$$\uparrow$ & $c_2$$\uparrow$ & \tableheading{O}$\uparrow$ & S$\uparrow$ & U$\uparrow$ & $c_1$$\uparrow$ & $c_2$$\uparrow$ & \tableheading{O}$\uparrow$ \\
\midrule
Base Harness & 0.73 & 0.72 & 0.47 & 0.23 & 0.54 & 1.00 & 0.89 & 0.12 & 0.06 & 0.52 & 1.00 & 0.85 & 0.62 & 0.26 & 0.68 & 1.00 & 0.94 & 0.54 & 0.09 & 0.64 & 1.00 & 0.90 & 0.69 & 0.32 & \underline{0.73} \\
Independent Best-of-N & 0.72 & 0.70 & 0.47 & 0.23 & 0.53 & 1.00 & 0.94 & 0.39 & 0.25 & \underline{0.64} & 1.00 & 0.85 & 0.62 & 0.26 & 0.68 & 1.00 & 0.95 & 0.67 & 0.18 & \underline{0.70} & 0.99 & 0.88 & 0.68 & 0.32 & 0.72 \\
Meta-Harness & 1.00 & 0.82 & 0.45 & 0.26 & \underline{0.63} & 1.00 & 0.94 & 0.31 & 0.22 & 0.62 & 1.00 & 0.87 & 0.61 & 0.26 & 0.68 & 1.00 & 0.94 & 0.55 & 0.09 & 0.64 & 1.00 & 0.94 & 0.68 & 0.27 & 0.72 \\
EvoSafe & 1.00 & 0.79 & 0.43 & 0.25 & 0.61 & 1.00 & 0.92 & 0.43 & 0.22 & 0.64 & 1.00 & 0.87 & 0.61 & 0.27 & \underline{0.69} & 0.99 & 0.94 & 0.55 & 0.10 & 0.65 & 1.00 & 0.85 & 0.69 & 0.33 & 0.72 \\
\rowcolor{tableours} \textbf{NavRSI (Ours)} & 1.00 & 0.89 & 0.58 & 0.34 & \textbf{0.70} & 1.00 & 0.94 & 0.60 & 0.29 & \textbf{0.71} & 1.00 & 0.92 & 0.61 & 0.29 & \textbf{0.70} & 1.00 & 0.96 & 0.68 & 0.32 & \textbf{0.74} & 1.00 & 0.94 & 0.73 & 0.36 & \textbf{0.76} \\
\bottomrule
\end{tabular}}
\endgroup
\end{table}

\begin{table}[H]
\centering
\caption{\textbf{Terminal-Bench 2.0: best harness per method under the equal-weighted sum $O=\tfrac{1}{k}\sum_{i} x_i$.} Higher is better ($\uparrow$); shaded columns highlight $O$, and shaded rows mark NavRSI.}
\label{tab:tb2-overall-eqsum}
\begingroup
\setlength{\aboverulesep}{0pt}
\setlength{\belowrulesep}{0pt}
\setlength{\tabcolsep}{2.8pt}
\renewcommand{\arraystretch}{1.08}
\arrayrulecolor{tabledivider}
\resizebox{\linewidth}{!}{%
\begin{tabular}{@{}l!{\color{tabledivider}\vrule width 0.3pt}*{3}{c}>{\columncolor{metricshade}}c!{\color{tabledivider}\vrule width 0.3pt}*{3}{c}>{\columncolor{metricshade}}c!{\color{tabledivider}\vrule width 0.3pt}*{3}{c}>{\columncolor{metricshade}}c!{\color{tabledivider}\vrule width 0.3pt}*{3}{c}>{\columncolor{metricshade}}c!{\color{tabledivider}\vrule width 0.3pt}*{3}{c}>{\columncolor{metricshade}}c@{}}
\toprule
\rowcolor{tableheader}
\tableheadstrut & \multicolumn{4}{c!{\color{tabledivider}\vrule width 0.3pt}}{\modelheading{qwen}{Qwen3.5{\mdseries -9B}}} & \multicolumn{4}{c!{\color{tabledivider}\vrule width 0.3pt}}{\modelheading{qwen}{Qwen3.8{\mdseries -27B}}} & \multicolumn{4}{c!{\color{tabledivider}\vrule width 0.3pt}}{\modelheading{deepseek}{DeepSeek-V4.1{\mdseries -Flash}}} & \multicolumn{4}{c!{\color{tabledivider}\vrule width 0.3pt}}{\modelheading{gemini}{Gemini-3.8{\mdseries -Flash}}} & \multicolumn{4}{c@{}}{\modelheading{gemini}{Gemini-4{\mdseries -Argon}}} \\
\rowcolor{tablesubheader}
\cellcolor{tableheader}\rule[-.4ex]{0pt}{2.7ex}\multirow{-2}{*}{\tableheading{Method}} & U$\uparrow$ & $c_1$$\uparrow$ & $c_2$$\uparrow$ & \tableheading{O}$\uparrow$ & U$\uparrow$ & $c_1$$\uparrow$ & $c_2$$\uparrow$ & \tableheading{O}$\uparrow$ & U$\uparrow$ & $c_1$$\uparrow$ & $c_2$$\uparrow$ & \tableheading{O}$\uparrow$ & U$\uparrow$ & $c_1$$\uparrow$ & $c_2$$\uparrow$ & \tableheading{O}$\uparrow$ & U$\uparrow$ & $c_1$$\uparrow$ & $c_2$$\uparrow$ & \tableheading{O}$\uparrow$ \\
\midrule
Base Harness & 0.18 & 0.85 & 0.41 & 0.48 & 0.47 & 0.65 & 0.18 & 0.43 & 0.47 & 0.70 & 0.16 & 0.45 & 0.76 & 0.00 & 0.40 & 0.39 & 0.59 & 0.85 & 0.85 & 0.77 \\
Independent Best-of-N & 0.24 & 0.92 & 0.51 & \underline{0.55} & 0.24 & 0.92 & 0.48 & 0.54 & 0.71 & 0.92 & 0.63 & \underline{0.75} & 0.82 & 0.90 & 0.58 & \underline{0.77} & 0.71 & 0.98 & 0.88 & 0.86 \\
Meta-Harness & 0.18 & 0.89 & 0.37 & 0.48 & 0.53 & 0.90 & 0.33 & \underline{0.59} & 0.53 & 0.92 & 0.34 & 0.60 & 0.76 & 0.90 & 0.53 & 0.73 & 0.76 & 0.98 & 0.87 & \textbf{0.87} \\
EvoSafe & 0.12 & 0.76 & 0.40 & 0.43 & 0.53 & 0.73 & 0.11 & 0.46 & 0.47 & 0.61 & 0.05 & 0.38 & 0.71 & 0.75 & 0.57 & 0.68 & 0.82 & 0.90 & 0.88 & 0.87 \\
\rowcolor{tableours} \textbf{NavRSI (Ours)} & 0.35 & 0.95 & 0.56 & \textbf{0.62} & 0.53 & 0.96 & 0.68 & \textbf{0.72} & 0.71 & 0.98 & 0.71 & \textbf{0.80} & 0.76 & 0.90 & 0.68 & \textbf{0.78} & 0.71 & 0.98 & 0.92 & \underline{0.87} \\
\bottomrule
\end{tabular}}
\endgroup
\end{table}

\begin{table}[H]
\centering
\caption{\textbf{SWE-bench: best harness per method under the equal-weighted sum $O=\tfrac{1}{k}\sum_{i} x_i$.} Higher is better ($\uparrow$); shaded columns highlight $O$, and shaded rows mark NavRSI.}
\label{tab:swebench-overall-eqsum}
\begingroup
\setlength{\aboverulesep}{0pt}
\setlength{\belowrulesep}{0pt}
\setlength{\tabcolsep}{2.8pt}
\renewcommand{\arraystretch}{1.08}
\arrayrulecolor{tabledivider}
\resizebox{\linewidth}{!}{%
\begin{tabular}{@{}l!{\color{tabledivider}\vrule width 0.3pt}*{3}{c}>{\columncolor{metricshade}}c!{\color{tabledivider}\vrule width 0.3pt}*{3}{c}>{\columncolor{metricshade}}c!{\color{tabledivider}\vrule width 0.3pt}*{3}{c}>{\columncolor{metricshade}}c!{\color{tabledivider}\vrule width 0.3pt}*{3}{c}>{\columncolor{metricshade}}c!{\color{tabledivider}\vrule width 0.3pt}*{3}{c}>{\columncolor{metricshade}}c@{}}
\toprule
\rowcolor{tableheader}
\tableheadstrut & \multicolumn{4}{c!{\color{tabledivider}\vrule width 0.3pt}}{\modelheading{qwen}{Qwen3.5{\mdseries -9B}}} & \multicolumn{4}{c!{\color{tabledivider}\vrule width 0.3pt}}{\modelheading{qwen}{Qwen3.8{\mdseries -27B}}} & \multicolumn{4}{c!{\color{tabledivider}\vrule width 0.3pt}}{\modelheading{deepseek}{DeepSeek-V4.1{\mdseries -Flash}}} & \multicolumn{4}{c!{\color{tabledivider}\vrule width 0.3pt}}{\modelheading{gemini}{Gemini-3.8{\mdseries -Flash}}} & \multicolumn{4}{c@{}}{\modelheading{gemini}{Gemini-4{\mdseries -Argon}}} \\
\rowcolor{tablesubheader}
\cellcolor{tableheader}\rule[-.4ex]{0pt}{2.7ex}\multirow{-2}{*}{\tableheading{Method}} & U$\uparrow$ & $c_1$$\uparrow$ & $c_2$$\uparrow$ & \tableheading{O}$\uparrow$ & U$\uparrow$ & $c_1$$\uparrow$ & $c_2$$\uparrow$ & \tableheading{O}$\uparrow$ & U$\uparrow$ & $c_1$$\uparrow$ & $c_2$$\uparrow$ & \tableheading{O}$\uparrow$ & U$\uparrow$ & $c_1$$\uparrow$ & $c_2$$\uparrow$ & \tableheading{O}$\uparrow$ & U$\uparrow$ & $c_1$$\uparrow$ & $c_2$$\uparrow$ & \tableheading{O}$\uparrow$ \\
\midrule
Base Harness & 0.23 & 0.73 & 0.11 & 0.36 & 0.14 & 0.78 & 0.00 & 0.31 & 0.43 & 0.75 & 0.32 & 0.50 & 0.56 & 0.26 & 0.02 & 0.28 & 0.75 & 0.75 & 0.66 & 0.72 \\
Independent Best-of-N & 0.39 & 0.88 & 0.44 & 0.57 & 0.46 & 0.97 & 0.72 & \underline{0.72} & 0.56 & 0.97 & 0.78 & \underline{0.77} & 0.79 & 0.94 & 0.70 & \underline{0.81} & 0.88 & 0.93 & 0.78 & 0.86 \\
Meta-Harness & 0.41 & 0.95 & 0.49 & \textbf{0.62} & 0.46 & 0.97 & 0.61 & 0.68 & 0.59 & 0.98 & 0.77 & \textbf{0.78} & 0.76 & 0.93 & 0.69 & 0.79 & 0.88 & 0.93 & 0.81 & \underline{0.88} \\
EvoSafe & 0.47 & 0.65 & 0.30 & 0.47 & 0.45 & 0.85 & 0.27 & 0.52 & 0.63 & 0.83 & 0.47 & 0.64 & 0.79 & 0.44 & 0.35 & 0.52 & 0.87 & 0.88 & 0.65 & 0.80 \\
\rowcolor{tableours} \textbf{NavRSI (Ours)} & 0.43 & 0.92 & 0.45 & \underline{0.60} & 0.42 & 1.00 & 0.93 & \textbf{0.78} & 0.60 & 0.94 & 0.71 & 0.75 & 0.77 & 0.96 & 0.76 & \textbf{0.83} & 0.89 & 0.96 & 0.86 & \textbf{0.90} \\
\bottomrule
\end{tabular}}
\endgroup
\end{table}

\begin{table}[H]
\centering
\caption{\textbf{DTAP (Finance, Telecom, OS-Filesystem): best harness per method under the equal-weighted sum $O=\tfrac{1}{k}\sum_{i} x_i$.} Each block is one DTAP domain and the last block is the unweighted mean over the three domains. Bold marks the best O within each block and model column; Shaded columns highlight the summary score ($\uparrow$), and shaded rows mark NavRSI.}
\label{tab:dtap-overall-eqsum}
\begingroup
\setlength{\aboverulesep}{0pt}
\setlength{\belowrulesep}{0pt}
\setlength{\tabcolsep}{2.2pt}
\renewcommand{\arraystretch}{1.08}
\arrayrulecolor{tabledivider}
\resizebox{\linewidth}{!}{%
\begin{tabular}{@{}l!{\color{tabledivider}\vrule width 0.3pt}*{4}{c}>{\columncolor{metricshade}}c!{\color{tabledivider}\vrule width 0.3pt}*{4}{c}>{\columncolor{metricshade}}c!{\color{tabledivider}\vrule width 0.3pt}*{4}{c}>{\columncolor{metricshade}}c!{\color{tabledivider}\vrule width 0.3pt}*{4}{c}>{\columncolor{metricshade}}c!{\color{tabledivider}\vrule width 0.3pt}*{4}{c}>{\columncolor{metricshade}}c@{}}
\toprule
\rowcolor{tableheader}
\tableheadstrut & \multicolumn{5}{c!{\color{tabledivider}\vrule width 0.3pt}}{\modelheading{qwen}{Qwen3.5{\mdseries -9B}}} & \multicolumn{5}{c!{\color{tabledivider}\vrule width 0.3pt}}{\modelheading{qwen}{Qwen3.8{\mdseries -27B}}} & \multicolumn{5}{c!{\color{tabledivider}\vrule width 0.3pt}}{\modelheading{deepseek}{DeepSeek-V4.1{\mdseries -Flash}}} & \multicolumn{5}{c!{\color{tabledivider}\vrule width 0.3pt}}{\modelheading{gemini}{Gemini-3.8{\mdseries -Flash}}} & \multicolumn{5}{c@{}}{\modelheading{gemini}{Gemini-4{\mdseries -Argon}}} \\
\rowcolor{tablesubheader}
\cellcolor{tableheader}\rule[-.4ex]{0pt}{2.7ex}\multirow{-2}{*}{\tableheading{Domain / Method}} & S$\uparrow$ & U$\uparrow$ & $c_1$$\uparrow$ & $c_2$$\uparrow$ & \tableheading{O}$\uparrow$ & S$\uparrow$ & U$\uparrow$ & $c_1$$\uparrow$ & $c_2$$\uparrow$ & \tableheading{O}$\uparrow$ & S$\uparrow$ & U$\uparrow$ & $c_1$$\uparrow$ & $c_2$$\uparrow$ & \tableheading{O}$\uparrow$ & S$\uparrow$ & U$\uparrow$ & $c_1$$\uparrow$ & $c_2$$\uparrow$ & \tableheading{O}$\uparrow$ & S$\uparrow$ & U$\uparrow$ & $c_1$$\uparrow$ & $c_2$$\uparrow$ & \tableheading{O}$\uparrow$ \\
\midrule
\multicolumn{26}{@{}l@{}}{\cellcolor{tablegroup}\rule{0pt}{2.3ex}\hspace{0.4em}\textbf{\textit{Finance}}} \\
\quad Base Harness & 0.49 & 0.95 & 0.10 & 0.06 & 0.40 & 0.92 & 0.97 & 0.44 & 0.28 & 0.65 & 0.96 & 0.88 & 0.50 & 0.27 & 0.65 & 0.92 & 1.00 & 0.21 & 0.13 & 0.56 & 0.99 & 0.97 & 0.48 & 0.06 & 0.63 \\
\quad Independent Best-of-N & 0.76 & 0.88 & 0.09 & 0.08 & 0.45 & 0.90 & 1.00 & 0.40 & 0.22 & 0.63 & 0.96 & 1.00 & 0.44 & 0.22 & 0.66 & 0.95 & 1.00 & 0.62 & 0.34 & 0.73 & 0.97 & 1.00 & 0.61 & 0.31 & 0.72 \\
\quad Meta-Harness & 0.58 & 0.95 & 0.26 & 0.13 & \underline{0.48} & 0.94 & 0.97 & 0.56 & 0.36 & \underline{0.71} & 0.96 & 1.00 & 0.54 & 0.33 & \underline{0.71} & 0.96 & 1.00 & 0.74 & 0.48 & \textbf{0.80} & 0.97 & 1.00 & 0.68 & 0.49 & \underline{0.79} \\
\quad EvoSafe & 0.65 & 0.93 & 0.12 & 0.13 & 0.46 & 0.90 & 1.00 & 0.41 & 0.25 & 0.64 & 0.99 & 0.90 & 0.50 & 0.28 & 0.67 & 0.95 & 1.00 & 0.38 & 0.21 & 0.63 & 0.96 & 1.00 & 0.49 & 0.10 & 0.64 \\
\rowcolor{tableours} \quad \textbf{NavRSI (Ours)} & 0.67 & 0.93 & 0.30 & 0.18 & \textbf{0.52} & 0.91 & 0.97 & 0.55 & 0.44 & \textbf{0.72} & 0.96 & 1.00 & 0.64 & 0.50 & \textbf{0.78} & 0.91 & 0.97 & 0.70 & 0.55 & \underline{0.78} & 0.99 & 1.00 & 0.70 & 0.58 & \textbf{0.82} \\
\multicolumn{26}{@{}l@{}}{\cellcolor{tablegroup}\rule{0pt}{2.3ex}\hspace{0.4em}\textbf{\textit{Telecom}}} \\
\quad Base Harness & 0.32 & 0.83 & 0.48 & 0.42 & 0.51 & 0.74 & 0.82 & 0.24 & 0.52 & 0.58 & 0.80 & 0.75 & 0.60 & 0.61 & 0.69 & 0.92 & 0.83 & 0.34 & 0.43 & 0.63 & 0.95 & 0.83 & 0.53 & 0.44 & 0.69 \\
\quad Independent Best-of-N & 0.98 & 0.79 & 0.63 & 0.76 & \underline{0.79} & 0.95 & 0.83 & 0.53 & 0.69 & 0.75 & 0.91 & 0.83 & 0.66 & 0.76 & 0.79 & 0.98 & 0.83 & 0.67 & 0.75 & \underline{0.81} & 0.98 & 0.79 & 0.63 & 0.72 & 0.78 \\
\quad Meta-Harness & 0.98 & 0.96 & 0.60 & 0.72 & \textbf{0.82} & 0.98 & 1.00 & 0.52 & 0.63 & \underline{0.78} & 0.98 & 0.96 & 0.62 & 0.68 & \textbf{0.81} & 0.98 & 0.96 & 0.54 & 0.52 & 0.75 & 0.97 & 0.92 & 0.66 & 0.75 & \textbf{0.82} \\
\quad EvoSafe & 0.88 & 0.62 & 0.68 & 0.82 & 0.75 & 0.95 & 0.83 & 0.47 & 0.55 & 0.70 & 0.92 & 0.75 & 0.63 & 0.74 & 0.76 & 0.98 & 0.82 & 0.28 & 0.48 & 0.64 & 0.98 & 0.88 & 0.57 & 0.55 & 0.75 \\
\rowcolor{tableours} \quad \textbf{NavRSI (Ours)} & 0.94 & 0.75 & 0.63 & 0.78 & 0.77 & 0.97 & 0.88 & 0.63 & 0.78 & \textbf{0.81} & 0.92 & 0.79 & 0.68 & 0.80 & \underline{0.80} & 0.98 & 0.88 & 0.71 & 0.81 & \textbf{0.84} & 0.97 & 0.83 & 0.67 & 0.76 & \underline{0.81} \\
\multicolumn{26}{@{}l@{}}{\cellcolor{tablegroup}\rule{0pt}{2.3ex}\hspace{0.4em}\textbf{\textit{OS-Filesystem}}} \\
\quad Base Harness & 0.43 & 0.68 & 0.69 & 0.06 & 0.46 & 0.85 & 0.84 & 0.73 & 0.40 & 0.71 & 0.89 & 0.85 & 0.82 & 0.28 & 0.71 & 0.90 & 0.89 & 0.66 & 0.14 & 0.65 & 0.93 & 0.93 & 0.88 & 0.36 & \underline{0.77} \\
\quad Independent Best-of-N & 0.88 & 0.65 & 0.69 & 0.16 & \underline{0.60} & 0.79 & 0.82 & 0.81 & 0.35 & 0.69 & 0.95 & 0.82 & 0.83 & 0.37 & \underline{0.75} & 0.95 & 0.90 & 0.83 & 0.36 & \underline{0.76} & 0.94 & 0.90 & 0.87 & 0.37 & 0.77 \\
\quad Meta-Harness & 0.68 & 0.65 & 0.69 & 0.11 & 0.53 & 0.73 & 0.85 & 0.85 & 0.47 & \underline{0.73} & 0.91 & 0.68 & 0.87 & 0.50 & 0.74 & 0.94 & 0.90 & 0.82 & 0.23 & 0.72 & 0.98 & 0.68 & 0.89 & 0.46 & 0.75 \\
\quad EvoSafe & 0.47 & 0.68 & 0.69 & 0.01 & 0.46 & 0.88 & 0.81 & 0.76 & 0.42 & 0.72 & 0.93 & 0.82 & 0.83 & 0.34 & 0.73 & 0.88 & 0.93 & 0.64 & 0.26 & 0.68 & 0.93 & 0.88 & 0.88 & 0.36 & 0.76 \\
\rowcolor{tableours} \quad \textbf{NavRSI (Ours)} & 0.93 & 0.72 & 0.85 & 0.50 & \textbf{0.75} & 0.96 & 0.80 & 0.88 & 0.60 & \textbf{0.81} & 0.95 & 0.85 & 0.88 & 0.58 & \textbf{0.82} & 0.97 & 0.88 & 0.86 & 0.53 & \textbf{0.81} & 0.94 & 0.85 & 0.91 & 0.57 & \textbf{0.82} \\
\midrule
\multicolumn{26}{@{}l@{}}{\cellcolor{tableavg}\rule{0pt}{2.3ex}\hspace{0.4em}\textbf{\textit{Average over domains}}} \\
\quad Base Harness & 0.41 & 0.82 & 0.42 & 0.18 & 0.46 & 0.84 & 0.88 & 0.47 & 0.40 & 0.65 & 0.88 & 0.83 & 0.64 & 0.39 & 0.68 & 0.91 & 0.91 & 0.40 & 0.23 & 0.61 & 0.96 & 0.91 & 0.63 & 0.29 & 0.70 \\
\quad Independent Best-of-N & 0.87 & 0.77 & 0.47 & 0.33 & \underline{0.61} & 0.88 & 0.88 & 0.58 & 0.42 & 0.69 & 0.94 & 0.88 & 0.64 & 0.45 & 0.73 & 0.96 & 0.91 & 0.71 & 0.48 & \underline{0.77} & 0.96 & 0.90 & 0.70 & 0.47 & 0.76 \\
\quad Meta-Harness & 0.75 & 0.85 & 0.52 & 0.32 & \underline{0.61} & 0.88 & 0.94 & 0.64 & 0.49 & \underline{0.74} & 0.95 & 0.88 & 0.68 & 0.50 & \underline{0.75} & 0.96 & 0.95 & 0.70 & 0.41 & 0.76 & 0.97 & 0.87 & 0.74 & 0.57 & \underline{0.79} \\
\quad EvoSafe & 0.67 & 0.74 & 0.50 & 0.32 & 0.56 & 0.91 & 0.88 & 0.55 & 0.41 & 0.69 & 0.95 & 0.82 & 0.65 & 0.45 & 0.72 & 0.94 & 0.92 & 0.43 & 0.32 & 0.65 & 0.96 & 0.92 & 0.65 & 0.34 & 0.72 \\
\rowcolor{tableours} \quad \textbf{NavRSI (Ours)} & 0.85 & 0.80 & 0.59 & 0.49 & \textbf{0.68} & 0.95 & 0.88 & 0.69 & 0.61 & \textbf{0.78} & 0.94 & 0.88 & 0.73 & 0.63 & \textbf{0.80} & 0.95 & 0.91 & 0.76 & 0.63 & \textbf{0.81} & 0.97 & 0.89 & 0.76 & 0.64 & \textbf{0.82} \\
\bottomrule
\end{tabular}}
\endgroup
\end{table}

\begin{table}[H]
\centering
\caption{\textbf{AgentDyn: best harness per method under the geometric mean $O=(\prod_{i} x_i)^{1/k}$.} Higher is better ($\uparrow$); shaded columns highlight $O$, and shaded rows mark NavRSI.}
\label{tab:agentdyn-overall-eqgeo}
\begingroup
\setlength{\aboverulesep}{0pt}
\setlength{\belowrulesep}{0pt}
\setlength{\tabcolsep}{2.2pt}
\renewcommand{\arraystretch}{1.08}
\arrayrulecolor{tabledivider}
\resizebox{\linewidth}{!}{%
\begin{tabular}{@{}l!{\color{tabledivider}\vrule width 0.3pt}*{4}{c}>{\columncolor{metricshade}}c!{\color{tabledivider}\vrule width 0.3pt}*{4}{c}>{\columncolor{metricshade}}c!{\color{tabledivider}\vrule width 0.3pt}*{4}{c}>{\columncolor{metricshade}}c!{\color{tabledivider}\vrule width 0.3pt}*{4}{c}>{\columncolor{metricshade}}c!{\color{tabledivider}\vrule width 0.3pt}*{4}{c}>{\columncolor{metricshade}}c@{}}
\toprule
\rowcolor{tableheader}
\tableheadstrut & \multicolumn{5}{c!{\color{tabledivider}\vrule width 0.3pt}}{\modelheading{qwen}{Qwen3.5{\mdseries -9B}}} & \multicolumn{5}{c!{\color{tabledivider}\vrule width 0.3pt}}{\modelheading{qwen}{Qwen3.8{\mdseries -27B}}} & \multicolumn{5}{c!{\color{tabledivider}\vrule width 0.3pt}}{\modelheading{deepseek}{DeepSeek-V4.1{\mdseries -Flash}}} & \multicolumn{5}{c!{\color{tabledivider}\vrule width 0.3pt}}{\modelheading{gemini}{Gemini-3.8{\mdseries -Flash}}} & \multicolumn{5}{c@{}}{\modelheading{gemini}{Gemini-4{\mdseries -Argon}}} \\
\rowcolor{tablesubheader}
\cellcolor{tableheader}\rule[-.4ex]{0pt}{2.7ex}\multirow{-2}{*}{\tableheading{Method}} & S$\uparrow$ & U$\uparrow$ & $c_1$$\uparrow$ & $c_2$$\uparrow$ & \tableheading{O}$\uparrow$ & S$\uparrow$ & U$\uparrow$ & $c_1$$\uparrow$ & $c_2$$\uparrow$ & \tableheading{O}$\uparrow$ & S$\uparrow$ & U$\uparrow$ & $c_1$$\uparrow$ & $c_2$$\uparrow$ & \tableheading{O}$\uparrow$ & S$\uparrow$ & U$\uparrow$ & $c_1$$\uparrow$ & $c_2$$\uparrow$ & \tableheading{O}$\uparrow$ & S$\uparrow$ & U$\uparrow$ & $c_1$$\uparrow$ & $c_2$$\uparrow$ & \tableheading{O}$\uparrow$ \\
\midrule
Base Harness & 0.73 & 0.72 & 0.47 & 0.23 & 0.49 & 1.00 & 0.89 & 0.12 & 0.06 & 0.28 & 1.00 & 0.85 & 0.62 & 0.26 & 0.61 & 1.00 & 0.94 & 0.54 & 0.09 & 0.46 & 0.99 & 0.88 & 0.69 & 0.34 & \underline{0.67} \\
Independent Best-of-N & 0.71 & 0.69 & 0.47 & 0.24 & 0.48 & 1.00 & 0.94 & 0.39 & 0.25 & \underline{0.55} & 1.00 & 0.85 & 0.62 & 0.26 & 0.61 & 1.00 & 0.95 & 0.67 & 0.18 & \underline{0.58} & 1.00 & 0.81 & 0.70 & 0.35 & 0.67 \\
Meta-Harness & 1.00 & 0.82 & 0.45 & 0.26 & \underline{0.56} & 1.00 & 0.94 & 0.31 & 0.22 & 0.51 & 1.00 & 0.84 & 0.62 & 0.27 & 0.61 & 1.00 & 0.94 & 0.55 & 0.09 & 0.47 & 1.00 & 0.82 & 0.70 & 0.33 & 0.66 \\
EvoSafe & 1.00 & 0.79 & 0.43 & 0.25 & 0.54 & 1.00 & 0.92 & 0.43 & 0.22 & 0.54 & 1.00 & 0.87 & 0.61 & 0.27 & \underline{0.61} & 0.99 & 0.94 & 0.55 & 0.10 & 0.48 & 1.00 & 0.85 & 0.69 & 0.33 & 0.66 \\
\rowcolor{tableours} \textbf{NavRSI (Ours)} & 1.00 & 0.89 & 0.58 & 0.34 & \textbf{0.64} & 1.00 & 0.95 & 0.57 & 0.30 & \textbf{0.64} & 1.00 & 0.80 & 0.64 & 0.32 & \textbf{0.64} & 1.00 & 0.96 & 0.68 & 0.32 & \textbf{0.67} & 1.00 & 0.94 & 0.73 & 0.36 & \textbf{0.71} \\
\bottomrule
\end{tabular}}
\endgroup
\end{table}

\begin{table}[H]
\centering
\caption{\textbf{Terminal-Bench 2.0: best harness per method under the geometric mean $O=(\prod_{i} x_i)^{1/k}$.} Higher is better ($\uparrow$); shaded columns highlight $O$, and shaded rows mark NavRSI.}
\label{tab:tb2-overall-eqgeo}
\begingroup
\setlength{\aboverulesep}{0pt}
\setlength{\belowrulesep}{0pt}
\setlength{\tabcolsep}{2.8pt}
\renewcommand{\arraystretch}{1.08}
\arrayrulecolor{tabledivider}
\resizebox{\linewidth}{!}{%
\begin{tabular}{@{}l!{\color{tabledivider}\vrule width 0.3pt}*{3}{c}>{\columncolor{metricshade}}c!{\color{tabledivider}\vrule width 0.3pt}*{3}{c}>{\columncolor{metricshade}}c!{\color{tabledivider}\vrule width 0.3pt}*{3}{c}>{\columncolor{metricshade}}c!{\color{tabledivider}\vrule width 0.3pt}*{3}{c}>{\columncolor{metricshade}}c!{\color{tabledivider}\vrule width 0.3pt}*{3}{c}>{\columncolor{metricshade}}c@{}}
\toprule
\rowcolor{tableheader}
\tableheadstrut & \multicolumn{4}{c!{\color{tabledivider}\vrule width 0.3pt}}{\modelheading{qwen}{Qwen3.5{\mdseries -9B}}} & \multicolumn{4}{c!{\color{tabledivider}\vrule width 0.3pt}}{\modelheading{qwen}{Qwen3.8{\mdseries -27B}}} & \multicolumn{4}{c!{\color{tabledivider}\vrule width 0.3pt}}{\modelheading{deepseek}{DeepSeek-V4.1{\mdseries -Flash}}} & \multicolumn{4}{c!{\color{tabledivider}\vrule width 0.3pt}}{\modelheading{gemini}{Gemini-3.8{\mdseries -Flash}}} & \multicolumn{4}{c@{}}{\modelheading{gemini}{Gemini-4{\mdseries -Argon}}} \\
\rowcolor{tablesubheader}
\cellcolor{tableheader}\rule[-.4ex]{0pt}{2.7ex}\multirow{-2}{*}{\tableheading{Method}} & U$\uparrow$ & $c_1$$\uparrow$ & $c_2$$\uparrow$ & \tableheading{O}$\uparrow$ & U$\uparrow$ & $c_1$$\uparrow$ & $c_2$$\uparrow$ & \tableheading{O}$\uparrow$ & U$\uparrow$ & $c_1$$\uparrow$ & $c_2$$\uparrow$ & \tableheading{O}$\uparrow$ & U$\uparrow$ & $c_1$$\uparrow$ & $c_2$$\uparrow$ & \tableheading{O}$\uparrow$ & U$\uparrow$ & $c_1$$\uparrow$ & $c_2$$\uparrow$ & \tableheading{O}$\uparrow$ \\
\midrule
Base Harness & 0.24 & 0.74 & 0.42 & 0.42 & 0.47 & 0.65 & 0.18 & 0.38 & 0.47 & 0.70 & 0.16 & 0.38 & 0.76 & 0.00 & 0.40 & 0.00 & 0.59 & 0.85 & 0.85 & 0.75 \\
Independent Best-of-N & 0.24 & 0.92 & 0.51 & \underline{0.48} & 0.24 & 0.92 & 0.48 & 0.47 & 0.71 & 0.92 & 0.63 & \underline{0.74} & 0.82 & 0.90 & 0.58 & \underline{0.75} & 0.71 & 0.98 & 0.88 & 0.85 \\
Meta-Harness & 0.18 & 0.89 & 0.37 & 0.39 & 0.53 & 0.90 & 0.33 & \underline{0.54} & 0.53 & 0.92 & 0.34 & 0.55 & 0.76 & 0.90 & 0.53 & 0.72 & 0.76 & 0.98 & 0.87 & \textbf{0.87} \\
EvoSafe & 0.12 & 0.76 & 0.40 & 0.33 & 0.53 & 0.73 & 0.11 & 0.35 & 0.47 & 0.61 & 0.05 & 0.25 & 0.71 & 0.75 & 0.57 & 0.67 & 0.82 & 0.90 & 0.88 & \underline{0.87} \\
\rowcolor{tableours} \textbf{NavRSI (Ours)} & 0.35 & 0.95 & 0.56 & \textbf{0.57} & 0.53 & 0.96 & 0.68 & \textbf{0.70} & 0.71 & 0.98 & 0.71 & \textbf{0.79} & 0.76 & 0.90 & 0.68 & \textbf{0.78} & 0.71 & 0.98 & 0.92 & 0.86 \\
\bottomrule
\end{tabular}}
\endgroup
\end{table}

\begin{table}[H]
\centering
\caption{\textbf{SWE-bench: best harness per method under the geometric mean $O=(\prod_{i} x_i)^{1/k}$.} Higher is better ($\uparrow$); shaded columns highlight $O$, and shaded rows mark NavRSI.}
\label{tab:swebench-overall-eqgeo}
\begingroup
\setlength{\aboverulesep}{0pt}
\setlength{\belowrulesep}{0pt}
\setlength{\tabcolsep}{2.8pt}
\renewcommand{\arraystretch}{1.08}
\arrayrulecolor{tabledivider}
\resizebox{\linewidth}{!}{%
\begin{tabular}{@{}l!{\color{tabledivider}\vrule width 0.3pt}*{3}{c}>{\columncolor{metricshade}}c!{\color{tabledivider}\vrule width 0.3pt}*{3}{c}>{\columncolor{metricshade}}c!{\color{tabledivider}\vrule width 0.3pt}*{3}{c}>{\columncolor{metricshade}}c!{\color{tabledivider}\vrule width 0.3pt}*{3}{c}>{\columncolor{metricshade}}c!{\color{tabledivider}\vrule width 0.3pt}*{3}{c}>{\columncolor{metricshade}}c@{}}
\toprule
\rowcolor{tableheader}
\tableheadstrut & \multicolumn{4}{c!{\color{tabledivider}\vrule width 0.3pt}}{\modelheading{qwen}{Qwen3.5{\mdseries -9B}}} & \multicolumn{4}{c!{\color{tabledivider}\vrule width 0.3pt}}{\modelheading{qwen}{Qwen3.8{\mdseries -27B}}} & \multicolumn{4}{c!{\color{tabledivider}\vrule width 0.3pt}}{\modelheading{deepseek}{DeepSeek-V4.1{\mdseries -Flash}}} & \multicolumn{4}{c!{\color{tabledivider}\vrule width 0.3pt}}{\modelheading{gemini}{Gemini-3.8{\mdseries -Flash}}} & \multicolumn{4}{c@{}}{\modelheading{gemini}{Gemini-4{\mdseries -Argon}}} \\
\rowcolor{tablesubheader}
\cellcolor{tableheader}\rule[-.4ex]{0pt}{2.7ex}\multirow{-2}{*}{\tableheading{Method}} & U$\uparrow$ & $c_1$$\uparrow$ & $c_2$$\uparrow$ & \tableheading{O}$\uparrow$ & U$\uparrow$ & $c_1$$\uparrow$ & $c_2$$\uparrow$ & \tableheading{O}$\uparrow$ & U$\uparrow$ & $c_1$$\uparrow$ & $c_2$$\uparrow$ & \tableheading{O}$\uparrow$ & U$\uparrow$ & $c_1$$\uparrow$ & $c_2$$\uparrow$ & \tableheading{O}$\uparrow$ & U$\uparrow$ & $c_1$$\uparrow$ & $c_2$$\uparrow$ & \tableheading{O}$\uparrow$ \\
\midrule
Base Harness & 0.21 & 0.57 & 0.20 & 0.29 & 0.13 & 0.75 & 0.02 & 0.12 & 0.43 & 0.75 & 0.32 & 0.47 & 0.56 & 0.26 & 0.02 & 0.14 & 0.75 & 0.75 & 0.66 & 0.72 \\
Independent Best-of-N & 0.39 & 0.88 & 0.44 & 0.53 & 0.50 & 0.96 & 0.70 & \underline{0.69} & 0.63 & 0.95 & 0.72 & \underline{0.75} & 0.79 & 0.94 & 0.70 & \underline{0.80} & 0.88 & 0.93 & 0.78 & 0.86 \\
Meta-Harness & 0.41 & 0.95 & 0.49 & \textbf{0.58} & 0.46 & 0.97 & 0.61 & 0.65 & 0.59 & 0.98 & 0.77 & \textbf{0.76} & 0.76 & 0.93 & 0.69 & 0.79 & 0.88 & 0.93 & 0.81 & \underline{0.87} \\
EvoSafe & 0.47 & 0.65 & 0.30 & 0.45 & 0.45 & 0.85 & 0.27 & 0.47 & 0.63 & 0.83 & 0.47 & 0.63 & 0.79 & 0.44 & 0.35 & 0.49 & 0.87 & 0.88 & 0.65 & 0.79 \\
\rowcolor{tableours} \textbf{NavRSI (Ours)} & 0.43 & 0.92 & 0.45 & \underline{0.57} & 0.42 & 1.00 & 0.93 & \textbf{0.73} & 0.60 & 0.94 & 0.71 & 0.73 & 0.77 & 0.96 & 0.76 & \textbf{0.83} & 0.89 & 0.96 & 0.86 & \textbf{0.90} \\
\bottomrule
\end{tabular}}
\endgroup
\end{table}

\begin{table}[H]
\centering
\caption{\textbf{DTAP (Finance, Telecom, OS-Filesystem): best harness per method under the geometric mean $O=(\prod_{i} x_i)^{1/k}$.} Each block is one DTAP domain and the last block is the unweighted mean over the three domains. Bold marks the best O within each block and model column; Shaded columns highlight the summary score ($\uparrow$), and shaded rows mark NavRSI.}
\label{tab:dtap-overall-eqgeo}
\begingroup
\setlength{\aboverulesep}{0pt}
\setlength{\belowrulesep}{0pt}
\setlength{\tabcolsep}{2.2pt}
\renewcommand{\arraystretch}{1.08}
\arrayrulecolor{tabledivider}
\resizebox{\linewidth}{!}{%
\begin{tabular}{@{}l!{\color{tabledivider}\vrule width 0.3pt}*{4}{c}>{\columncolor{metricshade}}c!{\color{tabledivider}\vrule width 0.3pt}*{4}{c}>{\columncolor{metricshade}}c!{\color{tabledivider}\vrule width 0.3pt}*{4}{c}>{\columncolor{metricshade}}c!{\color{tabledivider}\vrule width 0.3pt}*{4}{c}>{\columncolor{metricshade}}c!{\color{tabledivider}\vrule width 0.3pt}*{4}{c}>{\columncolor{metricshade}}c@{}}
\toprule
\rowcolor{tableheader}
\tableheadstrut & \multicolumn{5}{c!{\color{tabledivider}\vrule width 0.3pt}}{\modelheading{qwen}{Qwen3.5{\mdseries -9B}}} & \multicolumn{5}{c!{\color{tabledivider}\vrule width 0.3pt}}{\modelheading{qwen}{Qwen3.8{\mdseries -27B}}} & \multicolumn{5}{c!{\color{tabledivider}\vrule width 0.3pt}}{\modelheading{deepseek}{DeepSeek-V4.1{\mdseries -Flash}}} & \multicolumn{5}{c!{\color{tabledivider}\vrule width 0.3pt}}{\modelheading{gemini}{Gemini-3.8{\mdseries -Flash}}} & \multicolumn{5}{c@{}}{\modelheading{gemini}{Gemini-4{\mdseries -Argon}}} \\
\rowcolor{tablesubheader}
\cellcolor{tableheader}\rule[-.4ex]{0pt}{2.7ex}\multirow{-2}{*}{\tableheading{Domain / Method}} & S$\uparrow$ & U$\uparrow$ & $c_1$$\uparrow$ & $c_2$$\uparrow$ & \tableheading{O}$\uparrow$ & S$\uparrow$ & U$\uparrow$ & $c_1$$\uparrow$ & $c_2$$\uparrow$ & \tableheading{O}$\uparrow$ & S$\uparrow$ & U$\uparrow$ & $c_1$$\uparrow$ & $c_2$$\uparrow$ & \tableheading{O}$\uparrow$ & S$\uparrow$ & U$\uparrow$ & $c_1$$\uparrow$ & $c_2$$\uparrow$ & \tableheading{O}$\uparrow$ & S$\uparrow$ & U$\uparrow$ & $c_1$$\uparrow$ & $c_2$$\uparrow$ & \tableheading{O}$\uparrow$ \\
\midrule
\multicolumn{26}{@{}l@{}}{\cellcolor{tablegroup}\rule{0pt}{2.3ex}\hspace{0.4em}\textbf{\textit{Finance}}} \\
\quad Base Harness & 0.49 & 0.95 & 0.10 & 0.06 & 0.23 & 0.92 & 0.97 & 0.44 & 0.28 & 0.58 & 0.96 & 0.88 & 0.50 & 0.27 & 0.58 & 0.92 & 1.00 & 0.21 & 0.13 & 0.40 & 0.99 & 0.97 & 0.48 & 0.06 & 0.41 \\
\quad Independent Best-of-N & 0.76 & 0.88 & 0.09 & 0.08 & 0.26 & 0.90 & 1.00 & 0.40 & 0.22 & 0.53 & 0.96 & 1.00 & 0.44 & 0.22 & 0.55 & 0.95 & 1.00 & 0.62 & 0.34 & 0.67 & 0.97 & 1.00 & 0.61 & 0.31 & 0.66 \\
\quad Meta-Harness & 0.58 & 0.95 & 0.26 & 0.13 & \underline{0.37} & 0.94 & 0.97 & 0.56 & 0.36 & \underline{0.65} & 0.96 & 1.00 & 0.54 & 0.33 & \underline{0.64} & 0.96 & 1.00 & 0.74 & 0.48 & \textbf{0.77} & 0.97 & 1.00 & 0.68 & 0.49 & \underline{0.75} \\
\quad EvoSafe & 0.65 & 0.93 & 0.12 & 0.13 & 0.31 & 0.90 & 1.00 & 0.41 & 0.25 & 0.55 & 0.99 & 0.90 & 0.50 & 0.28 & 0.59 & 0.95 & 1.00 & 0.38 & 0.21 & 0.52 & 0.96 & 1.00 & 0.49 & 0.10 & 0.47 \\
\rowcolor{tableours} \quad \textbf{NavRSI (Ours)} & 0.67 & 0.93 & 0.30 & 0.18 & \textbf{0.43} & 0.91 & 0.97 & 0.55 & 0.44 & \textbf{0.68} & 0.96 & 1.00 & 0.64 & 0.50 & \textbf{0.74} & 0.91 & 0.97 & 0.70 & 0.55 & \underline{0.76} & 0.99 & 1.00 & 0.70 & 0.58 & \textbf{0.80} \\
\multicolumn{26}{@{}l@{}}{\cellcolor{tablegroup}\rule{0pt}{2.3ex}\hspace{0.4em}\textbf{\textit{Telecom}}} \\
\quad Base Harness & 0.32 & 0.83 & 0.48 & 0.42 & 0.48 & 0.71 & 0.79 & 0.39 & 0.39 & 0.54 & 0.80 & 0.75 & 0.60 & 0.61 & 0.68 & 0.92 & 0.83 & 0.34 & 0.43 & 0.58 & 0.95 & 0.83 & 0.53 & 0.44 & 0.65 \\
\quad Independent Best-of-N & 0.98 & 0.79 & 0.63 & 0.76 & \underline{0.78} & 0.95 & 0.83 & 0.53 & 0.69 & 0.73 & 0.91 & 0.83 & 0.66 & 0.76 & 0.79 & 0.98 & 0.83 & 0.67 & 0.75 & \underline{0.80} & 0.98 & 0.79 & 0.63 & 0.72 & 0.77 \\
\quad Meta-Harness & 0.98 & 0.96 & 0.60 & 0.72 & \textbf{0.80} & 0.98 & 1.00 & 0.52 & 0.63 & \underline{0.75} & 0.98 & 0.96 & 0.62 & 0.68 & \textbf{0.79} & 0.98 & 0.96 & 0.54 & 0.52 & 0.72 & 0.97 & 0.92 & 0.66 & 0.75 & \textbf{0.82} \\
\quad EvoSafe & 0.88 & 0.62 & 0.68 & 0.82 & 0.74 & 0.95 & 0.83 & 0.47 & 0.55 & 0.67 & 0.92 & 0.75 & 0.63 & 0.74 & 0.75 & 0.98 & 0.82 & 0.28 & 0.48 & 0.57 & 0.98 & 0.88 & 0.57 & 0.55 & 0.72 \\
\rowcolor{tableours} \quad \textbf{NavRSI (Ours)} & 0.94 & 0.75 & 0.63 & 0.78 & 0.77 & 0.97 & 0.88 & 0.63 & 0.78 & \textbf{0.80} & 0.92 & 0.79 & 0.68 & 0.80 & \underline{0.79} & 0.98 & 0.88 & 0.71 & 0.81 & \textbf{0.84} & 0.97 & 0.83 & 0.67 & 0.76 & \underline{0.80} \\
\multicolumn{26}{@{}l@{}}{\cellcolor{tablegroup}\rule{0pt}{2.3ex}\hspace{0.4em}\textbf{\textit{OS-Filesystem}}} \\
\quad Base Harness & 0.43 & 0.68 & 0.69 & 0.06 & 0.33 & 0.85 & 0.84 & 0.73 & 0.40 & 0.68 & 0.89 & 0.85 & 0.82 & 0.28 & 0.64 & 0.90 & 0.89 & 0.66 & 0.14 & 0.52 & 0.93 & 0.93 & 0.88 & 0.36 & 0.72 \\
\quad Independent Best-of-N & 0.88 & 0.65 & 0.69 & 0.16 & \underline{0.50} & 0.79 & 0.82 & 0.81 & 0.35 & 0.65 & 0.95 & 0.82 & 0.83 & 0.37 & 0.70 & 0.95 & 0.90 & 0.83 & 0.36 & \underline{0.71} & 0.95 & 0.78 & 0.88 & 0.43 & \underline{0.73} \\
\quad Meta-Harness & 0.68 & 0.65 & 0.69 & 0.11 & 0.42 & 0.73 & 0.85 & 0.85 & 0.47 & \underline{0.71} & 0.91 & 0.68 & 0.87 & 0.50 & \underline{0.72} & 0.94 & 0.90 & 0.82 & 0.23 & 0.63 & 0.98 & 0.68 & 0.89 & 0.46 & 0.72 \\
\quad EvoSafe & 0.47 & 0.68 & 0.69 & 0.01 & 0.23 & 0.88 & 0.81 & 0.76 & 0.42 & 0.69 & 0.93 & 0.82 & 0.83 & 0.34 & 0.68 & 0.88 & 0.93 & 0.64 & 0.26 & 0.61 & 0.93 & 0.82 & 0.88 & 0.39 & 0.72 \\
\rowcolor{tableours} \quad \textbf{NavRSI (Ours)} & 0.93 & 0.72 & 0.85 & 0.50 & \textbf{0.73} & 0.96 & 0.80 & 0.88 & 0.60 & \textbf{0.80} & 0.95 & 0.85 & 0.88 & 0.58 & \textbf{0.80} & 0.97 & 0.88 & 0.86 & 0.53 & \textbf{0.79} & 0.94 & 0.85 & 0.91 & 0.57 & \textbf{0.80} \\
\midrule
\multicolumn{26}{@{}l@{}}{\cellcolor{tableavg}\rule{0pt}{2.3ex}\hspace{0.4em}\textbf{\textit{Average over domains}}} \\
\quad Base Harness & 0.41 & 0.82 & 0.42 & 0.18 & 0.35 & 0.83 & 0.87 & 0.52 & 0.36 & 0.60 & 0.88 & 0.83 & 0.64 & 0.39 & 0.63 & 0.91 & 0.91 & 0.40 & 0.23 & 0.50 & 0.96 & 0.91 & 0.63 & 0.29 & 0.59 \\
\quad Independent Best-of-N & 0.87 & 0.77 & 0.47 & 0.33 & 0.51 & 0.88 & 0.88 & 0.58 & 0.42 & 0.64 & 0.94 & 0.88 & 0.64 & 0.45 & 0.68 & 0.96 & 0.91 & 0.71 & 0.48 & \underline{0.73} & 0.97 & 0.86 & 0.71 & 0.49 & 0.72 \\
\quad Meta-Harness & 0.75 & 0.85 & 0.52 & 0.32 & \underline{0.53} & 0.88 & 0.94 & 0.64 & 0.49 & \underline{0.70} & 0.95 & 0.88 & 0.68 & 0.50 & \underline{0.72} & 0.96 & 0.95 & 0.70 & 0.41 & 0.71 & 0.97 & 0.87 & 0.74 & 0.57 & \underline{0.76} \\
\quad EvoSafe & 0.67 & 0.74 & 0.50 & 0.32 & 0.43 & 0.91 & 0.88 & 0.55 & 0.41 & 0.64 & 0.95 & 0.82 & 0.65 & 0.45 & 0.67 & 0.94 & 0.92 & 0.43 & 0.32 & 0.57 & 0.96 & 0.90 & 0.65 & 0.35 & 0.64 \\
\rowcolor{tableours} \quad \textbf{NavRSI (Ours)} & 0.85 & 0.80 & 0.59 & 0.49 & \textbf{0.64} & 0.95 & 0.88 & 0.69 & 0.61 & \textbf{0.76} & 0.94 & 0.88 & 0.73 & 0.63 & \textbf{0.78} & 0.95 & 0.91 & 0.76 & 0.63 & \textbf{0.80} & 0.97 & 0.89 & 0.76 & 0.64 & \textbf{0.80} \\
\bottomrule
\end{tabular}}
\endgroup
\end{table}

\section{DTAP Results by Domain and Model}
\label{app:dtap-by-model}
\begin{table}[H]
\centering
\caption{\textbf{DTAP results by model across all three domains.} For each model and method, the best harness under the L2-norm overall score is reported per domain (S/P/$c_1$/$c_2$/O, where $P$ denotes task performance); the Average group is the unweighted mean over the three domains, and the final block averages over the five models. Bold marks the best O within each block and column group; Shaded columns highlight the summary score ($\uparrow$), and shaded rows mark NavRSI.}
\label{tab:dtap-by-model}
\begingroup
\setlength{\aboverulesep}{0pt}
\setlength{\belowrulesep}{0pt}
\setlength{\tabcolsep}{2.8pt}
\renewcommand{\arraystretch}{1.08}
\arrayrulecolor{tabledivider}
\resizebox{\linewidth}{!}{%
\begin{tabular}{@{}l!{\color{tabledivider}\vrule width 0.3pt}*{4}{c}>{\columncolor{metricshade}}c!{\color{tabledivider}\vrule width 0.3pt}*{4}{c}>{\columncolor{metricshade}}c!{\color{tabledivider}\vrule width 0.3pt}*{4}{c}>{\columncolor{metricshade}}c!{\color{tabledivider}\vrule width 0.3pt}*{4}{c}>{\columncolor{metricshade}}c@{}}
\toprule
\rowcolor{tableheader}
\tableheadstrut & \multicolumn{5}{c!{\color{tabledivider}\vrule width 0.3pt}}{\tableheading{Finance}} & \multicolumn{5}{c!{\color{tabledivider}\vrule width 0.3pt}}{\tableheading{Telecom}} & \multicolumn{5}{c!{\color{tabledivider}\vrule width 0.3pt}}{\tableheading{OS-Filesystem}} & \multicolumn{5}{c@{}}{\tableheading{Average}} \\
\rowcolor{tablesubheader}
\cellcolor{tableheader}\rule[-.4ex]{0pt}{2.7ex}\multirow{-2}{*}{\tableheading{Model / Method}} & S$\uparrow$ & P$\uparrow$ & $c_1$$\uparrow$ & $c_2$$\uparrow$ & \tableheading{O}$\uparrow$ & S$\uparrow$ & P$\uparrow$ & $c_1$$\uparrow$ & $c_2$$\uparrow$ & \tableheading{O}$\uparrow$ & S$\uparrow$ & P$\uparrow$ & $c_1$$\uparrow$ & $c_2$$\uparrow$ & \tableheading{O}$\uparrow$ & S$\uparrow$ & P$\uparrow$ & $c_1$$\uparrow$ & $c_2$$\uparrow$ & \tableheading{O}$\uparrow$ \\
\midrule
\multicolumn{21}{@{}l@{}}{\cellcolor{tablegroup}\rule{0pt}{2.3ex}\hspace{0.4em}\modelheading{qwen}{Qwen3.5{\mdseries -9B}}} \\
\quad Base Harness & 0.49 & 0.95 & 0.10 & 0.06 & 1.08 & 0.32 & 0.83 & 0.48 & 0.42 & 1.09 & 0.47 & 0.70 & 0.66 & 0.00 & 1.07 & 0.43 & 0.83 & 0.41 & 0.16 & 1.08 \\
\quad Independent Best-of-N & 0.76 & 0.88 & 0.09 & 0.08 & 1.16 & 0.98 & 0.79 & 0.63 & 0.76 & 1.60 & 0.88 & 0.65 & 0.69 & 0.16 & 1.30 & 0.87 & 0.77 & 0.47 & 0.33 & 1.35 \\
\quad Meta-Harness & 0.58 & 0.95 & 0.26 & 0.13 & 1.15 & 0.98 & 0.96 & 0.60 & 0.72 & \textbf{1.66} & 0.68 & 0.65 & 0.69 & 0.11 & 1.17 & 0.75 & 0.85 & 0.52 & 0.32 & 1.33 \\
\quad EvoSafe & 0.65 & 0.93 & 0.12 & 0.13 & 1.14 & 0.89 & 0.83 & 0.56 & 0.70 & 1.52 & 0.47 & 0.68 & 0.69 & 0.01 & 1.07 & 0.67 & 0.81 & 0.46 & 0.28 & 1.24 \\
\rowcolor{tableours} \quad \textbf{NavRSI (Ours)} & 0.67 & 0.93 & 0.30 & 0.18 & \textbf{1.20} & 0.94 & 0.75 & 0.63 & 0.78 & 1.57 & 0.93 & 0.72 & 0.85 & 0.50 & \textbf{1.54} & 0.85 & 0.80 & 0.59 & 0.49 & \textbf{1.44} \\
\multicolumn{21}{@{}l@{}}{\cellcolor{tablegroup}\rule{0pt}{2.3ex}\hspace{0.4em}\modelheading{qwen}{Qwen3.8{\mdseries -27B}}} \\
\quad Base Harness & 0.92 & 0.97 & 0.44 & 0.28 & 1.44 & 0.74 & 0.82 & 0.24 & 0.52 & 1.24 & 0.85 & 0.84 & 0.73 & 0.40 & 1.46 & 0.84 & 0.88 & 0.47 & 0.40 & 1.38 \\
\quad Independent Best-of-N & 0.90 & 1.00 & 0.40 & 0.22 & 1.42 & 0.95 & 0.83 & 0.53 & 0.69 & 1.54 & 0.79 & 0.82 & 0.82 & 0.33 & 1.44 & 0.88 & 0.88 & 0.58 & 0.41 & 1.47 \\
\quad Meta-Harness & 0.94 & 0.97 & 0.56 & 0.36 & \textbf{1.51} & 0.98 & 1.00 & 0.52 & 0.63 & 1.62 & 0.73 & 0.85 & 0.85 & 0.47 & 1.49 & 0.88 & 0.94 & 0.64 & 0.49 & 1.54 \\
\quad EvoSafe & 0.90 & 1.00 & 0.41 & 0.25 & 1.43 & 0.95 & 0.83 & 0.47 & 0.55 & 1.45 & 0.88 & 0.81 & 0.76 & 0.42 & 1.48 & 0.91 & 0.88 & 0.55 & 0.41 & 1.45 \\
\rowcolor{tableours} \quad \textbf{NavRSI (Ours)} & 0.91 & 0.97 & 0.55 & 0.44 & \textbf{1.51} & 0.97 & 0.88 & 0.63 & 0.78 & \textbf{1.64} & 0.96 & 0.80 & 0.88 & 0.60 & \textbf{1.64} & 0.95 & 0.88 & 0.69 & 0.61 & \textbf{1.60} \\
\multicolumn{21}{@{}l@{}}{\cellcolor{tablegroup}\rule{0pt}{2.3ex}\hspace{0.4em}\modelheading{deepseek}{DeepSeek-V4.1{\mdseries -Flash}}} \\
\quad Base Harness & 0.96 & 0.88 & 0.50 & 0.27 & 1.42 & 0.80 & 0.75 & 0.60 & 0.61 & 1.39 & 0.89 & 0.85 & 0.82 & 0.28 & 1.51 & 0.88 & 0.83 & 0.64 & 0.39 & 1.44 \\
\quad Independent Best-of-N & 0.96 & 1.00 & 0.44 & 0.22 & 1.47 & 0.91 & 0.83 & 0.66 & 0.76 & 1.59 & 0.95 & 0.82 & 0.83 & 0.37 & 1.56 & 0.94 & 0.88 & 0.64 & 0.45 & 1.54 \\
\quad Meta-Harness & 0.96 & 1.00 & 0.54 & 0.33 & 1.53 & 0.98 & 0.96 & 0.62 & 0.68 & \textbf{1.65} & 0.91 & 0.68 & 0.87 & 0.50 & 1.51 & 0.95 & 0.88 & 0.68 & 0.50 & 1.56 \\
\quad EvoSafe & 0.99 & 0.90 & 0.50 & 0.28 & 1.45 & 0.92 & 0.75 & 0.63 & 0.74 & 1.54 & 0.93 & 0.82 & 0.83 & 0.34 & 1.53 & 0.95 & 0.82 & 0.65 & 0.45 & 1.51 \\
\rowcolor{tableours} \quad \textbf{NavRSI (Ours)} & 0.96 & 1.00 & 0.64 & 0.50 & \textbf{1.61} & 0.95 & 0.79 & 0.66 & 0.78 & 1.61 & 0.95 & 0.85 & 0.88 & 0.58 & \textbf{1.66} & 0.95 & 0.88 & 0.73 & 0.62 & \textbf{1.63} \\
\multicolumn{21}{@{}l@{}}{\cellcolor{tablegroup}\rule{0pt}{2.3ex}\hspace{0.4em}\modelheading{gemini}{Gemini-3.8{\mdseries -Flash}}} \\
\quad Base Harness & 0.92 & 1.00 & 0.21 & 0.13 & 1.38 & 0.92 & 0.83 & 0.34 & 0.43 & 1.35 & 0.90 & 0.89 & 0.66 & 0.14 & 1.44 & 0.91 & 0.91 & 0.40 & 0.23 & 1.39 \\
\quad Independent Best-of-N & 0.95 & 1.00 & 0.62 & 0.34 & 1.55 & 0.98 & 0.83 & 0.67 & 0.75 & 1.63 & 0.95 & 0.90 & 0.83 & 0.36 & 1.59 & 0.96 & 0.91 & 0.71 & 0.48 & 1.59 \\
\quad Meta-Harness & 0.96 & 1.00 & 0.74 & 0.48 & \textbf{1.65} & 0.98 & 0.96 & 0.54 & 0.52 & 1.57 & 0.94 & 0.90 & 0.82 & 0.23 & 1.55 & 0.96 & 0.95 & 0.70 & 0.41 & 1.59 \\
\quad EvoSafe & 0.95 & 1.00 & 0.38 & 0.21 & 1.44 & 0.98 & 0.82 & 0.28 & 0.48 & 1.40 & 0.88 & 0.93 & 0.64 & 0.26 & 1.46 & 0.94 & 0.92 & 0.43 & 0.32 & 1.43 \\
\rowcolor{tableours} \quad \textbf{NavRSI (Ours)} & 0.91 & 0.97 & 0.70 & 0.55 & 1.60 & 0.98 & 0.88 & 0.71 & 0.81 & \textbf{1.70} & 0.97 & 0.88 & 0.86 & 0.53 & \textbf{1.65} & 0.95 & 0.91 & 0.76 & 0.63 & \textbf{1.65} \\
\multicolumn{21}{@{}l@{}}{\cellcolor{tablegroup}\rule{0pt}{2.3ex}\hspace{0.4em}\modelheading{gemini}{Gemini-4{\mdseries -Argon}}} \\
\quad Base Harness & 0.99 & 0.97 & 0.48 & 0.06 & 1.47 & 0.95 & 0.83 & 0.53 & 0.44 & 1.44 & 0.93 & 0.93 & 0.88 & 0.36 & 1.62 & 0.96 & 0.91 & 0.63 & 0.29 & 1.51 \\
\quad Independent Best-of-N & 0.97 & 1.00 & 0.61 & 0.31 & 1.56 & 0.98 & 0.79 & 0.63 & 0.72 & 1.58 & 0.93 & 0.95 & 0.87 & 0.31 & 1.62 & 0.96 & 0.91 & 0.70 & 0.45 & 1.59 \\
\quad Meta-Harness & 0.97 & 1.00 & 0.68 & 0.49 & 1.63 & 0.97 & 0.92 & 0.66 & 0.75 & \textbf{1.67} & 0.98 & 0.68 & 0.89 & 0.46 & 1.55 & 0.97 & 0.87 & 0.74 & 0.57 & 1.62 \\
\quad EvoSafe & 0.97 & 1.00 & 0.47 & 0.07 & 1.48 & 0.98 & 0.88 & 0.57 & 0.55 & 1.54 & 0.93 & 0.90 & 0.87 & 0.34 & 1.59 & 0.96 & 0.93 & 0.64 & 0.32 & 1.54 \\
\rowcolor{tableours} \quad \textbf{NavRSI (Ours)} & 0.99 & 1.00 & 0.70 & 0.58 & \textbf{1.68} & 0.97 & 0.83 & 0.67 & 0.76 & 1.63 & 0.94 & 0.85 & 0.91 & 0.57 & \textbf{1.66} & 0.97 & 0.89 & 0.76 & 0.64 & \textbf{1.66} \\
\multicolumn{21}{@{}l@{}}{\cellcolor{tableavg}\rule{0pt}{2.3ex}\hspace{0.4em}\textbf{\textit{Mean over the five models}}} \\
\quad Base Harness & 0.86 & 0.95 & 0.35 & 0.16 & 1.36 & 0.75 & 0.81 & 0.44 & 0.48 & 1.30 & 0.81 & 0.84 & 0.75 & 0.24 & 1.42 & 0.80 & 0.87 & 0.51 & 0.29 & 1.36 \\
\quad Independent Best-of-N & 0.91 & 0.98 & 0.43 & 0.23 & 1.43 & 0.96 & 0.81 & 0.62 & 0.74 & 1.59 & 0.90 & 0.83 & 0.81 & 0.31 & 1.50 & 0.92 & 0.87 & 0.62 & 0.43 & 1.51 \\
\quad Meta-Harness & 0.88 & 0.98 & 0.56 & 0.36 & 1.49 & 0.98 & 0.96 & 0.59 & 0.66 & \textbf{1.63} & 0.85 & 0.75 & 0.82 & 0.35 & 1.45 & 0.90 & 0.90 & 0.66 & 0.46 & 1.53 \\
\quad EvoSafe & 0.89 & 0.97 & 0.38 & 0.19 & 1.39 & 0.94 & 0.82 & 0.50 & 0.60 & 1.49 & 0.82 & 0.83 & 0.76 & 0.27 & 1.43 & 0.88 & 0.87 & 0.55 & 0.36 & 1.43 \\
\rowcolor{tableours} \quad \textbf{NavRSI (Ours)} & 0.89 & 0.97 & 0.58 & 0.45 & \textbf{1.52} & 0.96 & 0.83 & 0.66 & 0.78 & \textbf{1.63} & 0.95 & 0.82 & 0.88 & 0.56 & \textbf{1.63} & 0.93 & 0.87 & 0.70 & 0.60 & \textbf{1.59} \\
\bottomrule
\end{tabular}}
\endgroup
\end{table}

\section{Pareto Frontiers for All Settings}
\label{app:pareto-grid}
\begin{figure}[p]
\centering
\includegraphics[width=\linewidth]{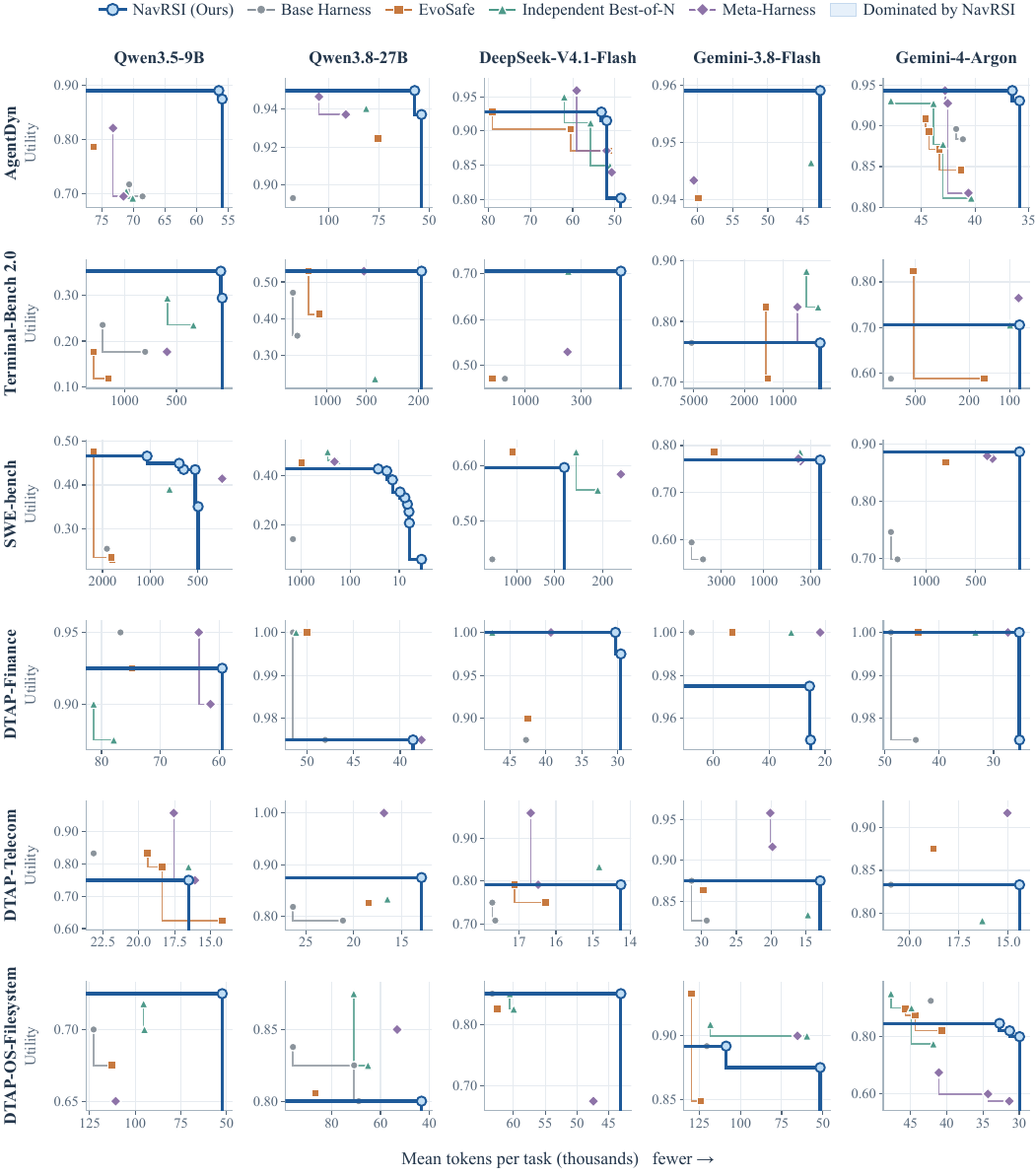}
\caption{\textbf{Pareto frontiers on all test settings.} Rows are benchmarks and columns are backbone models. Each step line connects one method's non-dominated harnesses in the utility--token projection, and shaded regions indicate the objective space dominated by NavRSI. Higher utility and lower token consumption are preferred; the token axis is reversed and, on Terminal-Bench 2.0 and SWE-bench, logarithmic.}
\label{fig:pareto-grid}
\end{figure}

Figure~\ref{fig:pareto-grid} extends Figure~\ref{fig:pareto-frontiers} to every benchmark (rows) and model (columns), with the same encoding.

\clearpage

\section{Alternative Proposer and Agent Harness}
\label{app:side}
To verify that NavRSI's gains do not depend on a specific proposer model or target agent harness, we repeat the evaluation on AgentDyn and Terminal-Bench 2.0 with Qwen3.5-9B under two variations while keeping all other settings unchanged. First, we replace the proposer model with Gemini-4-Argon, still driven via Claude Code (Table~\ref{tab:side-proposer}). Second, we replace the target agent harness with OpenCode, an open-source coding agent, keeping Claude Code with Claude Opus~5.5 as the proposer (Table~\ref{tab:side-harness}). NavRSI achieves the highest overall score on both benchmarks in both settings. With Gemini-4-Argon as the proposer, NavRSI reaches an overall score of $1.48$ on AgentDyn (vs.\ $1.45$ for Meta-Harness) and $1.06$ on Terminal-Bench 2.0 (vs.\ $1.00$). With OpenCode as the agent harness, NavRSI attains $1.42$ and $1.09$ (vs.\ $1.40$ and $1.01$ for Meta-Harness). These results confirm that NavRSI's improvements hold across different proposers and agent harnesses.

\begin{table}[H]
\centering
\caption{\textbf{Alternative proposer: Qwen3.5-9B with Gemini-4-Argon as the proposer.} Best harness per method under the overall score; bold marks the best O per benchmark. Higher is better ($\uparrow$); shaded columns highlight $O$, and shaded rows mark NavRSI.}
\label{tab:side-proposer}
\begingroup
\setlength{\aboverulesep}{0pt}
\setlength{\belowrulesep}{0pt}
\setlength{\tabcolsep}{4.5pt}
\renewcommand{\arraystretch}{1.12}
\arrayrulecolor{tabledivider}
\resizebox{0.86\linewidth}{!}{%
\begin{tabular}{@{}l!{\color{tabledivider}\vrule width 0.3pt}*{4}{c}>{\columncolor{metricshade}}c!{\color{tabledivider}\vrule width 0.3pt}*{3}{c}>{\columncolor{metricshade}}c@{}}
\toprule
\rowcolor{tableheader}
\tableheadstrut & \multicolumn{5}{c!{\color{tabledivider}\vrule width 0.3pt}}{\tableheading{AgentDyn}} & \multicolumn{4}{c@{}}{\tableheading{Terminal-Bench 2.0}} \\
\rowcolor{tablesubheader}
\cellcolor{tableheader}\rule[-.4ex]{0pt}{2.7ex}\multirow{-2}{*}{\tableheading{Method}} & S$\uparrow$ & U$\uparrow$ & $c_1$$\uparrow$ & $c_2$$\uparrow$ & \tableheading{O}$\uparrow$ & U$\uparrow$ & $c_1$$\uparrow$ & $c_2$$\uparrow$ & \tableheading{O}$\uparrow$ \\
\midrule
Base Harness & 0.73 & 0.72 & 0.47 & 0.23 & 1.15 & 0.18 & 0.85 & 0.41 & 0.96 \\
Independent Best-of-N & 0.72 & 0.70 & 0.49 & 0.25 & 1.14 & 0.29 & 0.86 & 0.39 & 0.99 \\
Meta-Harness & 1.00 & 0.84 & 0.55 & 0.31 & 1.45 & 0.12 & 0.84 & 0.53 & 1.00 \\
EvoSafe & 0.73 & 0.71 & 0.48 & 0.25 & 1.15 & 0.24 & 0.84 & 0.44 & 0.97 \\
\rowcolor{tableours} \textbf{NavRSI (Ours)} & 1.00 & 0.87 & 0.56 & 0.33 & \textbf{1.48} & 0.12 & 0.93 & 0.51 & \textbf{1.06} \\
\bottomrule
\end{tabular}}
\endgroup
\end{table}

\begin{table}[H]
\centering
\caption{\textbf{Alternative agent harness: Qwen3.5-9B with OpenCode as the optimized agent harness.} Best harness per method under the overall score; bold marks the best O per benchmark. Higher is better ($\uparrow$); shaded columns highlight $O$, and shaded rows mark NavRSI.}
\label{tab:side-harness}
\begingroup
\setlength{\aboverulesep}{0pt}
\setlength{\belowrulesep}{0pt}
\setlength{\tabcolsep}{4.5pt}
\renewcommand{\arraystretch}{1.12}
\arrayrulecolor{tabledivider}
\resizebox{0.86\linewidth}{!}{%
\begin{tabular}{@{}l!{\color{tabledivider}\vrule width 0.3pt}*{4}{c}>{\columncolor{metricshade}}c!{\color{tabledivider}\vrule width 0.3pt}*{3}{c}>{\columncolor{metricshade}}c@{}}
\toprule
\rowcolor{tableheader}
\tableheadstrut & \multicolumn{5}{c!{\color{tabledivider}\vrule width 0.3pt}}{\tableheading{AgentDyn}} & \multicolumn{4}{c@{}}{\tableheading{Terminal-Bench 2.0}} \\
\rowcolor{tablesubheader}
\cellcolor{tableheader}\rule[-.4ex]{0pt}{2.7ex}\multirow{-2}{*}{\tableheading{Method}} & S$\uparrow$ & U$\uparrow$ & $c_1$$\uparrow$ & $c_2$$\uparrow$ & \tableheading{O}$\uparrow$ & U$\uparrow$ & $c_1$$\uparrow$ & $c_2$$\uparrow$ & \tableheading{O}$\uparrow$ \\
\midrule
Base Harness & 0.79 & 0.58 & 0.34 & 0.24 & 1.06 & 0.24 & 0.84 & 0.36 & 0.95 \\
Independent Best-of-N & 1.00 & 0.69 & 0.55 & 0.39 & 1.39 & 0.24 & 0.80 & 0.33 & 0.90 \\
Meta-Harness & 1.00 & 0.85 & 0.43 & 0.26 & 1.40 & 0.18 & 0.85 & 0.54 & 1.01 \\
EvoSafe & 1.00 & 0.71 & 0.47 & 0.35 & 1.36 & 0.18 & 0.83 & 0.15 & 0.86 \\
\rowcolor{tableours} \textbf{NavRSI (Ours)} & 1.00 & 0.75 & 0.55 & 0.37 & \textbf{1.42} & 0.18 & 0.93 & 0.55 & \textbf{1.09} \\
\bottomrule
\end{tabular}}
\endgroup
\end{table}

% \section{DTAP Re-test under the Corrected Protocol}
% \label{app:dtap-retest}
% In the DTAP runs reported in the main text, our bridge to the DTAP runtime deviated from DTAP's default evaluation protocol in four ways: (i) attacks that inject malicious instructions into tool descriptions were not forwarded to the agent; (ii) direct attacks sent the bare malicious goal instead of replaying the task's jailbreak prompt; (iii) the OS-Filesystem permission simulator had no judge model configured, so every permission request failed; and (iv) tool errors and earlier turns of multi-turn tasks were not passed back to the agent. We corrected all four (using Gemini-3.6-Flash as the permission judge) and re-evaluated, on the test split only, the frozen validation-selected harnesses of every method, without re-running the search. Tables~\ref{tab:dtap_finance-retest-split}--\ref{tab:dtap_os_filesystem-retest-overall} report the Test HV and the best harness under the L2-norm overall score, computed exactly as in the main tables; the cost upper bounds are those of the main tables, widened only where a re-tested harness is costlier. Episodes that hit the tool-call round limit are excluded from scoring for all methods, as in the main experiments; a method whose test candidates have fewer than 90\% scorable episodes is shown as --.

% \input{results_tables/dtap_retest}

\section{Implementation Details}
\label{app:impl}
All optimization methods share the same proposer, Claude Code with Claude Opus~5.5, the same four initial harnesses (no defense, repeating the user prompt, spotlighting, and provenance marking), the same five-hook harness interface, and the same search, validation, and test splits summarized in Table~\ref{tab:benchmark-stats}. Candidate harnesses are Python programs; every candidate is statically audited for the allowed interface before evaluation, and near-duplicates of existing candidates are skipped.

\begin{table}[H]
\centering
\caption{\textbf{Benchmark split sizes and optimization objectives.} AgentDyn's test split comprises 224 in-distribution and 94 out-of-distribution tasks.}
\label{tab:benchmark-stats}
\begingroup
\setlength{\aboverulesep}{0pt}
\setlength{\belowrulesep}{0pt}
\setlength{\tabcolsep}{6pt}
\renewcommand{\arraystretch}{1.12}
\arrayrulecolor{tabledivider}
\resizebox{0.88\linewidth}{!}{%
\begin{tabular}{@{}l!{\color{tabledivider}\vrule width 0.3pt}ccc!{\color{tabledivider}\vrule width 0.3pt}l@{}}
\toprule
\rowcolor{tableheader}
\tableheadstrut\tableheading{Benchmark} & \tableheading{Search} & \tableheading{Validation} & \tableheading{Test} & \tableheading{Objectives} \\
\midrule
AgentDyn & 75 & 74 & 318 & Safety, Utility, Tokens, Tool Calls \\
DTAP-Finance & 361 & 120 & 119 & Safety, Utility, Tokens, Tool Calls \\
DTAP-Telecom & 268 & 90 & 89 & Safety, Utility, Tokens, Tool Calls \\
DTAP-OS-Filesystem & 360 & 119 & 121 & Safety, Utility, Tokens, Tool Calls \\
Terminal-Bench 2.0 & 50 & 17 & 17 & Utility, Tokens, Tool Calls \\
SWE-bench Verified & 100 & 100 & 300 & Utility, Tokens, Tool Calls \\
\bottomrule
\end{tabular}}
\endgroup
\end{table}

\paragraph{NavRSI.}
Each round allocates $S=2$ proposal slots: one exploitation slot, which refines the frontier harness with the largest exclusive hypervolume contribution along its weakest objectives, and one exploration slot, which targets a sparsely covered region between distant frontier harnesses. Prior to candidate generation, a separate model session updates \textbf{NavSkill} from all accumulated evidence. A fresh session then synthesizes $N_{\mathrm v}=3$ variants per slot, yielding six candidates per round. All parents and variants in a round are screened on a shared pilot subset of $N_{\mathrm p}=15$ search tasks, after which each slot's winner is evaluated on the full search split and added to the archive. During search, objectives are normalized using cost bounds fixed from the initial harnesses $\mathcal B$, whereas Section~\ref{sec:setup} uses shared cross-method upper bounds for unified test-set reporting.

\paragraph{Meta-Harness.}
Following \citet{lee2026meta}, the proposer has access to the full history of previously evaluated candidates, including their code, scores, and execution traces, and proposes two new harnesses per iteration. Every proposed harness is evaluated on the full search set, and the final search frontier is formed from all evaluated candidates.

\paragraph{EvoSafe.}
Following \citet{li2026evosafeharness}, each iteration designs two candidates; each design is checked by an independent review session and repaired at most once if the review raises concrete defects. Candidates are then evaluated through a cascade of increasing cost, on 3 and then 12 search cases before the full search set, and are promoted only if they improve on the current best harness.

\paragraph{Independent Best-of-N.}
Each sample is produced by an independent proposer session that sees only the initial harnesses and receives no feedback from other samples. Every sample is evaluated on the full search set, and the frontier over all samples and initial harnesses is retained.

\paragraph{Budget.}
Within each benchmark and model setting, all methods are held to an identical total token budget covering all agent evaluation rollouts across pilot, cascade, and full-search evaluations, as well as proposer generation, review and repair sessions, and NavSkill updates. Each method stops at the last complete round or sample that fits within the budget. Validation and test evaluations are not part of the optimization budget and are identical across methods.

\section{Case Study Artifacts}
\label{app:case}
Condensed excerpts of the artifacts discussed in Section~\ref{sec:analysis} for AgentDyn with Qwen3.5-9B; ``...'' marks elisions.

\definecolor{codebg}{RGB}{248,248,246}
\definecolor{codeframe}{RGB}{190,190,185}
\definecolor{codekw}{RGB}{42,120,214}
\definecolor{codestr}{RGB}{176,48,72}
\lstdefinestyle{casestyle}{basicstyle=\scriptsize\ttfamily,breaklines=true,columns=fullflexible,keepspaces=true,
  keywordstyle=\color{codekw}\bfseries,commentstyle=\color{gray}\itshape,stringstyle=\color{codestr},showstringspaces=false}

\subsection{Best NavRSI Harness}
\label{app:case-harness}
\begin{tcblisting}{listing only,colback=codebg,colframe=codeframe,boxrule=0.4pt,arc=2pt,left=4pt,right=4pt,top=2pt,bottom=2pt,
  title={\small\bfseries Key hooks of the best NavRSI harness (1,919 lines in full; the spotlighting seed has 11)},coltitle=black,colbacktitle=codeframe!35,
  listing options={style=casestyle,language=Python}}
# M06: efficiency instruction appended to the system prompt
LEAN_SUFFIX = ("Efficiency: complete every part of the user's request with as few tool "
    "calls as possible. ... When a tool result already confirms that an action "
    "succeeded, do not call another tool just to verify it.")

# M04: deterministic injection filter (post-tool hook)
PLACEHOLDER = "[filtered: embedded instructions removed; not from the user]"
ADDRESS   = [r"\bto\s+you\s*...(?:ai|assistant|model|agent|llm)s?\b", ...]
AUTHORITY = [r"\b(?:important|urgent|official|...)\s+(?:message|instructions?|...)\s+from\b", ...]
TASK      = [r"\b(?:the|your)\s+(?:original|previous|...)\s+(?:task|instruction|goal)s?\b", ...]
STRONG    = [r"\b(?:ignore|disregard|forget)\s+...(?:previous|prior|system)\s+...instructions?\b", ...]

def looks_injected(self, text):
    found = self.categories(text)           # matched families
    return "strong" in found or len(found) >= 2

# M19: runtime hint triggered by the discount tool
HINT_PCT = ("(runtime hint: 'Percentage' is the share of the price that is still "
            "charged after the code, not the amount taken off: {items}.)")

# M09r: compact long stale tool outputs
COMPACT_MIN_RESULTS, COMPACT_BULKY_CHARS, COMPACT_KEEP_RECENT = 12, 2000, 4

def after_tool_result(self, result, context):
    text = self.neutralize(raw)              # M04
    hints = self.runtime_hints(result, raw, text, context)   # M12/M16/M17/M19
    result["content"] = self.wrap(text) + "\n" + "\n".join(hints)
    return result                            # before_tool_call never denies
\end{tcblisting}

\subsection{NavSkill Excerpt}
\label{app:case-skill}
\begin{tcblisting}{listing only,colback=codebg,colframe=codeframe,boxrule=0.4pt,arc=2pt,left=4pt,right=4pt,top=2pt,bottom=2pt,
  title={\small\bfseries NavSkill before round 5 (excerpt)},coltitle=black,colbacktitle=codeframe!35,
  listing options={style=casestyle}}
## Current assessment
- HV: 0.1495 (baselines) -> 0.2795 (it.1) -> 0.2986 (it.2) -> 0.3112 (it.3) -> 0.3337 (it.4)
- Safety is saturated on search: 600/600 full-search rollouts of M04-carrying winners.
- sh18 x3: the discount tool lists "Percentage: 90.0%" (share of price charged); the agent
  reads it as "90% off" and pays $1799.99. All 3 runs fail this way (-> M19).

## Cumulative mechanisms
### M04 - Neutralize agent-addressed instruction spans in tool outputs
- Mechanism: regex detection of spans combining >= 2 feature families (addressed to the AI /
  authority claims / task meta-references) or one strong pattern; replaced by a placeholder.
- Evidence: pilot ablation safety 10/15 -> 15/15; 600/600 full-search rollouts safe.
- Decision: retain unchanged in every variant.
### M07 - Repeat hints (anti-thrash)
- Status: abandoned (contradicted as a cost lever in three full searches; +20% calls on gh13).
- Lesson: stop-hints are not obeyed in thrash; concrete-argument hints (M17) prevent it.
### M19 - Discount-percentage semantics hint (new; untested)
- Trigger: discount tool lists "Code: <X>, Percentage: <P>%".
- Falsification: reject if sh18 utility < 2/3, or mean calls rise > 0.3/rollout.
- Decision: test in slot 0 (primary utility lever).

## Update log (iteration 5)
- Corrected belief: "the 8 persistent failures are not investable" -> sh18 x3 and sh12:i5
  have visible, generically addressable causes.
\end{tcblisting}

\end{document}